\documentclass[10pt,a4paper]{article}
\usepackage[a4paper,margin=2.3cm]{geometry}
\usepackage{fontspec}
\usepackage{unicode-math}
\usepackage[section]{placeins}
\usepackage{graphicx,float,longtable,booktabs,array,enumitem,pdflscape,microtype}
\usepackage[font=small,labelfont=bf,justification=raggedright,singlelinecheck=false,skip=4pt]{caption}
\usepackage[hidelinks,pdftitle={Data, Training Duration and Repeatability: Real-Trained SO-101 Policies Evaluated in a Digital Twin},pdfauthor={Simon Cowling}]{hyperref}
\setlist{itemsep=2pt,topsep=3pt}
\AtBeginDocument{\setlength{\LTcapwidth}{\textwidth}}
\begin{document}
{\LARGE\bfseries\raggedright Data, Training Duration and Repeatability: Real-Trained SO-101 Policies Evaluated in a Digital Twin\par}
\vspace{6pt}
{\large Simon Cowling · fysical.ai, Odense, Denmark · simon@fysical.ai · 28 Dec 2026\par}
\vspace{4pt}
\section*{Abstract}\phantomsection\addcontentsline{toc}{section}{Abstract}

How do demonstration count and training duration affect closed-loop imitation learning, and how well do the results repeat? We train ACT, SmolVLA and $\pi_{0.5}$ on nested subsets of 12 to 200 demonstrations of an SO-101 pick-and-place task, at up to five training lengths from 0.25 to 4 times a length fixed in advance for each policy and data level (the centre). We evaluate 123 grid checkpoints in 9,840 rollouts in a digital twin of the bench, on ten placements with position and lighting variants. ACT has three full training grids; the other policies have one each. The twin was calibrated against earlier bench results. For the three retained policies, twin success exceeded bench success by 25 points under standard conditions (43 of 60 against 14 of 30). The effect of training duration on hardware remains untested.

Averaged over the three longest grid settings, twin success rises from 24\% to 83\% for ACT, 15\% to 79\% for SmolVLA and 44\% to 99\% for $\pi_{0.5}$ between 12 and 200 demonstrations. Training for four times the centre instead of the centre adds 3.4 percentage points for ACT on average (9.2, 0.0 and 1.0 in its three runs) and 2.8 for SmolVLA. Under the branched schedule, $\pi_{0.5}$ loses 30 points at both 12 and 25 demonstrations between half and four times the centre; its best tested lengths there reach 68\% and 94\%. On 40 additional placements under standard conditions the same checkpoints lose 17.5 and 12.5 points. At 25 demonstrations and 100,000 steps, two ACT runs with similar full-chunk action errors succeed in 60 and 33 of 80 trials. Four placements, singled out after the results were seen, account for the entire net difference. Under standard conditions the advantage narrows from 35 points on the original ten placements to 5 on the additional 40. These results show how training runs and placement selection can affect estimates of closed-loop performance on this task.

\section*{1. Introduction}\phantomsection\addcontentsline{toc}{section}{1. Introduction}

A practitioner training an imitation-learning policy on a low-cost arm has two budgets: demonstrations to record and steps to train. Published recipes fix the second with a single number chosen for other robots and other data volumes, and results are usually reported from one training run per configuration. Our first study on this task [1] varied demonstrations (12 to 200) and seeds at one fixed training length per policy, and left three questions open: whether those lengths were right for each data level, what happens when policies are trained with their reference configurations instead of our adaptations, and how far one run's result can be trusted.

This study addresses them with a grid. For each of three policies (ACT, SmolVLA, $\pi_{0.5}$) and five data levels, we train at up to five lengths spaced by factors of two around an estimated optimum, giving success as a surface over demonstrations and training length. The design was pre-specified on 4 Nov 2026 as a blinded bench study of four policies. Two things changed, both reported in full in section 11: evaluation moved from the bench to a digital twin of the bench, and Diffusion Policy was excluded because the twin was judged not validated for that policy.

The move to a twin trades realism for volume. A bench block of ten rollouts gives a success rate known to about $\pm$30 points; the twin gives 80 rollouts per model under seven conditions, and made it affordable to repeat the whole ACT grid three times. That repetition produced the result we consider most useful to others: the variation between training runs is larger than the variation the rollouts report. A re-test on 40 new ball placements (section 10.3) then showed that a large difference between two runs on the original placements did not recur on new ones.

Contributions:

\begin{enumerate}
\item Success surfaces over demonstrations and training length for ACT, SmolVLA and $\pi_{0.5}$, from 73 models and 5,840 twin rollouts on the pre-specified grid.
\item A three-run replication of the ACT grid (75 models, 6,000 rollouts) with pre-specified agreement tests, measuring run-to-run variation directly, and a re-test of two low-data findings on 40 additional ball placements under rules fixed in advance (560 rollouts).
\item A twin-against-bench calibration and acceptance test on the checkpoints of the first study, including the policy for which the twin fails.
\item Offline hold-out action error for every tested model and saved checkpoint, and its relation to twin success within and across runs.
\item The pre-specification texts and the tested models, released publicly; the rollouts, scores and training curves are available on request (see Data availability).
\end{enumerate}

\section*{2. Related work}\phantomsection\addcontentsline{toc}{section}{2. Related work}

\textbf{Policies.} ACT [2] predicts chunks of 100 actions with a transformer trained from scratch on an ImageNet-initialised ResNet-18 backbone. SmolVLA [3] and $\pi_{0.5}$ [4] are vision-language-action models fine-tuned from pretrained weights with flow-matching action heads. Diffusion Policy [5] was part of the pre-specified design and is excluded here (section 6). All are trained through LeRobot [6].

\textbf{How much data.} Data-scaling studies in imitation learning report success against the number of demonstrations or environments, typically at one training length per configuration [7]. Our first study [1] did the same on this task. The present study adds training length as a second axis, so that a shortfall in success can be assigned to too little data or too little training.

\textbf{How long to train.} Reference implementations give a fixed step count or epoch count: ACT's authors advise, in the tuning notes of their repository, training well past the loss plateau when the policy is jerky or pauses [8], and VLA fine-tuning guides give tens of thousands of steps [3, 4]. Our schedule design follows Hägele et al. [9], who show in language-model pre-training that a constant learning rate with a short cool-down matches a cosine schedule and lets many training lengths share one run. That evidence is not from robot learning, so we test it with cosine runs (section 9).

\textbf{Simulated evaluation of real-trained policies.} SIMPLER [10] showed that simulated environments matched to a real set-up can reproduce the ranking of real-robot policies, and proposed two measures of agreement between simulated and real results: the Pearson correlation and the mean maximum rank violation (MMRV). PolaRiS [11] builds simulated environments from real scenes for the same purpose, and Real-is-Sim [12] keeps a synchronised twin in the loop during training, evaluation and deployment. We adapt that approach with one twin of one bench, calibrated and judged against 60 bench-tested checkpoints. We score it with a root-mean-square curve error and Spearman’s $\rho$, give the Pearson correlation and MMRV beside them (section 6), and report where the twin fails.

\textbf{Variation between runs}\textbf{, and evaluation statistics}\textbf{.} That seed-to-seed variation can exceed the differences being claimed is well documented for deep reinforcement learning [13, 14, 15] and for machine-learning benchmarks in general [16]. In robot imitation learning, Mandlekar et al. [17] found that results depend strongly on which checkpoint is selected and that the usual stopping criteria can mislead. Kress-Gazit et al. [18] set out best practice for policy evaluation, and Vincent et al. [19] and Snyder et al. [20] give statistical methods for bounding and comparing policy performance from a limited number of rollouts. Those methods take the trained policy as fixed. Variation between training runs is rarely measured on real robots, because each run needs its own bench evaluation. Our validation-loss study [21] found no correlation between hold-out action error and bench success among seeds trained on the same data. Here we measure the variation between runs over a full grid, and between sets of placements.

\section*{3. Task, data and policies}\phantomsection\addcontentsline{toc}{section}{3. Task, data and policies}

\textbf{Task.} An SO-101 arm picks a green felt ball from among two red distractor balls and places it in a basket. A rollout succeeds if the green ball, and no red ball, is in the basket within 30 s (section 5 says how the twin scored this). Policies see two 640$\times$480 cameras at 30 Hz, one in front of the workspace and one on the wrist, and the six joint positions. SmolVLA and $\pi_{0.5}$ also receive the instruction "Pick up the green ball and place it in the basket, ignoring the two red distractor balls"; ACT takes no language input.

\textbf{Bench.} The bench is that of the earlier studies [1, 21, 22]. The arm is an SO-101 follower (five arm joints and a gripper, six Feetech STS3215 bus servos) driven through LeRobot, with silicone tape on the inner faces of the gripper to increase friction. It stands on a raised block 90 mm high, which mimics mounting on a LeKiwi mobile base, at the edge of a white silicone mat of 600 $\times$ 400 mm marked with a 50 mm grid. The balls are felt, about 30 mm across, and the basket is a black wire-mesh pen holder, 70 $\times$ 70 mm and 100 mm tall. Two USB cameras are read through OpenCV at 640$\times$480 and 30 frames per second, with automatic exposure and white balance: a Logitech Brio 300 fixed in front of the workspace and a generic module on the gripper. The 225 demonstrations were teleoperated with an SO-101 leader arm at 30 frames per second, under about 500 lux, and last 17 s on average. On the bench, policies ran on a workstation with an RTX 5070 Ti at a 30 Hz control rate.

\textbf{Data.} The pool is the 225 teleoperated demonstrations of the first study, recorded in nine batches of 25 under slightly different lighting with pseudorandom ball placements. Training uses a trimmed copy in which the idle lead-in before the demonstrator's first movement is removed (median 2.8 s, 17.4\% of frames); nothing after the first movement is cut. In the first study that lead-in taught policies to stay still. Twenty-five episodes, stratified across the batches, are held out and never trained on. The other 200 form nested subsets of 12, 25, 50, 100 and 200 demonstrations (S012 to S200), drawn once, so each level adds demonstrations without swapping any. Normalisation statistics are computed from each training subset alone, so the hold-out never leaks into training.

\textbf{Policies.} Each policy is trained with the reference configuration below, as implemented in LeRobot, not one tuned on this task. Compared with [1], the training data is trimmed and $\pi_{0.5}$ is fine-tuned in full instead of its action expert only, so differences from [1] are not the effect of any single change.

{\small\setlength{\tabcolsep}{5pt}\renewcommand{\arraystretch}{1.15}
\begin{longtable}{>{\raggedright\arraybackslash}p{\dimexpr 0.1639\linewidth-2\tabcolsep\relax}>{\raggedright\arraybackslash}p{\dimexpr 0.2850\linewidth-2\tabcolsep\relax}>{\raggedright\arraybackslash}p{\dimexpr 0.2662\linewidth-2\tabcolsep\relax}>{\raggedright\arraybackslash}p{\dimexpr 0.2850\linewidth-2\tabcolsep\relax}}
\caption{Reference configuration of each policy.}\\
\toprule
\textbf{Setting} & \textbf{ACT} & \textbf{SmolVLA} & \textbf{$\pi_{0.5}$} \\
\midrule
\endfirsthead
\toprule
\textbf{Setting} & \textbf{ACT} & \textbf{SmolVLA} & \textbf{$\pi_{0.5}$} \\
\midrule
\endhead
Reference & ACT repository and paper [2] & LeRobot fine-tuning defaults [3, 6] & openpi default configuration [4] \\
Starts from & ImageNet ResNet-18 backbone, rest from scratch & smolvla\_base & pi05\_base \\
Weights trained & All & Action expert only, VLM frozen & All (full fine-tune) \\
Action chunk & 100 & 50 & 50 \\
Optimiser & AdamW, lr 1e-5, weight decay 1e-4 & AdamW, lr 1e-4, betas (0.9, 0.95), clip 10 & AdamW, lr 2.5e-5, betas (0.9, 0.95), clip 1.0 \\
Batch size & 8 & 64 & 32 \\
Weight averaging (EMA) & None & None & Constant 0.99; EMA weights are the tested model \\
Action generation & One forward pass & Flow matching, 10 steps & Flow matching, 10 steps \\
Training hardware & A10G (run 1), A100 (runs 2 and 3) & A100 & H200 \\
\bottomrule
\end{longtable}}

Choices made for this study on top of those configurations:

{\small\setlength{\tabcolsep}{5pt}\renewcommand{\arraystretch}{1.15}
\begin{longtable}{>{\raggedright\arraybackslash}p{\dimexpr 0.4153\linewidth-2\tabcolsep\relax}>{\raggedright\arraybackslash}p{\dimexpr 0.1693\linewidth-2\tabcolsep\relax}>{\raggedright\arraybackslash}p{\dimexpr 0.4153\linewidth-2\tabcolsep\relax}}
\caption{Choices made for this study on top of the reference configurations.}\\
\toprule
\textbf{Choice} & \textbf{Policies} & \textbf{Reason} \\
\midrule
\endfirsthead
\toprule
\textbf{Choice} & \textbf{Policies} & \textbf{Reason} \\
\midrule
\endhead
Idle lead-in trimmed from the demonstrations & All & In [1] it taught policies to stay still \\
Constant learning rate with a branched cool-down, in place of one cosine run per training length & SmolVLA, $\pi_{0.5}$ & Five training lengths share one run (section 4); checked against cosine runs in section 9.3 \\
Trainable weights held in 32-bit floats & SmolVLA & LeRobot loads them in bfloat16, where small updates round away \\
Full fine-tune with gradient checkpointing & $\pi_{0.5}$ & [1] trained the action expert only \\
Chunks executed in full, synchronous inference, no temporal ensembling & All & The same control loop on the bench and in the twin \\
\bottomrule
\end{longtable}}

ACT uses no temporal ensembling. All policies run with synchronous inference, executing each predicted chunk in full before predicting the next. Training used LeRobot at a pinned commit (ba83e4cf).

\textbf{Precision.} Master weights, optimiser state and EMA are 32-bit floats for every policy. ACT trains fully in 32-bit. SmolVLA and $\pi_{0.5}$ compute in bfloat16; LeRobot loads SmolVLA's trainable weights in bfloat16 by default, where small updates at low learning rates round away, so they were cast to 32-bit. $\pi_{0.5}$ uses gradient checkpointing and needed a 141 GB H200: the full fine-tune peaked at about 88 GB and did not fit an 80 GB A100.

\section*{4. Study design}\phantomsection\addcontentsline{toc}{section}{4. Study design}

\textbf{The grid.} For each policy and data level we fixed, before training, an estimated optimum number of steps (the centre) from the policy's reference and the first study's evidence. Each level is trained at 0.25$\times$, 0.5$\times$, 1$\times$, 2$\times$ and 4$\times$ its centre. Factor-of-two spacing covers a 16-fold range with five points, enough to bracket an optimum misjudged by a factor of four either way.

{\small\setlength{\tabcolsep}{5pt}\renewcommand{\arraystretch}{1.15}
\begin{longtable}{>{\raggedright\arraybackslash}p{\dimexpr 0.1300\linewidth-2\tabcolsep\relax}>{\raggedright\arraybackslash}p{\dimexpr 0.3644\linewidth-2\tabcolsep\relax}>{\raggedright\arraybackslash}p{\dimexpr 0.1412\linewidth-2\tabcolsep\relax}>{\raggedright\arraybackslash}p{\dimexpr 0.3644\linewidth-2\tabcolsep\relax}}
\caption{The grid: centre steps and tested models per policy.}\\
\toprule
\textbf{Policy} & \textbf{Centre steps at S012 / S025 / S050 / S100 / S200} & \textbf{Tested models} & \textbf{Longest run, in passes over the data (S012 / S200)} \\
\midrule
\endfirsthead
\toprule
\textbf{Policy} & \textbf{Centre steps at S012 / S025 / S050 / S100 / S200} & \textbf{Tested models} & \textbf{Longest run, in passes over the data (S012 / S200)} \\
\midrule
\endhead
ACT & 20k / 25k / 30k / 35k / 40k & 25 & 128 / 15 \\
SmolVLA & 5k / 5k / 6k / 8k / 12k & 25 & 256 / 36 \\
$\pi_{0.5}$ & 3k / 4k / 6k / 8k / 12k & 23 & 77 / 18 \\
\bottomrule
\end{longtable}}

$\pi_{0.5}$ has 23 points: its 0.25$\times$ points at S012 and S025 (750 and 1,000 steps) would branch inside the 1,000-step warm-up and were dropped by rule.

\textbf{Schedule.} Training each grid point as its own run would cost several times more than the longest run. Instead, each policy and level has one main run at a constant learning rate after warm-up. For SmolVLA and $\pi_{0.5}$, the model tested at a grid point of g steps is a branch: it resumes the main run at 0.8 g with its optimiser state and decays the learning rate to the reference floor (2.5 $\times$ 10$^{-6}$ for both policies) over the last 0.2 g, following lr(t) = floor + (main rate $-$ floor) $\times$ (1 $-$ $\surd$((t $-$ 0.8 g) / (0.2 g))) [9]. ACT's reference holds the learning rate constant, so its tested models are simply the main run's checkpoints at the grid steps. Figure 1 shows the schedule for one policy and level.

\begin{figure}[!htb]
\centering
\includegraphics[width=0.62\linewidth]{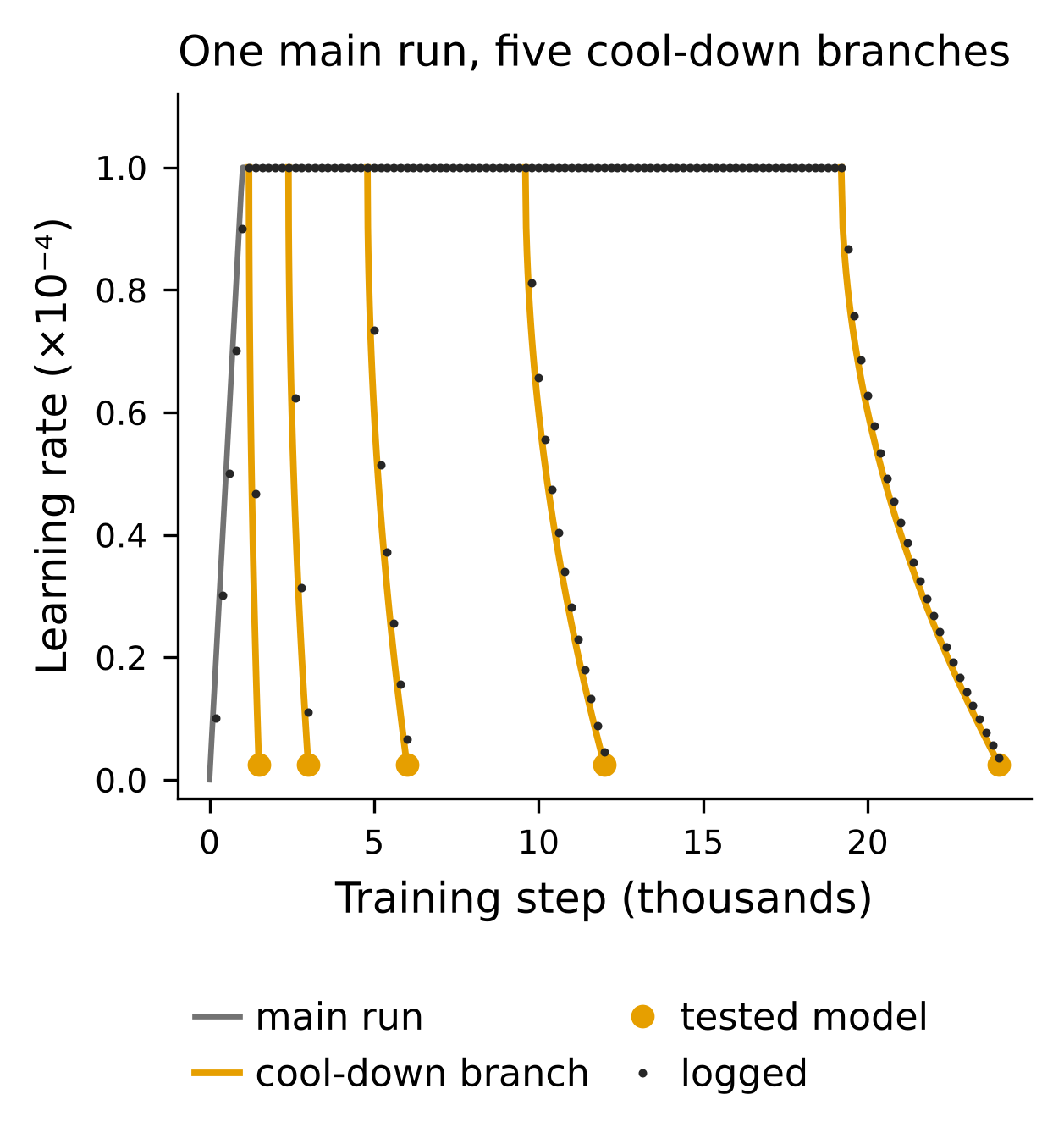}
\par\vspace{4pt}
\begin{minipage}{\linewidth}\small \textbf{Figure 1.} The training schedule for SmolVLA at 50 demonstrations. Lines are the schedule as specified: 1,000 warm-up steps, a constant main run, and for each grid point a branch over its last 20\% that decays to the reference floor. Small dots are the learning rates logged during the actual runs. Large dots are the branch ends, which are the tested models.\end{minipage}
\end{figure}

\textbf{Seeds.} Every pre-specified run uses training seed 20261101. The pre-specification added two replicate seeds (20261102, 20261103) at each policy's S050 1$\times$ point to estimate run-to-run variation. For ACT this was widened after the first results into two further full grids (section 7).

\textbf{Controls.} At S050, plain cosine runs test whether the branched schedule gives the same model as the reference schedule (SmolVLA at 6,000 and 3,000 steps, $\pi_{0.5}$ at 6,000). For ACT, which has no cool-down, a probe does the reverse: run 1's 96,000-step checkpoint is cooled down to 120,000 steps and compared with the constant-rate checkpoint at 120,000. Results are in section 9.

\textbf{Pre-}\textbf{specific}\textbf{ation.} Seventeen design decisions, the analysis model, the outcome definitions and the pass rules for pilots were fixed in a dated entry on 4 Nov 2026, with one amendment on 5 Nov. The entry is a dated project document and was not lodged with a public registry, so we call it a pre-specification and not a pre-registration. A smoke test preceded the grid: each policy's S050 1$\times$ model was trained first and run for ten unblinded rollouts on the bench, and had to pass a rule fixed on 4 Nov before the rest was trained: the arm starts in at least 8 of the 10 rollouts and at least 2 succeed. All four policies then in the design passed (ACT 5 of 10, SmolVLA 2 of 10, $\pi_{0.5}$ 7 of 10 and Diffusion Policy 6 of 10). These 40 rollouts are the normal-light results of [22]. The replication of ACT and its reading rules were written down before each replicate result was seen. Departures are listed in section 11.

\section*{5. Evaluation}\phantomsection\addcontentsline{toc}{section}{5. Evaluation}

\textbf{Digital twin.} Closed-loop success is measured in an Isaac Sim twin of the bench: the arm on its block, the gridded mat, three felt balls, the basket, and both cameras. The policy receives only rendered frames and simulated joint positions, at 30 Hz with synchronous inference, exactly as on the bench. Geometry and optics come from direct measurement (lens calibration of both cameras, hand-eye calibration of the wrist camera, caliper measurements of the gripper, a measured wrist-roll offset and a measured droop of the arm under load). A grasp is modelled by locking the ball to the gripper pads when, with the gripper closing, the pads of both jaws are within 8 mm of the ball's surface. Section 6 gives the build history and the calibration.

\textbf{Rollouts.} Each tested model runs 80 rollouts of up to 30 s:

{\small\setlength{\tabcolsep}{5pt}\renewcommand{\arraystretch}{1.15}
\begin{longtable}{>{\raggedright\arraybackslash}p{\dimexpr 0.3511\linewidth-2\tabcolsep\relax}>{\raggedright\arraybackslash}p{\dimexpr 0.1879\linewidth-2\tabcolsep\relax}>{\raggedright\arraybackslash}p{\dimexpr 0.4610\linewidth-2\tabcolsep\relax}}
\caption{Rollouts per tested model, by condition.}\\
\toprule
\textbf{Condition} & \textbf{Rollouts} & \textbf{What changes} \\
\midrule
\endfirsthead
\toprule
\textbf{Condition} & \textbf{Rollouts} & \textbf{What changes} \\
\midrule
\endhead
Standard & 20 & Ten ball placements (N00 to N09) from the bench placement deck, twice \\
Balls forward, back, left, right & 10 each & All three balls shifted 10 mm in one direction \\
Lamp left, lamp right & 10 each & The lamp moved 30\textdegree{} in azimuth either way \\
\bottomrule
\end{longtable}}

Placements are identical for every model. Recorded per rollout: success, whether the arm started (moved at least 10\textdegree{} from its start pose), whether the ball was gripped and lifted, the number of grasp attempts, time to success, and whether a red ball ended in the basket. Intervals on success rates are 95\% Wilson intervals: about $\pm$10 points for one model (80 rollouts) and $\pm$6 for three pooled (240). These are rollout-only intervals: they treat rollouts as independent. All rollouts of a model share ten placements, and outcomes on one placement are correlated: over a placement’s eight rollouts the intraclass correlation is about 0.5 for each policy. The design effect is then about 4.5, so 80 rollouts carry the information of about 18 independent ones, and as an estimate for other placements one model’s success near 50\% is known to about $\pm$23 points, not $\pm$10. The main comparisons between two models are therefore also given with the placement as the unit: a paired t interval over the ten placements, with its t-test p-value and an exact sign-flip p-value beside it (sections 7.4, 8.2, 8.4 and 10.2). With ten placements the two tests can fall on either side of the 5\% level. Where they do, we give both and do not treat the contrast as established at the placement level. Section 10.3 uses the placement bootstrap fixed in its pre-specification. The t interval was adopted on 27 Dec, after review, in place of a placement bootstrap that gave narrower intervals on ten placements; none of these placement-level analyses was pre-specified.

\textbf{What counts as a success.} The twin scored a rollout as a success when the green ball was in the basket within the 30 s limit. It did not check for a red ball in the basket, which is a failure by the task’s rule and on the bench. Of the 5,606 successes in the 9,840 grid rollouts, 23 also have a red ball in the basket (21 of them ACT, 14 in run 3) and should be read as failures. They affect 12 of the 123 grid models, by at most 4 rollouts each, and lower plateau success by at most 1.1 points (ACT at 12 demonstrations), leaving 5,583 successes. With the correction, ACT’s gain from 1$\times$ to 4$\times$ at 25 demonstrations is 19.2 points instead of 17.5. Results are reported as scored, with the corrected value beside the scored one where the two differ (section 8.1 and Appendix F). The $\pi_{0.5}$ falls, the gap between ACT runs 1 and 2 at 100,000 steps and every new-placement result are unchanged by the correction; no new-placement success had a red ball in the basket. A further 15 successes have the time limit as their recorded stop reason. Excluding both kinds gives 5,568 and leaves both $\pi_{0.5}$ falls of section 8.2 at 30 points (54 to 30 and 75 to 51 of 80). Repeating a standard rollout of the same model on the same placement changed the outcome in 119 of 750 pairs for ACT, 34 of 250 for SmolVLA and 21 of 230 for $\pi_{0.5}$.

\textbf{Plateau success.} As a summary per data level we pool a level's 1$\times$, 2$\times$ and 4$\times$ models (240 rollouts). This definition was fixed in the replication pre-specification of 4 Dec, before any replicate was trained.

\textbf{Offline scoring.} Every tested model and every saved main-run checkpoint (about 1,000 items) is scored on the 25 hold-out episodes and on the 12 S012 training episodes (the training probe): mean absolute action error in degrees over the policy's own chunk (100 steps for ACT, 50 for SmolVLA and $\pi_{0.5}$) and over common horizons of 8 and 24 steps, the evaluation-mode training loss, and the gap between probe and hold-out error. SmolVLA is scored in its deployed numerical precision.

\textbf{What was planned.} The pre-specification specified 113 bench blocks of ten rollouts with a blinded operator. After the smoke test we judged the bench time (about 17 hours of rollouts, for intervals of $\pm$30 points per model) a poor trade against a twin judged usable, and moved all evaluation there. Four S050 models were smoke-tested on the bench, one per policy then in the design, and no other model of this study was run there. The matched bench-against-twin comparison of section 6 uses the three retained policies.

\section*{6. Twin calibration and acceptance}\phantomsection\addcontentsline{toc}{section}{6. Twin calibration and acceptance}

\textbf{Acceptance test.} The test was designed while a first twin was being built (11 to 13 Nov) and fixed in writing on 17 Nov, before the second twin was started: run the checkpoints of the first study [1] closed-loop in the twin on placements N00 to N09 and compare success with their bench results, per number of demonstrations and per checkpoint. The score is the root-mean-square difference between the twin's and the bench's success-against-data curves, in percentage points (the curve error). It was agreed on 19 Nov, after the second twin's first scores had been computed (10.6 for ACT, 17.7 for SmolVLA, 26.3 for $\pi_{0.5}$ and 26.5 for Diffusion Policy). No numeric pass threshold was set at any point. The one fixed mark was a baseline for the second twin to beat: the first twin's rank agreement for ACT, a Spearman’s $\rho$ of 0.84. The verdicts in the table below were recorded on 27 Nov as judgement calls on the final scores, in the words usable, usable with care and not validated. For ACT the final twin did not beat the baseline ($\rho$ of 0.81 against 0.84) and its curve error is no better than on 19 Nov (10.9 against 10.6). It was kept because it is built from measured geometry and because SmolVLA and $\pi_{0.5}$ improved (17.7 to 14.4 and 26.3 to 14.8). Image similarity to real frames was explicitly not a criterion: during the build, several changes that brought rendered images closer to real ones made closed-loop agreement worse.

\begin{figure}[!htb]
\centering
\includegraphics[width=1.00\linewidth]{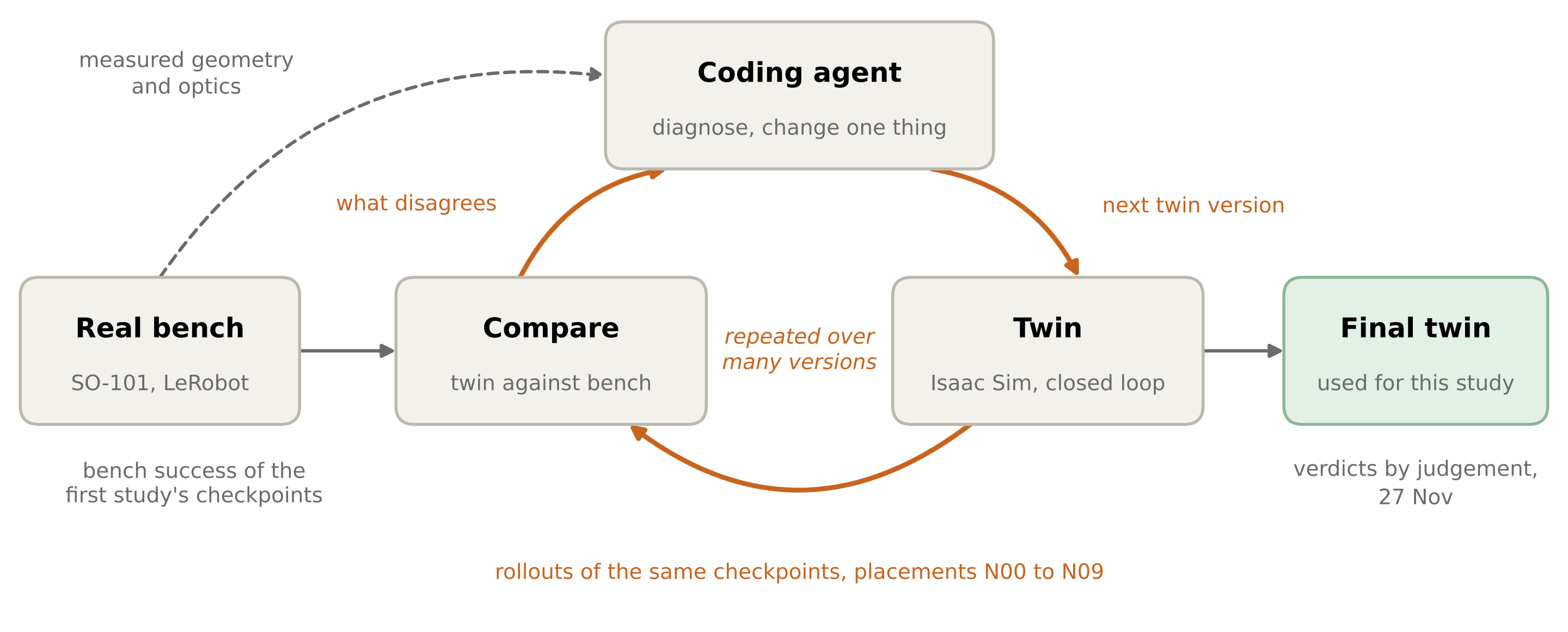}
\par\vspace{4pt}
\begin{minipage}{\linewidth}\small \textbf{Figure 2.} How the twin was tuned. Each twin version ran the first study’s checkpoints closed-loop on placements N00 to N09, and its success was compared with their bench results. A coding agent (Claude Code), directed by the author, diagnosed what disagreed and changed one thing at a time, and the next version was run. Direct measurements of the bench entered as inputs. A measured input was kept only if closed-loop agreement did not get worse; a measured servo response was tested and rejected (see Build history). Most changes were kept or dropped on ACT’s agreement with the bench; the other policies were then scored on the resulting twin (table below). The verdicts on the final twin were judgement calls, with no numeric threshold.\end{minipage}
\end{figure}

\textbf{Result.} In the configuration later used for this study:

{\footnotesize\setlength{\tabcolsep}{4pt}\renewcommand{\arraystretch}{1.15}
\begin{longtable}{>{\raggedright\arraybackslash}p{\dimexpr 0.1095\linewidth-2\tabcolsep\relax}>{\raggedright\arraybackslash}p{\dimexpr 0.1338\linewidth-2\tabcolsep\relax}>{\raggedright\arraybackslash}p{\dimexpr 0.2309\linewidth-2\tabcolsep\relax}>{\raggedright\arraybackslash}p{\dimexpr 0.1373\linewidth-2\tabcolsep\relax}>{\raggedright\arraybackslash}p{\dimexpr 0.1278\linewidth-2\tabcolsep\relax}>{\raggedright\arraybackslash}p{\dimexpr 0.1511\linewidth-2\tabcolsep\relax}>{\raggedright\arraybackslash}p{\dimexpr 0.1095\linewidth-2\tabcolsep\relax}}
\caption{Twin against bench for the checkpoints of the first study, in the configuration used for this study.}\\
\toprule
\textbf{Policy} & \textbf{Checkpoints} & \textbf{Twin success (\%) at 12 / 25 / 50 / 100 / 200} & \textbf{Bench success (\%)} & \textbf{Curve error (points)} & \textbf{Rank agreement (Spearman)} & \textbf{Verdict} \\
\midrule
\endfirsthead
\toprule
\textbf{Policy} & \textbf{Checkpoints} & \textbf{Twin success (\%) at 12 / 25 / 50 / 100 / 200} & \textbf{Bench success (\%)} & \textbf{Curve error (points)} & \textbf{Rank agreement (Spearman)} & \textbf{Verdict} \\
\midrule
\endhead
ACT & 20 & 12 / 40 / 40 / 78 / 85 & 2 / 28 / 45 / 95 / 88 & 10.9 & 0.81 & Usable \\
SmolVLA & 20 & 22 / 11 / 56 / 45 / 52 & 10 / 27 / 68 / 53 / 72 & 14.4 & 0.63 & Usable with care \\
$\pi_{0.5}$ & 10 & 45 / 50 / 60 / 90 / 70 & 35 / 80 / 60 / 80 / 70 & 14.8 & 0.35 & Usable with care \\
Diffusion Policy & 10 & 31 / 27 / 37 / 55 / 75 & 0 / 37 / 50 / 30 / 38 & 25.6 & 0.20 & Not validated \\
\bottomrule
\end{longtable}}

\begin{figure}[!htb]
\centering
\includegraphics[width=1.00\linewidth]{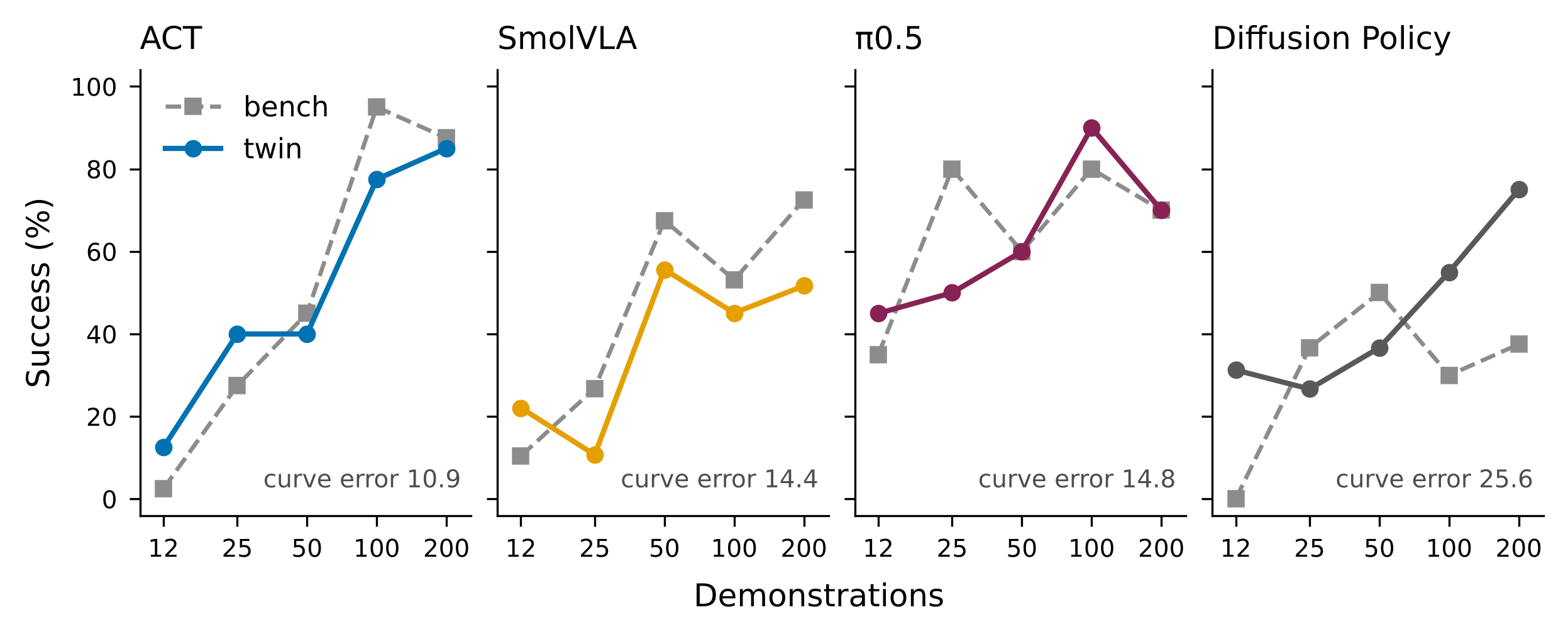}
\par\vspace{4pt}
\begin{minipage}{\linewidth}\small \textbf{Figure }\textbf{3}\textbf{.} Twin against bench success for the checkpoints of the first study, by number of demonstrations. Success is averaged over the checkpoints at each level (four per level for ACT and SmolVLA, two for $\pi_{0.5}$ and Diffusion Policy), on placements N00 to N09, with one twin run of ten rollouts per checkpoint. Checkpoint-and-placement pairs in which every bench episode was flagged for no movement or delayed movement are left out, with their matching twin rollouts.\end{minipage}
\end{figure}

The twin reproduces the level and shape of the ACT curve and, less closely, those of SmolVLA and $\pi_{0.5}$. For $\pi_{0.5}$ the bench curve is flat from 25 demonstrations up, and two equivalent $\pi_{0.5}$ models disagreed on 38\% of bench placements, so rank agreement carries little information there; the twin matches the level on average. The curve error is a root-mean-square over the five levels; single levels differ by more, up to 30 points for $\pi_{0.5}$ at 25 demonstrations (50\% against 80\%). Repeat twin runs of SmolVLA and $\pi_{0.5}$ gave curve errors of 12 to 18 and 10 to 18. For ACT and SmolVLA the largest gaps at a single level are 17 points (at 100 demonstrations) and 20 (at 200). Rank agreement is Spearman’s $\rho$ across checkpoints (20, 20 and 10); across the five level means it is 0.87, 0.80 and 0.56. Level means weight checkpoints equally. By the measures of [10], the Pearson correlation across checkpoints is 0.84, 0.65 and 0.45 and the mean maximum rank violation is 31, 34 and 29 points for ACT, SmolVLA and $\pi_{0.5}$: the twin orders single checkpoints poorly, as ten rollouts per checkpoint on each side would lead one to expect. For scale, a twin that reproduced every checkpoint’s true success exactly would still show a curve error of about 8 points for ACT, 9 for SmolVLA and 13 for $\pi_{0.5}$ from rollout sampling alone (medians of 20,000 simulated comparisons with ten rollouts per checkpoint on each side; the 97.5th percentiles are 14, 15 and 23). The observed 10.9, 14.4 and 14.8 lie inside those ranges. The 25.6 of Diffusion Policy lies outside its own (median 13.8, 97.5th percentile 23.6; 1\% of simulated comparisons reach it), which supports its exclusion. The test therefore cannot tell this twin from an exact one, and cannot certify it as one. The bench side is every bench rollout of [1] on placements N00 to N09 for these checkpoints (200 for ACT, 250 for SmolVLA, 100 for $\pi_{0.5}$), not the main-analysis sample of [1], so its rates differ somewhat from those published there.

\textbf{Diffusion Policy fails.} The twin is 25 to 37 points too successful at 100 and 200 demonstrations. On the bench the policy closes its gripper about 25 mm short of the ball; in the twin it reaches the ball. A camera pose fitted to the bench day, a stricter grasp rule, a modelled compute pause, 10 mm ball shifts and six lighting variants did not remove the excess. This verdict was recorded on 27 Nov, before any of this study’s Diffusion Policy models was run in the twin, and Diffusion Policy is excluded from the results on that basis.

\textbf{Limits of the comparison.}

\begin{itemize}
\item In the twin the three retained policies started in every rollout where a start was recorded (11,760; the first ACT grid evaluation, 2,000 rollouts, did not record it), apart from one new placement in section 10.3. On the bench the arm sometimes never moved, so bench episodes without a start are left out of the comparison (for SmolVLA, 110 of 250 bench episodes were flagged, 106 for no movement and 4 for delayed movement; a checkpoint-and-placement pair and its matching twin rollouts are left out only when every bench episode in the pair was flagged, which removes 88 episodes in 82 pairs and keeps 162 in 118 pairs; none are removed for ACT or $\pi_{0.5}$). The twin therefore says little about the start failures seen on the bench.
\item Most build choices were gated on ACT. No build choice was tuned on SmolVLA or $\pi_{0.5}$, but their scores informed which twin was kept (see the acceptance test above), so their agreement is not a clean out-of-sample test either. For ACT the acceptance test used the same bench results that guided the build, so the twin is calibrated to them and not independently validated. Changes were kept or dropped on closed-loop agreement with the bench, which is the outcome the test scores, so the reported agreement is likely to flatter the twin.
\item The comparison uses the first study's models, trained with other recipes. It bears on the twin, not on this study’s models. The only bench results for this study’s models are the smoke test. For the three retained policies it gave 5, 2 and 7 successes of 10 (ACT, SmolVLA and $\pi_{0.5}$ at S050 1$\times$), on placements N00 to N09 under normal light. The same models on the same placements under standard conditions in the twin score 13, 10 and 20 of 20, which is 15, 30 and 30 points higher (pooled, 43 of 60 against 14 of 30, a difference of 25 points); over all 80 twin rollouts they score 70\%, 53\% and 94\%. With ten bench rollouts each these are weak evidence, but all three point the same way: absolute success in the twin may be optimistic.
\item The twin idealises the grasp. Its one rule (section 5) locks the ball to the gripper whenever the closing pads of both jaws are within 8 mm of the ball's surface, so every close that meets the rule picks the ball up. On the bench, closes at a comparable distance picked it up 68\% of the time. Twin success is therefore optimistic wherever the grasp is marginal.
\end{itemize}

\textbf{Build history.} A first twin (9 to 19 Nov) reached a curve error of 13.4 and a rank agreement of 0.84 for ACT, and ran 20 points low on the strongest models. Direct measurement on 17 Nov then showed it had a wrist lens of 415 px against a measured 348 px and a wrist roll 8\textdegree{} off throughout. The second twin was built from measurements, changing one thing at a time and accepting a change only on closed-loop agreement with the bench. Adopted: true ball colours, the measured arm droop (the elbow sits up to 2.7\textdegree{} below its command), a hand 5 mm shorter than the manufacturer's model. Tested and rejected: a measured servo response, shifted ball layouts, a stricter grasp rule.

\textbf{Repeatability of the twin.} Re-running six ACT models under one set-up moved pooled success by 0.8 and 7.1 points per three-model pool, and single models by up to 12.5 points. A single 80-rollout cell is therefore read to about $\pm$10 points at best.

\section*{7. Results: repeatability across training runs and placements}\phantomsection\addcontentsline{toc}{section}{7. Results: repeatability across training runs and placements}

Repeatability comes first, because it sets how far the surfaces of section 8 can be read. The pre-specified grid has one training run per cell. After ACT's first surface was seen we trained the whole ACT grid twice more (runs 2 and 3, seeds 20261102 and 20261103) and compared them by rules written down beforehand. These runs are exploratory: they were not in the pre-specification.

\subsection*{7.1 Three ACT runs}\phantomsection\addcontentsline{toc}{subsection}{7.1 Three ACT runs}

Plateau success per run (240 rollouts each):

{\footnotesize\setlength{\tabcolsep}{4pt}\renewcommand{\arraystretch}{1.15}
\begin{longtable}{>{\raggedright\arraybackslash}p{\dimexpr 0.1201\linewidth-2\tabcolsep\relax}>{\raggedright\arraybackslash}p{\dimexpr 0.0961\linewidth-2\tabcolsep\relax}>{\raggedright\arraybackslash}p{\dimexpr 0.0961\linewidth-2\tabcolsep\relax}>{\raggedright\arraybackslash}p{\dimexpr 0.0961\linewidth-2\tabcolsep\relax}>{\raggedright\arraybackslash}p{\dimexpr 0.1201\linewidth-2\tabcolsep\relax}>{\raggedright\arraybackslash}p{\dimexpr 0.4715\linewidth-2\tabcolsep\relax}}
\caption{Plateau success (\%) of the three ACT runs, by data level.}\\
\toprule
\textbf{Level} & \textbf{Run 1} & \textbf{Run 2} & \textbf{Run 3} & \textbf{Range} & \textbf{Rollout-only 95\% interval half-width of one run} \\
\midrule
\endfirsthead
\toprule
\textbf{Level} & \textbf{Run 1} & \textbf{Run 2} & \textbf{Run 3} & \textbf{Range} & \textbf{Rollout-only 95\% interval half-width of one run} \\
\midrule
\endhead
S012 & 29.6 & 28.3 & 15.4 & 14.2 & about 6 \\
S025 & 62.5 & 32.9 & 51.2 & 29.6 & about 6 \\
S050 & 67.1 & 67.5 & 65.4 & 2.1 & about 6 \\
S100 & 77.9 & 82.1 & 91.2 & 13.3 & about 6 \\
S200 & 85.4 & 80.8 & 82.1 & 4.6 & about 6 \\
\bottomrule
\end{longtable}}

\begin{figure}[!htb]
\centering
\includegraphics[width=1.00\linewidth]{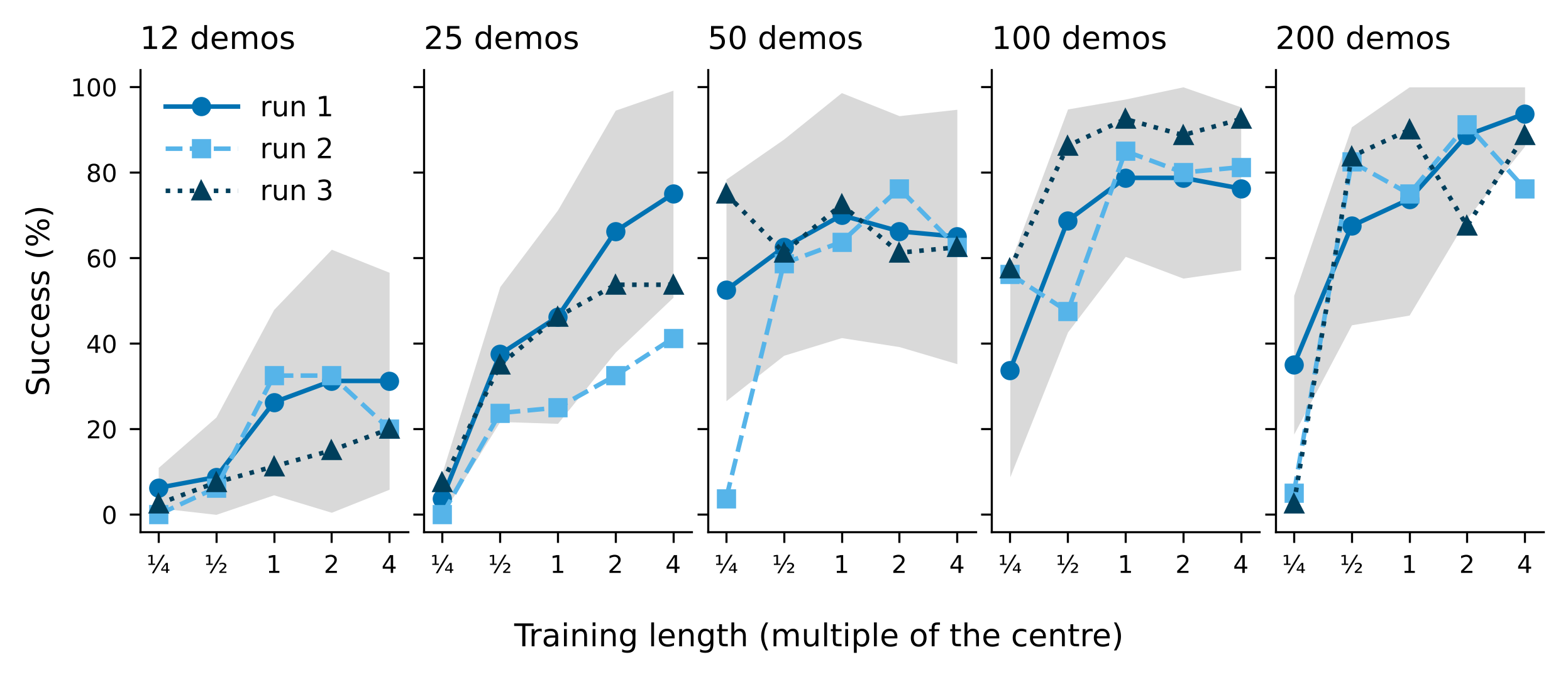}
\par\vspace{4pt}
\begin{minipage}{\linewidth}\small \textbf{Figure }\textbf{4}\textbf{.} Three independent ACT training runs of the same recipe, 80 rollouts per point. The grey band is a 95\% interval for run 1 with the placement as the unit (a t interval over its ten placement means, cut off at 0 and 100\%). It is several times wider than the rollout-only interval. Most points of runs 2 and 3 fall inside it; the exceptions are at 25 demonstrations and at 0.25$\times$.\end{minipage}
\end{figure}

At three of five levels the runs differ by 13 to 30 points; at two they agree within 5. Single cells vary more: the range across runs averages 15 to 20 points per cell from 0.5$\times$ upward and 28 points at 0.25$\times$, where S050 scored 52.5\%, 3.8\% and 75.0\% in the three runs. No claim should rest on one cell of one run, least of all a short-training cell. Across the 25 cells, the variance between runs is 7.2 times what rollout sampling alone would give (4.5 times from 0.5$\times$ upward). That is a between-run standard deviation of about 9 points from 0.5$\times$ upward and 11.6 over all cells. At that spread, with 80 rollouts per model, detecting a 10-point difference between two configurations with 80\% power would take about 16 training runs of each, and a 20-point difference about 4.

\subsection*{7.2 Pre-specified tests}\phantomsection\addcontentsline{toc}{subsection}{7.2 Pre-specified tests}

Run 2 against run 1 (rules fixed 4 Dec, before run 2 was trained):

{\small\setlength{\tabcolsep}{5pt}\renewcommand{\arraystretch}{1.15}
\begin{longtable}{>{\raggedright\arraybackslash}p{\dimexpr 0.1884\linewidth-2\tabcolsep\relax}>{\raggedright\arraybackslash}p{\dimexpr 0.3955\linewidth-2\tabcolsep\relax}>{\raggedright\arraybackslash}p{\dimexpr 0.4160\linewidth-2\tabcolsep\relax}}
\caption{Agreement of ACT run 2 with run 1 by the rules fixed on 4 Dec.}\\
\toprule
\textbf{Test} & \textbf{Rule} & \textbf{Result} \\
\midrule
\endfirsthead
\toprule
\textbf{Test} & \textbf{Rule} & \textbf{Result} \\
\midrule
\endhead
Level of success & Plateau within 15 points at every level & Fails at S025 (62.5\% against 32.9\%); the other four levels within 5 points \\
Ordering & Same order of levels, ties within 10 points & Fails on the strict reading because of S025; no pair reversed \\
Hold-out error & Within 5\% at 4$\times$ at every level & Passes at every level, S025 included (9.10\textdegree{} against 9.02\textdegree{}) \\
\bottomrule
\end{longtable}}

The pre-specification said nothing would be re-run to resolve a disagreement. We departed from that, and wrote the departure and its reading rules down before acting (8 Dec):

\begin{itemize}
\item \textbf{Is the gap in the evaluation or the training?} Runs 1 and 2 had been evaluated under different LeRobot versions and GPU drivers. The six S025 plateau models were re-evaluated together under one set-up. Run 1 gave 61.7\% (originally 62.5\%) and run 2 gave 40.0\% (originally 32.9\%): a gap of 21.7 points, above the 15-point rule, so the difference lies in the trained models.
\item \textbf{Which run is unusual?} Run 3's S025 plateau is 51.2\%: within 15 points of run 1 and not of run 2. By the rule, run 2 is the one flagged at S025; three runs cannot establish which is unusual, and all three are kept in every pooled figure. Run 3 itself is 14.2 points below run 1 at S012 and 13.3 above at S100, close to the 15-point line both times. On the hold-out rule, run 3 is 5.2\% above run 1 at S025 at 4$\times$ (9.57\textdegree{} against 9.10\textdegree{}), just outside the 5\% tolerance, and inside it at the other four levels ($-$4.1 to +3.2\%).
\end{itemize}

Run 1 was trained on a different GPU type (A10G) from runs 2 and 3 (A100), with the same code commit, data and arguments. Run 3 sides with run 1 at S025, which speaks against hardware as the cause, but one A10G run and two A100 runs cannot separate hardware from run-to-run variation.

\subsection*{7.3 What a single run can support}\phantomsection\addcontentsline{toc}{subsection}{7.3 What a single run can support}

The rollout-only 95\% interval from 240 rollouts is about $\pm$6 points. It describes how well those rollouts measure those three checkpoints of one run. A second model from the same recipe can sit 30 points away on the same ten placements. For SmolVLA and $\pi_{0.5}$ we have one run per level; if their run-to-run variation resembles ACT's, differences between neighbouring cells or neighbouring data levels in sections 8.2 and 8.1 are not established, and only the broad shapes are: success rising with data, the plateau in training length for SmolVLA, and the fall with training for $\pi_{0.5}$ at low data, which spans 30 points across four consecutive cells at two levels and reappears at about half that size on new placements (section 10.3).

Four separately trained ACT models exist at S050 1$\times$ (the three runs and one pre-specified replicate; run 3 and the replicate share seed 20261103, so the four cover three seeds; the two models that share a seed score 58 and 63 of 80, so the seed alone does not fix the outcome of training): 70.0\%, 63.8\%, 72.5\% and 78.8\% in the twin, and 8.58\textdegree{}, 8.51\textdegree{}, 8.63\textdegree{} and 8.60\textdegree{} in hold-out error, a spread of 1.4\%. The two models that share a seed were both trained on Vega (A100), as separate runs from scratch. Their 8-step hold-out errors are nearly equal (5.021\textdegree{} and 5.027\textdegree{}, against 4.400\textdegree{} and 4.831\textdegree{} for the other two seeds), which suggests that short-horizon error is set largely by the seed, while their twin success still differs by 5 of 80. The pre-specified replicates for SmolVLA and $\pi_{0.5}$ (seeds 20261102 and 20261103 at S050 1$\times$) were trained after the grid. In the twin the three $\pi_{0.5}$ models score 93.8\%, 95.0\% and 88.8\% (75, 76 and 71 of 80), a range of 6.2 points. The three SmolVLA models score 52.5\%, 48.8\% and 66.2\% (42, 39 and 53 of 80), a range of 17.5 points; ACT's four span 15.0 points. One model's 95\% interval is about $\pm$10 points and its measured re-run noise is up to 12.5 points. Highest against lowest gives +6.2 points for $\pi_{0.5}$ (95\% interval $-$2.6 to +15.5), +17.5 for SmolVLA (+2.2 to +31.7) and +15.0 for ACT (+1.0 to +28.3); these are the extremes of three or four models, so they overstate a typical pair. $\pi_{0.5}$ at this point is as repeatable as its rollouts allow us to see; SmolVLA and ACT vary somewhat more than rollouts alone explain. Offline the models are nearly indistinguishable: hold-out error is 5.565\textdegree{}, 5.548\textdegree{} and 5.532\textdegree{} for the three SmolVLA models and 4.912\textdegree{}, 4.900\textdegree{} and 4.929\textdegree{} for the three $\pi_{0.5}$ models, a spread of 0.6\% in each case. For SmolVLA a 0.6\% spread in error sits beside a 17.5-point spread in success, the same pattern as ACT. These give one point of run-to-run evidence per policy; they do not replicate the surfaces.

\subsection*{7.4 Where two runs differ}\phantomsection\addcontentsline{toc}{subsection}{7.4 Where two runs differ}

The 25-demonstration level has the largest plateau range between runs. Single cells differ by more: at 50 demonstrations and 0.25$\times$ the three runs score 42, 3 and 60 of 80. We examine the 25-demonstration checkpoints at 100,000 steps. We selected this comparison after seeing the results, because of the large gap between runs 1 and 2: run 1 succeeds in 60 of 80 rollouts and run 2 in 33 (run 3: 43). The gap is not spread over the placements. On four of the ten (N02, N06, N07 and N09) run 1 succeeds in 32 of 32 rollouts and run 2 in 4 of 32; on the other six they score 28 and 29 of 48, and on N00 and N01 run 2 is the better one (15 against 9 of 16). The re-evaluation under one set-up (section 7.2) gave the same split on the four placements, 31 against 3 of 32. These four placements were singled out after the results were seen.

The two models differ in acquiring the ball, not in carrying it. Run 1 gripped the ball in 63 of 80 rollouts and delivered 60; run 2 gripped it in 34 and delivered 33, and needed 5.4 grasp attempts per rollout against 3.5. At the first detected gripper close we record the lateral offset between the ball and the grasp point: the sideways coordinate of the ball position minus that of the grasp point, in the world frame, in mm, positive when the ball is to the left of the grasp point. The close is detected as the first time the gripper command falls below 18 after having been above 22. That event was found in all 80 rollouts of run 1 and in 74 of run 2. A rollout without it may still have closed the gripper, so a missing value does not mean that no close took place. The median signed offset is 6.0 mm for run 1 and 28.8 mm for run 2 (run 3: 8.4 mm); in the 74 matched rollouts it is larger for run 2 in 70, by a median 25.9 mm. As a measure of accuracy, the median absolute lateral error is 15.6 mm for run 1 and 28.8 mm for run 2, larger for run 2 in 62 of the 74, by a median 19.8 mm. The evidence places the difference at acquisition. Whether it comes from the seed, the optimisation history or the GPU is not known.

\textbf{Hold-out error over shorter horizons (exploratory).} Over the full 100-action chunk the hold-out errors of the two models are 9.10\textdegree{} and 9.02\textdegree{} (run 3: 9.57\textdegree{}). Over the first 8 predicted actions they are 5.58\textdegree{} and 6.58\textdegree{} (run 3: 7.30\textdegree{}), 17.9\% higher for run 2, and over the first 24 actions 6.63\textdegree{} and 7.20\textdegree{} (run 3: 7.87\textdegree{}), 8.5\% higher. The shorter windows favour run 1, here and at 25,000 and 50,000 steps. They measure the start of each prediction, not the grasp, and they rank run 3 below run 2 although run 3 succeeded more often on the original placements. This is a clue about what averaging over the chunk hides, not a selection rule (section 9.2).

With the placement as the unit, the gap of 33.8 points has a 95\% interval of $-$4.0 to +71.5 points (paired t over the ten placements, p = 0.074; exact sign-flip p = 0.078). Under standard conditions alone it is 35.0 points ($-$9.8 to +79.8; t-test p = 0.11, sign-flip p = 0.17). The gap is large and rests on a few placements. Section 10.3 tests it, and the aiming offset, on placements that played no part in this reading.

\section*{8. Results: success surfaces}\phantomsection\addcontentsline{toc}{section}{8. Results: success surfaces}

All success rates in this section are twin success over 80 rollouts per model unless stated. Sections 8.1 to 8.3 report the grid itself; section 8.4 reports the pre-specified surface fit and the minimum training per level.

\subsection*{8.1 Demonstrations set the level}\phantomsection\addcontentsline{toc}{subsection}{8.1 Demonstrations set the level}

Plateau success (1$\times$, 2$\times$ and 4$\times$ pooled) rises with demonstrations for every policy, apart from a 1-point dip for ACT at the last level. Each policy is shown as scored and, beside it, with a red ball in the basket counted as a failure (section 5):

{\footnotesize\setlength{\tabcolsep}{4pt}\renewcommand{\arraystretch}{1.15}
\begin{longtable}{>{\raggedright\arraybackslash}p{\dimexpr 0.2084\linewidth-2\tabcolsep\relax}>{\raggedright\arraybackslash}p{\dimexpr 0.1793\linewidth-2\tabcolsep\relax}>{\raggedright\arraybackslash}p{\dimexpr 0.2430\linewidth-2\tabcolsep\relax}>{\raggedright\arraybackslash}p{\dimexpr 0.0739\linewidth-2\tabcolsep\relax}>{\raggedright\arraybackslash}p{\dimexpr 0.0739\linewidth-2\tabcolsep\relax}>{\raggedright\arraybackslash}p{\dimexpr 0.0739\linewidth-2\tabcolsep\relax}>{\raggedright\arraybackslash}p{\dimexpr 0.0739\linewidth-2\tabcolsep\relax}>{\raggedright\arraybackslash}p{\dimexpr 0.0739\linewidth-2\tabcolsep\relax}}
\caption{Plateau success (\%) by data level, as scored and with a red ball in the basket counted as a failure.}\\
\toprule
\textbf{Policy} & \textbf{Rollouts per level} & \textbf{Scoring} & \textbf{S012} & \textbf{S025} & \textbf{S050} & \textbf{S100} & \textbf{S200} \\
\midrule
\endfirsthead
\toprule
\textbf{Policy} & \textbf{Rollouts per level} & \textbf{Scoring} & \textbf{S012} & \textbf{S025} & \textbf{S050} & \textbf{S100} & \textbf{S200} \\
\midrule
\endhead
ACT, three runs pooled & 720 & As scored & 24.4 & 48.9 & 66.7 & 83.8 & 82.8 \\
 &  & Red ball counted as failure & 23.3 & 48.1 & 66.4 & 83.2 & 82.8 \\
SmolVLA, one run & 240 & As scored & 15.0 & 55.8 & 60.4 & 73.8 & 78.8 \\
 &  & Red ball counted as failure & 15.0 & 55.8 & 60.4 & 73.8 & 78.8 \\
$\pi_{0.5}$, one run & 240 & As scored & 43.8 & 80.4 & 87.5 & 92.5 & 99.2 \\
 &  & Red ball counted as failure & 43.8 & 79.6 & 87.5 & 92.5 & 99.2 \\
\bottomrule
\end{longtable}}

\begin{figure}[!htb]
\centering
\includegraphics[width=0.62\linewidth]{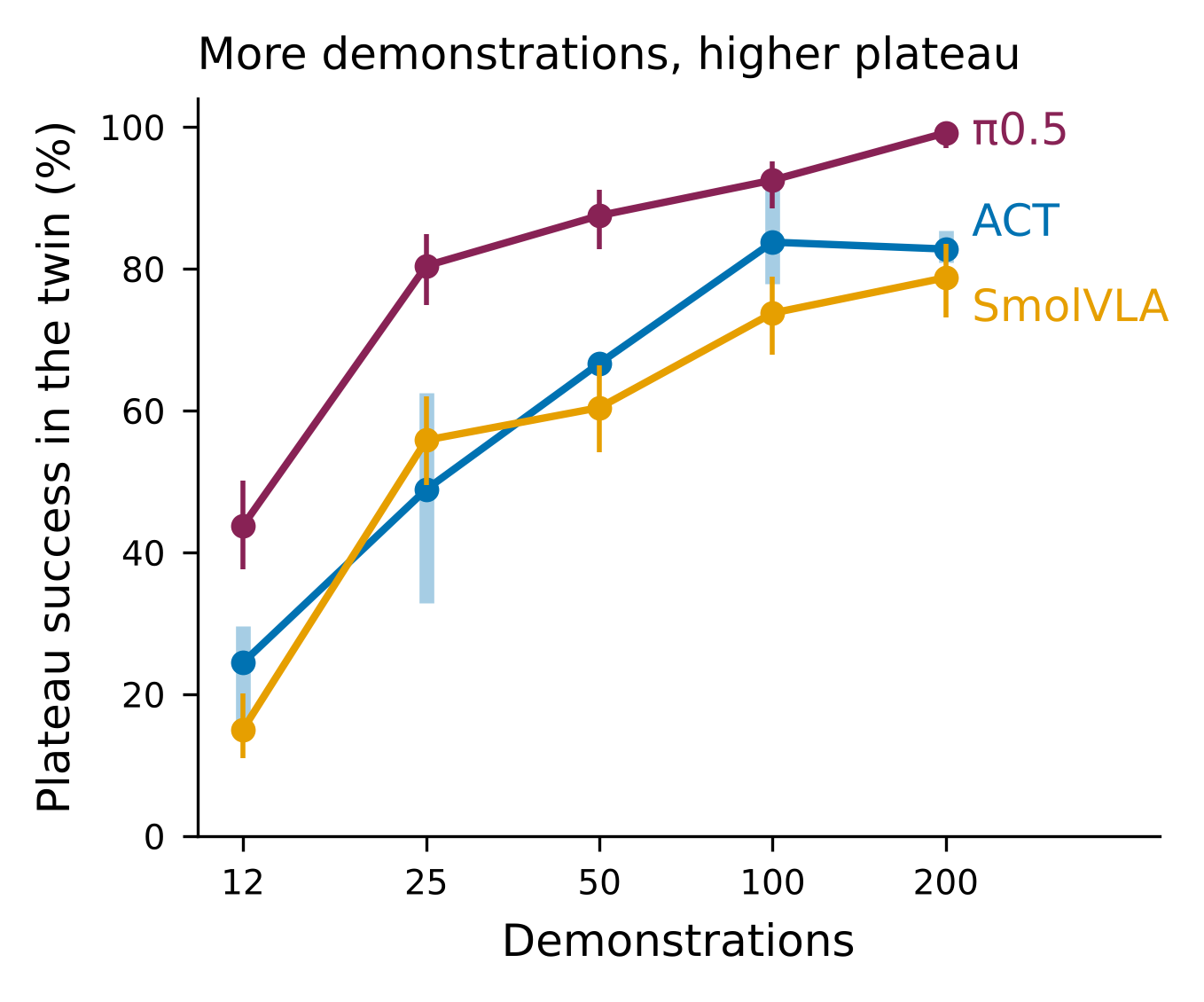}
\par\vspace{4pt}
\begin{minipage}{\linewidth}\small \textbf{Figure }\textbf{5}\textbf{.} Plateau success in the twin (1$\times$, 2$\times$ and 4$\times$ training pooled) against demonstrations. ACT is the pool of three runs (720 rollouts per point); its wide bars span the lowest and highest single run. SmolVLA and $\pi_{0.5}$ are one run each (240 rollouts per point) with rollout-only 95\% Wilson intervals.\end{minipage}
\end{figure}

$\pi_{0.5}$ is highest at every level, by 9 to 32 points over ACT. Its lead is largest with little data (80\% against 49\% at 25 demonstrations), in line with the first study's bench result that $\pi_{0.5}$ was strongest when data was scarce. ACT and SmolVLA are not separable: they differ by 4 to 10 points, less than ACT differs from itself across runs (section 7). ACT gains nothing from 100 to 200 demonstrations (84\% and 83\%); SmolVLA and $\pi_{0.5}$ still gain 5 to 7 points. The 99\% for $\pi_{0.5}$ at 200 demonstrations is a twin figure. The twin idealises the grasp and ran about 25 points above the bench on the three retained smoke-test models (section 6), so it is not a prediction of bench success.

\textbf{At equal step counts.} The centre grows with the data level, so the comparison above mixes data and steps. Where two levels share a tested step count, the data effect stands alone. At 40,000 steps ACT succeeds in 63 of 240 rollouts with 12 demonstrations and in 191 of 240 with 200 (three runs). At 6,000 steps $\pi_{0.5}$ scores 34, 75 and 79 of 80 with 12, 50 and 200 demonstrations. At 5,000 steps SmolVLA scores 15 of 80 with 12 demonstrations and 41 of 80 with 25. The experiment does not price a demonstration against a training step.

\subsection*{8.2 Training length matters less on average, and differently per policy}\phantomsection\addcontentsline{toc}{subsection}{8.2 Training length matters less on average, and differently per policy}

\textbf{ACT.} Success by training length, pooled over three runs (240 rollouts per cell):

{\footnotesize\setlength{\tabcolsep}{4pt}\renewcommand{\arraystretch}{1.15}
\begin{longtable}{>{\raggedright\arraybackslash}p{\dimexpr 0.1923\linewidth-2\tabcolsep\relax}>{\raggedright\arraybackslash}p{\dimexpr 0.1923\linewidth-2\tabcolsep\relax}>{\raggedright\arraybackslash}p{\dimexpr 0.1538\linewidth-2\tabcolsep\relax}>{\raggedright\arraybackslash}p{\dimexpr 0.1538\linewidth-2\tabcolsep\relax}>{\raggedright\arraybackslash}p{\dimexpr 0.1538\linewidth-2\tabcolsep\relax}>{\raggedright\arraybackslash}p{\dimexpr 0.1538\linewidth-2\tabcolsep\relax}}
\caption{ACT: success (\%) by data level and training length, three runs pooled.}\\
\toprule
\textbf{Level} & \textbf{0.25$\times$} & \textbf{0.5$\times$} & \textbf{1$\times$} & \textbf{2$\times$} & \textbf{4$\times$} \\
\midrule
\endfirsthead
\toprule
\textbf{Level} & \textbf{0.25$\times$} & \textbf{0.5$\times$} & \textbf{1$\times$} & \textbf{2$\times$} & \textbf{4$\times$} \\
\midrule
\endhead
S012 & 2.9 & 7.5 & 23.3 & 26.2 & 23.8 \\
S025 & 3.8 & 32.1 & 39.2 & 50.8 & 56.7 \\
S050 & 43.8 & 60.8 & 68.8 & 67.9 & 63.3 \\
S100 & 49.2 & 67.5 & 85.4 & 82.5 & 83.3 \\
S200 & 14.2 & 77.9 & 79.6 & 82.5 & 86.2 \\
Mean & 22.8 & 49.2 & 59.2 & 62.0 & 62.7 \\
\bottomrule
\end{longtable}}

Most of the gain arrives by 1$\times$: the mean rises 10 points from 0.5$\times$ to 1$\times$ and 3.4 points from 1$\times$ to 4$\times$ (before rounding; 9.2, 0.0 and 1.0 points in the three runs). The average hides larger changes at single levels: from 1$\times$ to 4$\times$ success rises 17.5 points at S025, in each of the three runs (by 28.8, 16.2 and 7.5 points), and falls 5.4 points at S050, also in each run. With 50 demonstrations or more, 0.5$\times$ is already within about 10 points of the best cell at S050 and S200; at S100 it is 18 points below the 1$\times$ cell (67.5\% against 85.4\%). S025 rises most through 4$\times$ and S200 also rises, by 6.7 points; S025 is the level that repeats worst between runs. In the first run, an exploratory extension scored 279, 246, 252 and 269 of 400 at 5$\times$, 6$\times$, 7$\times$ and 8$\times$, against 273 of 400 at 4$\times$: training ACT up to eight times the centre, 256 passes over the data at S012, brought no consistent improvement in this run.

\textbf{SmolVLA.} One run, cool-down models:

{\footnotesize\setlength{\tabcolsep}{4pt}\renewcommand{\arraystretch}{1.15}
\begin{longtable}{>{\raggedright\arraybackslash}p{\dimexpr 0.1923\linewidth-2\tabcolsep\relax}>{\raggedright\arraybackslash}p{\dimexpr 0.1923\linewidth-2\tabcolsep\relax}>{\raggedright\arraybackslash}p{\dimexpr 0.1538\linewidth-2\tabcolsep\relax}>{\raggedright\arraybackslash}p{\dimexpr 0.1538\linewidth-2\tabcolsep\relax}>{\raggedright\arraybackslash}p{\dimexpr 0.1538\linewidth-2\tabcolsep\relax}>{\raggedright\arraybackslash}p{\dimexpr 0.1538\linewidth-2\tabcolsep\relax}}
\caption{SmolVLA: success (\%) by data level and training length.}\\
\toprule
\textbf{Level} & \textbf{0.25$\times$} & \textbf{0.5$\times$} & \textbf{1$\times$} & \textbf{2$\times$} & \textbf{4$\times$} \\
\midrule
\endfirsthead
\toprule
\textbf{Level} & \textbf{0.25$\times$} & \textbf{0.5$\times$} & \textbf{1$\times$} & \textbf{2$\times$} & \textbf{4$\times$} \\
\midrule
\endhead
S012 & 12.5 & 13.8 & 18.8 & 12.5 & 13.8 \\
S025 & 23.8 & 50.0 & 51.2 & 58.8 & 57.5 \\
S050 & 7.5 & 30.0 & 52.5 & 60.0 & 68.8 \\
S100 & 30.0 & 67.5 & 72.5 & 75.0 & 73.8 \\
S200 & 65.0 & 65.0 & 81.2 & 78.8 & 76.2 \\
Mean & 27.8 & 45.2 & 55.2 & 57.0 & 58.0 \\
\bottomrule
\end{longtable}}

The pattern is ACT's: a 10-point gain to 1$\times$ and under 3 points beyond. With 12 demonstrations SmolVLA stays at 13 to 19\% at every length; more training does not compensate for too little data. S050 is the one level still rising at 4$\times$ (16.2 points above 1$\times$), so the small average does not mean a flat response at every level.

\textbf{$\pi_{0.5}$.} One run, cool-down models with EMA weights:

{\footnotesize\setlength{\tabcolsep}{4pt}\renewcommand{\arraystretch}{1.15}
\begin{longtable}{>{\raggedright\arraybackslash}p{\dimexpr 0.1724\linewidth-2\tabcolsep\relax}>{\raggedright\arraybackslash}p{\dimexpr 0.2414\linewidth-2\tabcolsep\relax}>{\raggedright\arraybackslash}p{\dimexpr 0.1379\linewidth-2\tabcolsep\relax}>{\raggedright\arraybackslash}p{\dimexpr 0.1379\linewidth-2\tabcolsep\relax}>{\raggedright\arraybackslash}p{\dimexpr 0.1724\linewidth-2\tabcolsep\relax}>{\raggedright\arraybackslash}p{\dimexpr 0.1379\linewidth-2\tabcolsep\relax}}
\caption{$\pi_{0.5}$: success (\%) by data level and training length.}\\
\toprule
\textbf{Level} & \textbf{0.25$\times$} & \textbf{0.5$\times$} & \textbf{1$\times$} & \textbf{2$\times$} & \textbf{4$\times$} \\
\midrule
\endfirsthead
\toprule
\textbf{Level} & \textbf{0.25$\times$} & \textbf{0.5$\times$} & \textbf{1$\times$} & \textbf{2$\times$} & \textbf{4$\times$} \\
\midrule
\endhead
S012 & not trained & 67.5 & 51.2 & 42.5 & 37.5 \\
S025 & not trained & 93.8 & 91.2 & 86.2 & 63.8 \\
S050 & 98.8 & 93.8 & 93.8 & 90.0 & 78.8 \\
S100 & 98.8 & 93.8 & 91.2 & 95.0 & 91.2 \\
S200 & 98.8 & 98.8 & 98.8 & 100.0 & 98.8 \\
\bottomrule
\end{longtable}}

$\pi_{0.5}$ behaves differently. At the four lower data levels its shortest training is its best, and success falls with further training when data is scarce: by 30 points at S012 and S025 between 0.5$\times$ and 4$\times$, and by 20 points at S050 between 0.25$\times$ and 4$\times$. At S100 the fall is 7.5 points and not monotone (95.0\% at 2$\times$), and at S200 every length scores 79 or 80 of 80. At S050, 1,500 steps (about 2.2 passes over the data) reach 79 of 80. The grid therefore did not bracket $\pi_{0.5}$'s optimum from below: at 12 to 100 demonstrations the least training that reaches its best success is at or below our shortest point. These falls come from one training run per cell on ten placements. With the placement as the unit, the S012 and S025 falls have 95\% intervals of $-$56.7 to $-$3.3 and $-$55.4 to $-$4.6 points (paired t over the ten placements, p = 0.032 and 0.025; exact sign-flip p = 0.047 and 0.063), and on 40 new placements they are 17.5 and 12.5 points (section 10.3). The loss is in gripping: at S012 the ball was gripped in 54 rollouts at 0.5$\times$ and 30 at 4$\times$, and every grip was delivered; at S025 grips fell from 75 to 52 and deliveries from 75 to 51. Leaving out any one placement keeps both falls between 23.6 and 37.5 points. The offline scores move the same way (section 9).

\begin{figure}[!htb]
\centering
\includegraphics[width=1.00\linewidth]{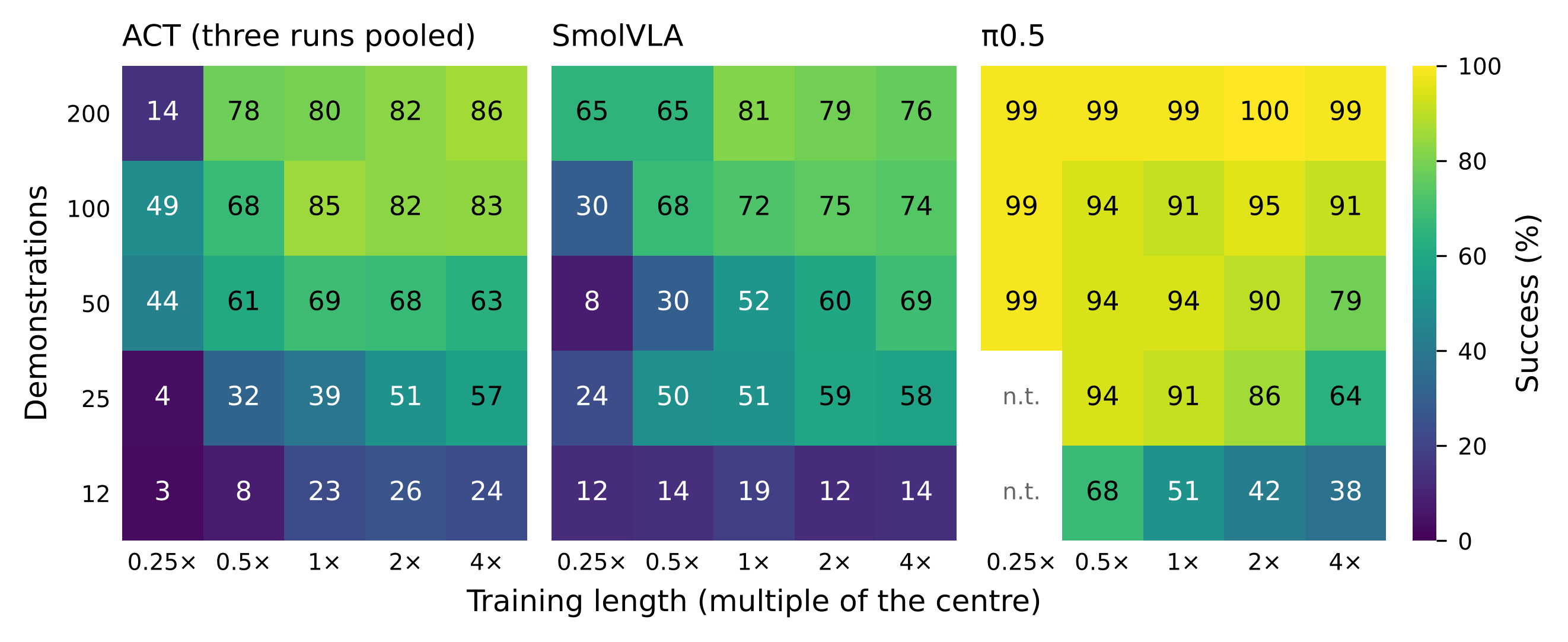}
\par\vspace{4pt}
\begin{minipage}{\linewidth}\small \textbf{Figure }\textbf{6}\textbf{.} Success surfaces: twin success (\%) by demonstrations and training length. ACT cells pool three runs (240 rollouts); SmolVLA and $\pi_{0.5}$ cells are one model (80 rollouts). n.t.: not trained.\end{minipage}
\end{figure}

\subsection*{8.3 What this means for the estimated optima}\phantomsection\addcontentsline{toc}{subsection}{8.3 What this means for the estimated optima}

The centres fixed before training were close for ACT and SmolVLA: averaged over data levels, success is flat within the noise from 1$\times$ upward, and 0.5$\times$ costs about 10 points. For $\pi_{0.5}$ the centres (3,000 to 12,000 steps) were too long by at least a factor of two to four when data is scarce. Section 8.4 gives the formal estimate of the minimum training per level, with intervals.

\subsection*{8.4 The fitted surfaces (pre-specified analysis)}\phantomsection\addcontentsline{toc}{subsection}{8.4 The fitted surfaces (pre-specified analysis)}

The pre-specified model was fitted per policy. Success is a logistic function of relative training length u (log2 steps measured from a straight line through the policy's five centres), log2 demonstrations e (centred at 50), their product and their squares, with effects for the ten placements and the seven twin conditions and a random intercept per training run. The pre-specified set is run 1 plus the two pre-specified S050 1$\times$ replicates (the 25 grid models and the two replicates for ACT and SmolVLA, 27 models; 23 and two for $\pi_{0.5}$, 25 models; seven training runs each, one per data level and the two replicates). ACT is also fitted on all three runs (76 models, 16 training runs), which is exploratory. The prior on the run-level spread was computed from the first study's per-seed bench blocks as pre-specified, but late (section 11.1).

In symbols: logit P(success) = $\beta$$_{0}$ + $\beta$$_{1}$u + $\beta$$_{2}$e + $\beta$$_{3}$ue + $\beta$$_{4}$u\textsuperscript{2} + $\beta$$_{5}$e\textsuperscript{2} + placement effect + condition effect + run intercept. The intercept and all fixed effects have Normal(0, 2.5) priors, with u and e terms standardised first; the run intercepts are Normal(0, $\sigma$) with a half-normal prior on $\sigma$ whose scale is given in section 11.1. The e coefficient is the local slope in log-odds per doubling of demonstrations at u = 0, along the line through the centres. It is not the effect of doubling the data at a fixed number of steps, which also changes u. The model was sampled with NUTS (four chains, 1,000 warm-up and 1,000 kept draws each). Across the four fits the largest R-hat is 1.007 and the smallest effective sample size 840, with no divergences. A run intercept shifts a whole run up or down; it cannot represent runs whose curves cross, which Figure 4 shows they do.

Coefficients on the logit scale, posterior median with 95\% interval:

{\footnotesize\setlength{\tabcolsep}{4pt}\renewcommand{\arraystretch}{1.15}
\begin{longtable}{>{\raggedright\arraybackslash}p{\dimexpr 0.1769\linewidth-2\tabcolsep\relax}>{\raggedright\arraybackslash}p{\dimexpr 0.1438\linewidth-2\tabcolsep\relax}>{\raggedright\arraybackslash}p{\dimexpr 0.1288\linewidth-2\tabcolsep\relax}>{\raggedright\arraybackslash}p{\dimexpr 0.1339\linewidth-2\tabcolsep\relax}>{\raggedright\arraybackslash}p{\dimexpr 0.1438\linewidth-2\tabcolsep\relax}>{\raggedright\arraybackslash}p{\dimexpr 0.1438\linewidth-2\tabcolsep\relax}>{\raggedright\arraybackslash}p{\dimexpr 0.1288\linewidth-2\tabcolsep\relax}}
\caption{Coefficients of the fitted surfaces (logit scale).}\\
\toprule
\textbf{Data set} & \textbf{u} & \textbf{e} & \textbf{u·e} & \textbf{u\textsuperscript{2}} & \textbf{e\textsuperscript{2}} & \textbf{Run SD} \\
\midrule
\endfirsthead
\toprule
\textbf{Data set} & \textbf{u} & \textbf{e} & \textbf{u·e} & \textbf{u\textsuperscript{2}} & \textbf{e\textsuperscript{2}} & \textbf{Run SD} \\
\midrule
\endhead
ACT, pre-specified set & 0.62 (0.53 to 0.70) & 0.72 (0.45 to 0.95) & 0.00 ($-$0.06 to 0.06) & $-$0.20 ($-$0.26 to $-$0.13) & $-$0.21 ($-$0.39 to $-$0.04) & 0.22 (0.01 to 0.87) \\
SmolVLA & 0.45 (0.37 to 0.54) & 0.81 (0.25 to 1.31) & 0.04 ($-$0.03 to 0.10) & $-$0.23 ($-$0.30 to $-$0.16) & $-$0.14 ($-$0.48 to 0.25) & 0.69 (0.32 to 1.70) \\
$\pi_{0.5}$ & $-$0.58 ($-$0.77 to $-$0.40) & 1.20 (0.53 to 1.76) & 0.15 (0.02 to 0.27) & $-$0.01 ($-$0.15 to 0.14) & $-$0.13 ($-$0.52 to 0.30) & 0.74 (0.30 to 1.80) \\
ACT, three runs (exploratory) & 0.57 (0.53 to 0.62) & 0.80 (0.60 to 1.00) & 0.02 ($-$0.01 to 0.06) & $-$0.27 ($-$0.31 to $-$0.23) & $-$0.26 ($-$0.41 to $-$0.11) & 0.50 (0.33 to 0.82) \\
\bottomrule
\end{longtable}}

The demonstrations effect at the centre (e) is positive for every policy, and its interval excludes zero. For ACT this was the pre-specified gate (0.72, 0.45 to 0.95); it is reported here, no staged bench having followed. ACT and SmolVLA share a shape: success rises with training and bends over (u\textsuperscript{2} clearly negative). $\pi_{0.5}$ does not: across the sampled band its success falls with training (u negative, no curvature), less steeply with more data (u·e positive). In the secondary fit, a GEE clustered by model, the demonstrations effect is the same size, but its design-effect-inflated interval includes zero at an intra-run correlation of 0.3 for all three pre-specified sets (ACT $-$0.12 to 1.54), and for $\pi_{0.5}$ from 0.2. With one training run per level the pre-specified design cannot separate the demonstrations effect from run-to-run differences without the prior; ACT's three runs can (0.25 to 1.34 at 0.3).

\begin{figure}[!htb]
\centering
\includegraphics[width=1.00\linewidth]{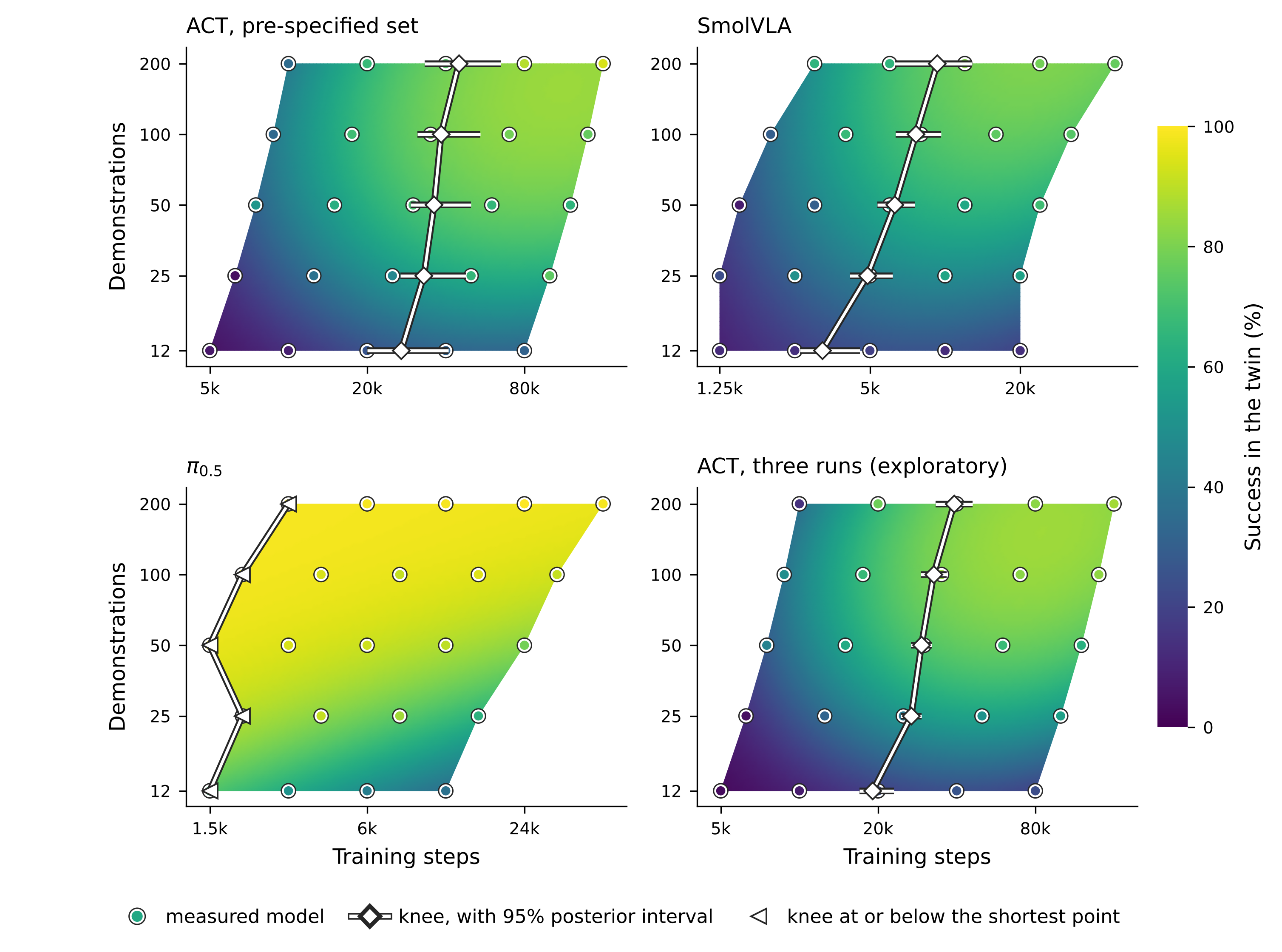}
\par\vspace{4pt}
\begin{minipage}{\linewidth}\small \textbf{Figure }\textbf{7}\textbf{.} Fitted success in the twin from the pre-specified hierarchical model, inside the sampled band of training lengths. Circles are measured models, filled with their observed success. Diamonds mark the knee per level, the fewest steps whose fitted success is within 5 points of that level's fitted maximum, with 95\% posterior intervals; a triangle marks a knee at or below the shortest sampled length. Lower right: ACT refitted on all three runs (exploratory). The knee is read from the fitted surface and is conditional on that model (see text).\end{minipage}
\end{figure}

\textbf{Minimum training (the knee).} Steps, read from the posterior-mean surface, with 95\% intervals from the knee computed on each of the 4,000 posterior draws of the same model. The run effect is set to zero, so the intervals describe a reference run with no run effect, not a new run:

{\footnotesize\setlength{\tabcolsep}{5pt}\renewcommand{\arraystretch}{1.15}
\begin{longtable}{>{\raggedright\arraybackslash}p{\dimexpr 0.2427\linewidth-2\tabcolsep\relax}>{\raggedright\arraybackslash}p{\dimexpr 0.2254\linewidth-2\tabcolsep\relax}>{\raggedright\arraybackslash}p{\dimexpr 0.1957\linewidth-2\tabcolsep\relax}>{\raggedright\arraybackslash}p{\dimexpr 0.1822\linewidth-2\tabcolsep\relax}>{\raggedright\arraybackslash}p{\dimexpr 0.1541\linewidth-2\tabcolsep\relax}}
\caption{Minimum training per data level (the knee), in steps, with 95\% posterior intervals.}\\
\toprule
\textbf{Demonstrations} & \textbf{ACT, pre-specified set} & \textbf{ACT, three runs} & \textbf{SmolVLA} & \textbf{$\pi_{0.5}$} \\
\midrule
\endfirsthead
\toprule
\textbf{Demonstrations} & \textbf{ACT, pre-specified set} & \textbf{ACT, three runs} & \textbf{SmolVLA} & \textbf{$\pi_{0.5}$} \\
\midrule
\endhead
12 & 27.0k (20.0k to 40.9k) & 19.1k (17.0k to 23.0k) & 3.2k (2.6k to 4.6k) & at or below 1.5k \\
25 & 33.0k (26.8k to 47.7k) & 26.8k (24.4k to 29.4k) & 4.9k (4.2k to 6.2k) & at or below 2k \\
50 & 36.1k (29.3k to 49.9k) & 29.3k (26.7k to 32.2k) & 6.3k (5.3k to 7.6k) & at or below 1.5k \\
100 & 38.4k (31.2k to 54.3k) & 32.7k (29.1k to 36.7k) & 7.6k (6.3k to 9.6k) & at or below 2k \\
200 & 44.9k (33.2k to 65.0k) & 39.1k (33.2k to 45.9k) & 9.3k (6.3k to 12.9k) & at or below 3k \\
\bottomrule
\end{longtable}}

\begin{itemize}
\item \textbf{ACT and SmolVLA.} The knee sits close to the centre fixed before training: 1.1 to 1.35 times it for ACT's pre-specified set, 0.93 to 1.07 times with three runs, and 0.64 to 1.05 times for SmolVLA. The posterior intervals span a factor of 1.4 to 2.1 for the pre-specified sets. The pre-specified bootstrap, which resamples models within each run and refits a penalised maximum-likelihood surface, is kept as a sensitivity analysis and gives wider intervals (a factor of 2.2 to 5.3; at 12 demonstrations 15.9k to 55.3k for ACT and 1.6k to 8.5k for SmolVLA). The knee is a reading of a smooth fitted surface. The first tested length within 5 points of the best observed cell can be far from it (100k against a fitted 26.8k for ACT at 25 demonstrations with three runs, and 24k against 6.3k for SmolVLA at 50), so the knees are estimates under the model and not thresholds. They are conditional on the quadratic form and on the priors, and we checked three of those conditions. Training length enters the model relative to the straight line through the five centres. Because the model is a full quadratic, that is a change of coordinates and not a constraint: the data are free to place the optimum anywhere. Refitted with training length in absolute log steps, every knee is unchanged to the 100 steps reported, and the fitted optimum moves with data at a slope of 0.25 log-steps per log-demonstration for ACT (the centre line: 0.25) and 0.39 for SmolVLA (0.32). That the knee follows the centre line is therefore an estimate. What the model does assume is that one quadratic holds over the whole grid. Halving or doubling the scale of the run-level prior moves no knee by more than one step of the reading grid (about 2\%) and the demonstrations coefficient by at most 0.01. Adding a random effect per checkpoint, which lets single models depart from the smooth surface, keeps every knee within 6\% (27.6k to 44.9k for ACT, 3.0k to 9.5k for SmolVLA) and widens the intervals to a factor of 1.9 to 3.6: for example 22.8k to 67.5k for ACT at 25 demonstrations and 4.9k to 9.3k for SmolVLA at 50. $\pi_{0.5}$ stays censored at every level. That sensitivity fit had 17 divergent transitions in 4,000 draws for ACT and at most 2 for the others. For SmolVLA at 12 demonstrations a third of the draws have a fitted maximum under 20\%, where no knee is defined. Those draws are left out of its interval, and the slope below is computed in each draw from the levels that have a knee.
\item \textbf{$\pi_{0.5}$.} The knee is censored at every level: the shortest length tested is already within 5 points of the fitted best. This holds in at least 99.9\% of the posterior draws. The lower crossing is unresolved: its minimum training lies below our grid (1,500 to 3,000 steps), and the fine-tuning floor of the warm-up prevented testing shorter runs at 12 and 25 demonstrations.
\item \textbf{Does the knee move with data?} The slope of log knee steps on log demonstrations is 0.37 for SmolVLA (posterior interval 0.15 to 0.50; bootstrap 0.05 to 0.74): more demonstrations need more steps, at well under proportional growth. For ACT it is 0.17 (0.01 to 0.32; bootstrap $-$0.16 to 0.39) on the pre-specified set and 0.23 (0.13 to 0.30; bootstrap $-$0.03 to 0.42) with three runs: positive under the model, and not resolved from zero by the bootstrap. For $\pi_{0.5}$ it is undefined.
\item \textbf{Secondary readings.} A relative band (within 10\% of the maximum) moves the knees by up to about 30\%. The saturating fit, which cannot turn down, is unstable with five models per level (ACT knees from 12.8k to 78.2k) and is not reported here.
\item \textbf{Offline knee.} The fewest steps with hold-out error within 2\% of the level's lowest is later than the success knee for ACT at 12 to 50 demonstrations (2$\times$ the centre) and at the centre for 100 and 200. For $\pi_{0.5}$ hold-out error keeps improving to 0.5$\times$ at 100 and 200 demonstrations, where success is already at its ceiling.
\end{itemize}

\textbf{Success at constant passes over the data.} Fitted success along one line of constant exposure per policy (95\% interval for the fitted surface):

{\small\setlength{\tabcolsep}{5pt}\renewcommand{\arraystretch}{1.15}
\begin{longtable}{>{\raggedright\arraybackslash}p{\dimexpr 0.3481\linewidth-2\tabcolsep\relax}>{\raggedright\arraybackslash}p{\dimexpr 0.1999\linewidth-2\tabcolsep\relax}>{\raggedright\arraybackslash}p{\dimexpr 0.2414\linewidth-2\tabcolsep\relax}>{\raggedright\arraybackslash}p{\dimexpr 0.2106\linewidth-2\tabcolsep\relax}}
\caption{Fitted success at constant passes over the data.}\\
\toprule
\textbf{Demonstrations} & \textbf{ACT, 12 passes} & \textbf{SmolVLA, 20 passes} & \textbf{$\pi_{0.5}$, 12 passes} \\
\midrule
\endfirsthead
\toprule
\textbf{Demonstrations} & \textbf{ACT, 12 passes} & \textbf{SmolVLA, 20 passes} & \textbf{$\pi_{0.5}$, 12 passes} \\
\midrule
\endhead
12 & 10\% (5 to 17) & 12\% (3 to 34) & 69\% (46 to 89) \\
25 & 43\% (35 to 52) & 37\% (23 to 53) & 82\% (72 to 91) \\
50 & 71\% (64 to 78) & 61\% (46 to 75) & 91\% (83 to 96) \\
100 & 83\% (77 to 88) & 75\% (63 to 85) & 95\% (91 to 98) \\
200 & 85\% (75 to 91) & 80\% (58 to 93) & 97\% (90 to 100) \\
\bottomrule
\end{longtable}}

At equal exposure, success still rises with demonstrations for every policy. ACT flattens between 100 and 200 demonstrations (83\% to 85\%), which reads as a ceiling in this twin and not as under-training; $\pi_{0.5}$ keeps rising toward 97\%.

\textbf{Run-to-run spread and fit quality.} The run-level SD is 0.50 on the logit scale for ACT with three runs (0.33 to 0.82), about 12 points of success near 50\%. On the pre-specified sets it is barely identified for ACT (0.22, 0.01 to 0.87) and rests largely on the prior for SmolVLA and $\pi_{0.5}$. The smooth surface does not follow single cells: the root-mean-square gap between fitted and observed success per model is 7.5 points for ACT, 5.8 for SmolVLA and 3.2 for $\pi_{0.5}$, and the worst cells are short-training ones (ACT S050 at 0.25$\times$: 52.5\% observed against about 33\% fitted). The pre-specified contrast of 2$\times$ against 4$\times$ pairs the 80 rollouts of the two models, which treats rollouts that share a placement as independent. Read that way it finds no difference at any level for ACT or SmolVLA (all p $\geq$ 0.065), and a loss at 4$\times$ for $\pi_{0.5}$ at 25 demonstrations (86\% to 64\%, p \textless{} 0.001) and 50 (90\% to 79\%, p = 0.004). With the ten placements as the unit the two $\pi_{0.5}$ losses are 22.5 points (95\% interval 1.1 to 43.9; paired t-test p = 0.041, exact sign-flip p = 0.094) and 11.2 points ($-$0.3 to 22.8; p = 0.054 and 0.125), and no other contrast has a sign-flip p below 0.25. At 25 demonstrations the t-test is below the 5\% level and the sign-flip test is not; at 50 neither is. On ten placements these two losses are therefore suggestive at the placement level and clear only at the rollout level, and both readings are given. The rollout-paired test is an exact McNemar test, and the placement intervals are paired t intervals over the ten placements.

\section*{9. Results: offline action error against twin success}\phantomsection\addcontentsline{toc}{section}{9. Results: offline action error against twin success}

\subsection*{9.1 Hold-out error follows the data level}\phantomsection\addcontentsline{toc}{subsection}{9.1 Hold-out error follows the data level}

Hold-out action error (degrees, each policy's own chunk; not comparable between policies) at 1$\times$ and 4$\times$ training:

{\footnotesize\setlength{\tabcolsep}{4pt}\renewcommand{\arraystretch}{1.15}
\begin{longtable}{>{\raggedright\arraybackslash}p{\dimexpr 0.2059\linewidth-2\tabcolsep\relax}>{\raggedright\arraybackslash}p{\dimexpr 0.1765\linewidth-2\tabcolsep\relax}>{\raggedright\arraybackslash}p{\dimexpr 0.1471\linewidth-2\tabcolsep\relax}>{\raggedright\arraybackslash}p{\dimexpr 0.1176\linewidth-2\tabcolsep\relax}>{\raggedright\arraybackslash}p{\dimexpr 0.1176\linewidth-2\tabcolsep\relax}>{\raggedright\arraybackslash}p{\dimexpr 0.1176\linewidth-2\tabcolsep\relax}>{\raggedright\arraybackslash}p{\dimexpr 0.1176\linewidth-2\tabcolsep\relax}}
\caption{Hold-out action error (degrees) at 1$\times$ and 4$\times$ training.}\\
\toprule
\textbf{Policy} & \textbf{Length} & \textbf{S012} & \textbf{S025} & \textbf{S050} & \textbf{S100} & \textbf{S200} \\
\midrule
\endfirsthead
\toprule
\textbf{Policy} & \textbf{Length} & \textbf{S012} & \textbf{S025} & \textbf{S050} & \textbf{S100} & \textbf{S200} \\
\midrule
\endhead
ACT run 1 & 1$\times$ & 10.61 & 9.43 & 8.58 & 7.73 & 7.11 \\
ACT run 1 & 4$\times$ & 10.36 & 9.10 & 8.30 & 7.71 & 7.08 \\
SmolVLA & 1$\times$ & 6.72 & 6.37 & 5.56 & 5.23 & 4.88 \\
SmolVLA & 4$\times$ & 6.78 & 6.29 & 5.53 & 5.13 & 4.90 \\
$\pi_{0.5}$ & 1$\times$ & 5.77 & 5.36 & 4.91 & 4.60 & 4.46 \\
$\pi_{0.5}$ & 4$\times$ & 6.01 & 5.56 & 5.02 & 4.65 & 4.53 \\
\bottomrule
\end{longtable}}

Error falls with every doubling of demonstrations for all three policies, and across data levels it orders models as twin success does: the rank correlation between a level's mean hold-out error and its mean success is $-$0.9 to $-$1.0 for ACT runs 1 and 2, SmolVLA and $\pi_{0.5}$, and $-$0.82 for ACT run 3. Over the grid models of a run it is $-$0.78 (ACT run 1), $-$0.79 (ACT run 2), $-$0.77 (ACT run 3), $-$0.87 (SmolVLA) and $-$0.85 ($\pi_{0.5}$).

\subsection*{9.2 Within a level it tracks over-training but not run-to-run differences}\phantomsection\addcontentsline{toc}{subsection}{9.2 Within a level it tracks over-training but not run-to-run differences}

\begin{itemize}
\item \textbf{$\pi_{0.5}$'s over-training is visible offline.} At S012 hold-out error rises from 5.65\textdegree{} at 0.5$\times$ to 6.01\textdegree{} at 4$\times$ while success falls from 68\% to 38\%; at S025 it rises from 5.31\textdegree{} to 5.56\textdegree{} while success falls from 94\% to 64\%. At S100 and S200 error is flat within about 0.1\textdegree{} and success stays above 91\%. At S012 and S025 hold-out error would have chosen the right training length. At S100 it would not: the lowest error is at 2$\times$ and the highest success at 0.25$\times$.
\item \textbf{ACT's }\textbf{error keeps falling slightly while success is flat; SmolVLA's is flat too}\textbf{.} ACT's error falls by 2 to 4\% from 1$\times$ to 4$\times$ at the three lower levels while success changes by +0.4, +17.5 and $-$5.4 points. Lower hold-out error past 1$\times$ does not reliably buy success.
\item \textbf{Full-chunk error does not separate training}\textbf{ runs.} ACT runs 1 and 2 at S025 differ by 33.8 points in success at 4$\times$ and by 0.9\% in full-chunk hold-out error there (9.10\textdegree{} and 9.02\textdegree{}); over the plateau they differ by 29.6 points and 0.3\% (9.23\textdegree{} and 9.20\textdegree{}). Run 3 has the highest S025 error of the three (9.57\textdegree{}) and the middle success. Across the three runs, hold-out error at 4$\times$ agrees within about 6\% at every level (the widest spread, 6.1\%, is at S025, where run 3 is 5.2\% above run 1) while plateau success differs by up to 30 points. On 40 additional placements the gap between the two 100,000-step models narrowed to 5 points (section 10.3), and over the first 8 and 24 actions their errors do differ (section 7.4).
\end{itemize}

The gap between training-probe and hold-out error widens steadily with training at every level for every policy (for ACT at S012, from 7.9\textdegree{} at 0.25$\times$ to 9.8\textdegree{} at 8$\times$) without a matching fall in success for ACT or SmolVLA. A widening gap alone is not a sign that a policy has trained too long.

\textbf{Choosing a checkpoint by hold-out error.} For each of the 25 grid trajectories (three ACT runs, SmolVLA and $\pi_{0.5}$, at five data levels; five candidate models each, four for $\pi_{0.5}$ at 12 and 25 demonstrations) we compared the model with the lowest full-chunk hold-out error with the 1$\times$ model and with the best observed model. The lowest-error model scored 3.1 points above the 1$\times$ model on average (higher in 14 trajectories, equal in 5, lower in 6) and 4.0 points below the best observed model. Over the 20 trajectories without ACT run 3 the figures are 4.7 and 3.2 points. Selecting on the first 8 or 24 actions gains 1.8 and 1.9 points over 1$\times$. The choice can go wrong: at 200 demonstrations run 3’s lowest error picks the 2$\times$ model (54 of 80) over the 1$\times$ model (72 of 80). These are comparisons of single models inside the twin’s re-run noise, and the best observed candidate is itself picked on noise, so this is a description and not a recommendation.

\begin{figure}[!htb]
\centering
\includegraphics[width=1.00\linewidth]{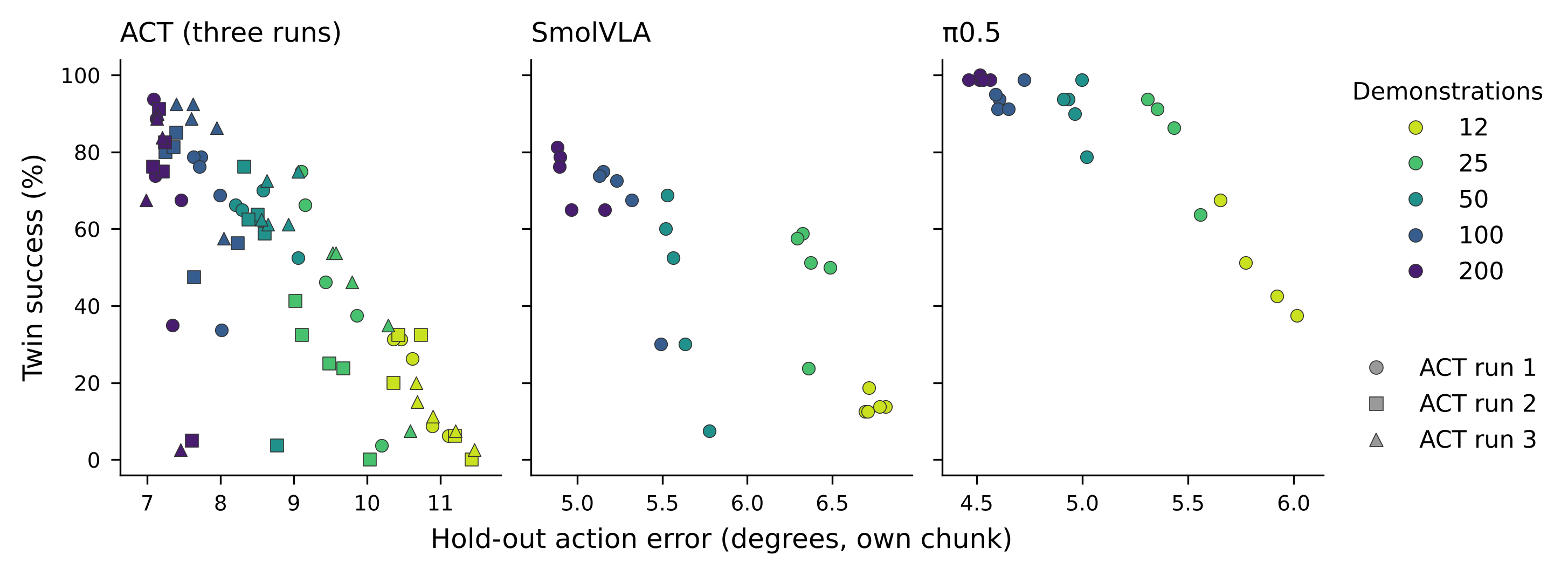}
\par\vspace{4pt}
\begin{minipage}{\linewidth}\small \textbf{Figure }\textbf{8}\textbf{.} Twin success against hold-out action error, one point per tested model, coloured by number of demonstrations. Error separates the data levels; within a level it says little about success for ACT and SmolVLA, and tracks it for $\pi_{0.5}$ at 12 and 25 demonstrations. Error is not comparable between panels. The ACT panel shows the 25 grid checkpoints of each of the three runs.\end{minipage}
\end{figure}

\subsection*{9.3 Schedule checks}\phantomsection\addcontentsline{toc}{subsection}{9.3 Schedule checks}

One plain cosine run per branched policy at S050 1$\times$, against the cool-down model ending at the same step. The pre-specified rule is agreement within 2\% in hold-out action error.

{\footnotesize\setlength{\tabcolsep}{4pt}\renewcommand{\arraystretch}{1.15}
\begin{longtable}{>{\raggedright\arraybackslash}p{\dimexpr 0.1302\linewidth-2\tabcolsep\relax}>{\raggedright\arraybackslash}p{\dimexpr 0.1665\linewidth-2\tabcolsep\relax}>{\raggedright\arraybackslash}p{\dimexpr 0.1513\linewidth-2\tabcolsep\relax}>{\raggedright\arraybackslash}p{\dimexpr 0.1341\linewidth-2\tabcolsep\relax}>{\raggedright\arraybackslash}p{\dimexpr 0.1206\linewidth-2\tabcolsep\relax}>{\raggedright\arraybackslash}p{\dimexpr 0.1564\linewidth-2\tabcolsep\relax}>{\raggedright\arraybackslash}p{\dimexpr 0.1409\linewidth-2\tabcolsep\relax}}
\caption{Cosine runs against cool-down models at S050.}\\
\toprule
\textbf{Policy} & \textbf{Hold-out error, cool-down} & \textbf{Hold-out error, cosine} & \textbf{Difference} & \textbf{Verdict by rule} & \textbf{Twin success, cool-down} & \textbf{Twin success, cosine} \\
\midrule
\endfirsthead
\toprule
\textbf{Policy} & \textbf{Hold-out error, cool-down} & \textbf{Hold-out error, cosine} & \textbf{Difference} & \textbf{Verdict by rule} & \textbf{Twin success, cool-down} & \textbf{Twin success, cosine} \\
\midrule
\endhead
SmolVLA & 5.565\textdegree{} & 5.564\textdegree{} & $-$0.01\% & Agrees & 52.5\% & 48.8\% \\
$\pi_{0.5}$ (EMA weights) & 4.912\textdegree{} & 4.771\textdegree{} & $-$2.9\% & Disagrees & 93.8\% & 97.5\% \\
\bottomrule
\end{longtable}}

SmolVLA's two schedules meet the 2\% tolerance on hold-out error. $\pi_{0.5}$'s cosine model is 2.9\% better offline, outside the rule (1.9\% on raw weights, inside it), and 3.7 points better in the twin, which is within rollout noise. By the pre-specified consequence nothing is re-run: $\pi_{0.5}$'s surface is to be read as its surface under the branched schedule, which may slightly understate a full cosine run. The second SmolVLA cosine check (3,000 steps, the S050 0.5$\times$ point) scores 30.0\% in the twin (24 of 80), the same count as the cool-down model at that step (24 of 80; difference 0.0 points, 95\% interval $-$14.0 to +14.0). Its hold-out error, which is what the pre-specified rule reads, is 5.595\textdegree{} against 5.633\textdegree{} for the cool-down model: 0.7\% lower and inside the 2\% rule. Both SmolVLA checks meet the tolerance.

\subsection*{9.4 Cool-down against constant rate}\phantomsection\addcontentsline{toc}{subsection}{9.4 Cool-down against constant rate}

\textbf{ACT probe (}\textbf{pre-specifi}\textbf{ed).} ACT's recipe has no cool-down, so its tested models sit at the full learning rate. The probe cools run 1's S050 model down from 96,000 to 120,000 steps and compares it with the constant-rate checkpoint at 120,000 steps (the S050 4$\times$ grid point).

{\small\setlength{\tabcolsep}{5pt}\renewcommand{\arraystretch}{1.15}
\begin{longtable}{>{\raggedright\arraybackslash}p{\dimexpr 0.3124\linewidth-2\tabcolsep\relax}>{\raggedright\arraybackslash}p{\dimexpr 0.2642\linewidth-2\tabcolsep\relax}>{\raggedright\arraybackslash}p{\dimexpr 0.4234\linewidth-2\tabcolsep\relax}}
\caption{ACT cool-down probe against the constant-rate checkpoint.}\\
\toprule
\textbf{Model} & \textbf{Twin success} & \textbf{95\% interval of the difference} \\
\midrule
\endfirsthead
\toprule
\textbf{Model} & \textbf{Twin success} & \textbf{95\% interval of the difference} \\
\midrule
\endhead
Cool-down probe & 72.5\% (58 of 80) &  \\
Constant rate, run 1 & 65.0\% (52 of 80) & +7.5 points, $-$6.8 to +21.4 \\
\bottomrule
\end{longtable}}

No difference is detected: 7.5 points is inside the twin's single-model re-run noise (up to 12.5 points), though the direction favours the cool-down. Runs 2 and 3 scored 62.5\% each at the same step. The pre-specified offline comparison shows no gain either: the probe's hold-out action error is 8.316\textdegree{} against 8.296\textdegree{} for the constant-rate checkpoint (+0.2\%). ACT at its constant rate loses nothing measurable offline by skipping a cool-down, unlike SmolVLA and $\pi_{0.5}$ below.

\textbf{SmolVLA and $\pi_{0.5}$ (exploratory, Addendum 2).} For the branched policies the grid tested only cool-down models, so whether the cool-down changes twin success had not been measured. A check pre-specified on 11 Dec, before any such model was evaluated, runs seven constant-rate main-run checkpoints per policy at S050 in the twin: two at the same step as a grid model (6,000 and 12,000 steps), which isolate the schedule, and five at the step each cool-down branched from. The rule: a pooled same-step difference of 10 points or more with an interval excluding zero counts as an effect; otherwise no difference is claimed either way. All 14 checkpoints were run in the twin (80 rollouts each). Intervals are from a bootstrap over rollouts within model (20,000 resamples, one seeded run). They are rollout-only intervals, as the rule was written; the placement-level test follows the table.

{\footnotesize\setlength{\tabcolsep}{5pt}\renewcommand{\arraystretch}{1.15}
\begin{longtable}{>{\raggedright\arraybackslash}p{\dimexpr 0.1484\linewidth-2\tabcolsep\relax}>{\raggedright\arraybackslash}p{\dimexpr 0.1272\linewidth-2\tabcolsep\relax}>{\raggedright\arraybackslash}p{\dimexpr 0.2058\linewidth-2\tabcolsep\relax}>{\raggedright\arraybackslash}p{\dimexpr 0.2554\linewidth-2\tabcolsep\relax}>{\raggedright\arraybackslash}p{\dimexpr 0.2633\linewidth-2\tabcolsep\relax}}
\caption{Cool-down models against constant-rate checkpoints at the same step, S050.}\\
\toprule
\textbf{Policy} & \textbf{Step} & \textbf{Cool-down model} & \textbf{Constant rate, same step} & \textbf{Difference (95\% interval)} \\
\midrule
\endfirsthead
\toprule
\textbf{Policy} & \textbf{Step} & \textbf{Cool-down model} & \textbf{Constant rate, same step} & \textbf{Difference (95\% interval)} \\
\midrule
\endhead
SmolVLA & 6,000 & 52.5\% (42 of 80) & 55.0\% (44 of 80) & $-$2.5 ($-$17.5 to +12.5) \\
SmolVLA & 12,000 & 60.0\% (48 of 80) & 48.8\% (39 of 80) & +11.2 ($-$3.8 to +26.2) \\
SmolVLA & pooled & 56.2\% (90 of 160) & 51.9\% (83 of 160) & +4.4 ($-$6.2 to +15.0) \\
$\pi_{0.5}$ & 6,000 & 93.8\% (75 of 80) & 91.2\% (73 of 80) & +2.5 ($-$5.0 to +11.2) \\
$\pi_{0.5}$ & 12,000 & 90.0\% (72 of 80) & 75.0\% (60 of 80) & +15.0 (+3.8 to +26.2) \\
$\pi_{0.5}$ & pooled & 91.9\% (147 of 160) & 83.1\% (133 of 160) & +8.8 (+1.9 to +15.6) \\
Both & pooled & 74.1\% (237 of 320) & 67.5\% (216 of 320) & +6.6 (0.0 to +13.1) \\
\bottomrule
\end{longtable}}

By the rule no effect is claimed: every pooled difference is under 10 points. With the placement as the unit, the pooled difference has an exact sign-flip p of 0.69 for SmolVLA and 0.063 for $\pi_{0.5}$. The direction favours the cool-down in three of the four pairs, and for $\pi_{0.5}$ the pooled interval excludes zero, so a benefit of a few points is not ruled out; it is carried by the 12,000-step pair.

The parent pairs are descriptive. Success of the checkpoint each cool-down started from, at 0.8 of the grid step, against the cool-down model, from 0.25$\times$ to 4$\times$: SmolVLA 6.2, 5.0, 52.5, 20.0 and 62.5\% against 7.5, 30.0, 52.5, 60.0 and 68.8\%; $\pi_{0.5}$ 96.2, 91.2, 86.2, 78.8 and 82.5\% against 98.8, 93.8, 93.8, 90.0 and 78.8\%. Two things are worth noting. SmolVLA's constant-rate checkpoint at 9,600 steps scores 20.0\% (16 of 80), far below its neighbours at 6,000 (55.0\%) and 12,000 (48.8\%); nothing in its 80 rollouts points to an evaluation fault (all started; it grips the ball in 18 of 80, like an under-trained model), and its hold-out error is ordinary. It was re-evaluated once under the same set-up, with the reading fixed beforehand (Addendum 3, 15 Dec), and scored 21.2\% (17 of 80). By that rule the dip is in the checkpoint, not in the evaluation: over both evaluations it succeeds in 20.6\% of rollouts (33 of 160), about 30 points below its neighbours on the same run. And $\pi_{0.5}$'s constant-rate checkpoints fall with training as its cool-down models do, from 96.2\% at 1,200 steps to 75.0\% at 12,000 (and 82.5\% at 19,200), so at S050 its decline with longer training is not produced by the cool-down. The check does not cover S012 or S025. The pre-specified offline measure (hold-out error of the main-run checkpoint against the branch end) points the same way and is much sharper. Across all five data levels, the constant-rate checkpoint has higher hold-out action error than the cool-down model at the same step in all 20 pairs where both exist: by 0.7 to 5.7\% for SmolVLA (mean 3.4\%, 11 pairs) and by 1.7 to 4.1\% for $\pi_{0.5}$ (mean 2.7\%, 9 pairs, EMA weights). A 95\% interval from a bootstrap over the 25 hold-out episodes excludes zero in 19 of the 20. At S050 the four pairs behind the twin comparison give 4.1\% and 3.3\% for SmolVLA (6,000 and 12,000 steps) and 2.8\% and 1.7\% for $\pi_{0.5}$. Against the parent checkpoint at 0.8 of the grid step the gap is largest for the shortest runs (up to 17.8\% for SmolVLA and 7.7\% for $\pi_{0.5}$ at 0.25$\times$) and falls to between 0 and 2.5\% at 4$\times$. So the cool-down gives a model that imitates the hold-out about 3\% better at the same step; whether that is worth a few points of success is what the twin could not resolve.

\section*{10. Failure analysis and sensitivity}\phantomsection\addcontentsline{toc}{section}{10. Failure analysis and sensitivity}

\subsection*{10.1 Where rollouts fail}\phantomsection\addcontentsline{toc}{subsection}{10.1 Where rollouts fail}

Share of rollouts reaching each stage, pooled over a policy's grid models. Mean time to success averages over models with at least one success, each model weighted equally; over successful rollouts it is 12.8, 12.6 and 12.2 s for the three ACT runs, 11.6 s for SmolVLA and 10.0 s for $\pi_{0.5}$:

{\footnotesize\setlength{\tabcolsep}{4pt}\renewcommand{\arraystretch}{1.15}
\begin{longtable}{>{\raggedright\arraybackslash}p{\dimexpr 0.0931\linewidth-2\tabcolsep\relax}>{\raggedright\arraybackslash}p{\dimexpr 0.1064\linewidth-2\tabcolsep\relax}>{\raggedright\arraybackslash}p{\dimexpr 0.1182\linewidth-2\tabcolsep\relax}>{\raggedright\arraybackslash}p{\dimexpr 0.0798\linewidth-2\tabcolsep\relax}>{\raggedright\arraybackslash}p{\dimexpr 0.1344\linewidth-2\tabcolsep\relax}>{\raggedright\arraybackslash}p{\dimexpr 0.1344\linewidth-2\tabcolsep\relax}>{\raggedright\arraybackslash}p{\dimexpr 0.1941\linewidth-2\tabcolsep\relax}>{\raggedright\arraybackslash}p{\dimexpr 0.1397\linewidth-2\tabcolsep\relax}}
\caption{Share of rollouts reaching each stage, grid models pooled.}\\
\toprule
\textbf{Policy} & \textbf{Rollouts} & \textbf{Gripped the ball} & \textbf{Lifted it} & \textbf{Delivered (success)} & \textbf{Lost after gripping} & \textbf{Mean grasp attempts per rollout} & \textbf{Mean time to success} \\
\midrule
\endfirsthead
\toprule
\textbf{Policy} & \textbf{Rollouts} & \textbf{Gripped the ball} & \textbf{Lifted it} & \textbf{Delivered (success)} & \textbf{Lost after gripping} & \textbf{Mean grasp attempts per rollout} & \textbf{Mean time to success} \\
\midrule
\endhead
ACT run 1 & 2,000 & 64.6\% & 62.7\% & 53.8\% & 10.8 points & 3.7 & 14.0 s \\
ACT run 2 & 2,000 & 60.9\% & 59.8\% & 46.4\% & 14.5 points & 3.9 & 13.5 s \\
ACT run 3 & 2,000 & 58.8\% & 58.4\% & 53.4\% & 5.4 points & 3.9 & 12.8 s \\
SmolVLA & 2,000 & 57.2\% & 56.4\% & 48.6\% & 8.6 points & 6.4 & 11.5 s \\
$\pi_{0.5}$ & 1,840 & 85.4\% & 85.3\% & 84.9\% & 0.5 points & 3.4 & 10.0 s \\
\bottomrule
\end{longtable}}

\begin{figure}[!htb]
\centering
\includegraphics[width=1.00\linewidth]{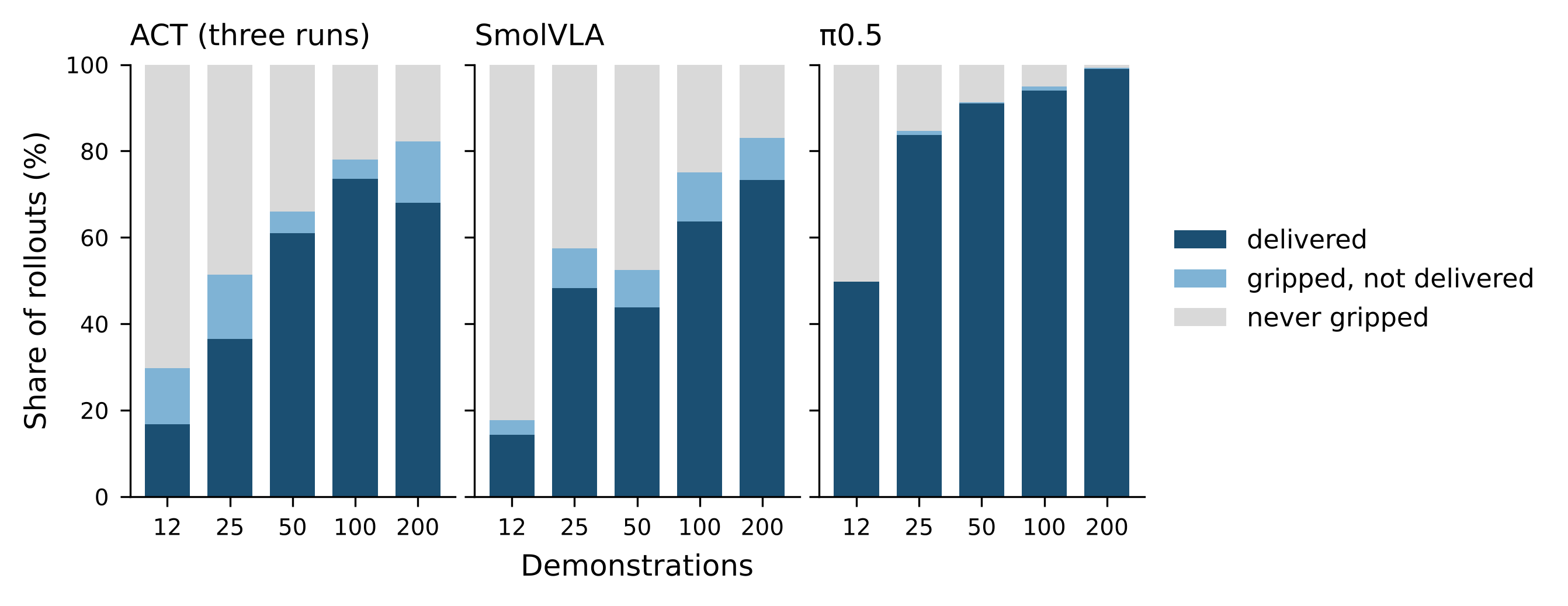}
\par\vspace{4pt}
\begin{minipage}{\linewidth}\small \textbf{Figure }\textbf{9}\textbf{.} Outcome of every twin rollout of the grid models, by number of demonstrations and pooled over all five training lengths (ACT 1,200 rollouts per bar, SmolVLA 400, $\pi_{0.5}$ 320 or 400).\end{minipage}
\end{figure}

\begin{itemize}
\item \textbf{Failing to grip is the main failure for every policy.} Of all failed rollouts, about three quarters or more never gripped the ball. More demonstrations raise the gripped share steadily: for ACT run 1 from 38\% at S012 to 84\% at S200.
\item \textbf{ACT and SmolVLA also lose the ball after gripping} in 5 to 15\% of rollouts (dropped, or not delivered in 30 s). $\pi_{0.5}$ delivers nearly every ball it grips. The loss shrinks with training: the ball was gripped but not delivered in 30.9, 11.7, 5.2, 2.0 and 1.5\% of ACT’s rollouts from 0.25$\times$ to 4$\times$ and in 21.0, 10.8, 4.8, 4.0 and 2.0\% of SmolVLA’s ($\pi_{0.5}$: at most 0.8\%).
\item \textbf{Stronger models need fewer attempts and less time.} Pooled over its three runs, ACT's mean attempts fall from 5.6 at S012 to 2.2 at S200 and its mean time to success from 14.6 s to 10.8 s. $\pi_{0.5}$ at S200 averages 1.3 to 2.2 attempts, and its attempts rise with training length at every level (at S012 from 4.9 at its shortest length to 9.4 at its longest). SmolVLA makes the most attempts at every level, and its time to success does not fall with data (9.8 s at S012, 12.8 s at S200).
\item \textbf{The wrong ball is rare.} A red ball ended in the basket in 45 of the 9,840 grid rollouts (27 for ACT, 18 for $\pi_{0.5}$ and none for SmolVLA), spread over 21 models and under 1\% of rollouts for every policy. Fifteen of $\pi_{0.5}$’s 18 are at 12 demonstrations (15 of 320 rollouts). These are failures by the task’s rule. In 23 of the 45, in 12 models, the green ball was in the basket too and the rollout was scored as a success (section 5 and Appendix F).
\item \textbf{Every r}\textbf{ecorded r}\textbf{ollout started.} The arm moved off its start pose in all 11,760 rollouts of the three retained policies where this was recorded (the first ACT grid evaluation, 2,000 rollouts, did not record it; ten rollouts at one additional placement in section 10.3 did not start). Diffusion Policy, excluded here, did not start in 83 of its 400 rollouts at 12 demonstrations, so the twin can show a non-start; it did not reproduce the start stalls seen on the bench for SmolVLA (section 6).
\end{itemize}

\subsection*{10.2 Ball position and lamp position}\phantomsection\addcontentsline{toc}{subsection}{10.2 Ball position and lamp position}

Success by condition, pooled over grid models (250 rollouts per condition and policy run, 500 for standard; 230 and 460 for $\pi_{0.5}$):

{\footnotesize\setlength{\tabcolsep}{4pt}\renewcommand{\arraystretch}{1.15}
\begin{longtable}{>{\raggedright\arraybackslash}p{\dimexpr 0.1995\linewidth-2\tabcolsep\relax}>{\raggedright\arraybackslash}p{\dimexpr 0.1367\linewidth-2\tabcolsep\relax}>{\raggedright\arraybackslash}p{\dimexpr 0.1300\linewidth-2\tabcolsep\relax}>{\raggedright\arraybackslash}p{\dimexpr 0.1068\linewidth-2\tabcolsep\relax}>{\raggedright\arraybackslash}p{\dimexpr 0.1068\linewidth-2\tabcolsep\relax}>{\raggedright\arraybackslash}p{\dimexpr 0.1147\linewidth-2\tabcolsep\relax}>{\raggedright\arraybackslash}p{\dimexpr 0.0987\linewidth-2\tabcolsep\relax}>{\raggedright\arraybackslash}p{\dimexpr 0.1068\linewidth-2\tabcolsep\relax}}
\caption{Success (\%) by condition, grid models pooled.}\\
\toprule
\textbf{Policy} & \textbf{Standard} & \textbf{Balls forward} & \textbf{Balls back} & \textbf{Balls left} & \textbf{Balls right} & \textbf{Lamp left} & \textbf{Lamp right} \\
\midrule
\endfirsthead
\toprule
\textbf{Policy} & \textbf{Standard} & \textbf{Balls forward} & \textbf{Balls back} & \textbf{Balls left} & \textbf{Balls right} & \textbf{Lamp left} & \textbf{Lamp right} \\
\midrule
\endhead
ACT, mean of three runs & 51.9 & 48.1 & 54.0 & 51.9 & 48.7 & 51.6 & 51.2 \\
SmolVLA & 48.8 & 46.0 & 47.2 & 48.0 & 47.2 & 54.0 & 49.2 \\
$\pi_{0.5}$ & 85.0 & 83.0 & 85.7 & 85.2 & 85.7 & 82.6 & 87.4 \\
\bottomrule
\end{longtable}}

No condition moves pooled success by more than 6 points for any policy. Only the forward shift lowers all three policies. With the placement as the unit it costs ACT 3.8 points (95\% interval $-$7.4 to $-$0.2; exact sign-flip p = 0.047), SmolVLA 2.8 ($-$10.4 to +4.8) and $\pi_{0.5}$ 2.0 ($-$5.7 to +1.8): small, and separated from zero only for ACT, with no adjustment for the six conditions. With 250 rollouts a condition's nominal interval is about $\pm$6 points. No equivalence margin was set, so this is a description and not a test of robustness, and single data levels move more than the pooled figures. In the twin’s calibration runs, SmolVLA models of the first study lost over 30 points at 200 demonstrations when the balls moved nearer or to the right; this study’s SmolVLA models at S200 show no such drop (64\% to 84\% across conditions; 100 rollouts for standard and 50 for each other condition). Whether that reflects the changed recipe and trimmed data or chance is not settled by these numbers.

A lighting note from the bench [22] reported little change in success under an 11.5-fold drop in illuminance, plausibly because of camera auto-exposure (it had no locked-exposure control); the twin has fixed exposure and tests only lamp direction.

\subsection*{10.3 Two low-data findings on 40 additional placements}\phantomsection\addcontentsline{toc}{subsection}{10.3 Two low-data findings on 40 additional placements}

Every model above was evaluated on the same ten placements. After an external pre-submission review pointed out that the placements, not the rollouts, limit what can be concluded, we re-tested two low-data findings on 40 placements that had played no part in any result of this study: N10 to N19, the half of the placement deck held out from this study’s grid and from the twin’s calibration (the first study used them on the bench in its first ten ACT blocks), and N20 to N49, thirty placements drawn with a fixed seed from the deck’s 8 $\times$ 8 grid of positions. The seven models, the placements, the analysis and the reading rules were written down on 25 Dec, before any of these rollouts was queued (Addendum 4). Each model ran every placement twice under standard conditions: 80 rollouts per model, 560 in all. The unit of analysis is the placement. Intervals are from a bootstrap over placements (20,000 resamples, seed 20261225) and p-values from a two-sided sign-flip test over placements with 100,000 random sign assignments, as pre-specified; exact values are given beside them. The p-values are nominal and unadjusted. The rules: for each $\pi_{0.5}$ contrast, a drop of 15 points or more with an interval excluding zero means the decline holds, an interval including zero means it is not confirmed, and otherwise it is a smaller decline. For the ACT pair, a gap of 15 points or more with an interval excluding zero means the difference holds across placements, and an interval including zero means the original gap is specific to the original placements. For the lateral offset, a median of 15 mm or more with the same sign in at least 75\% of matched rollouts means it holds. The check concerns how seven fixed checkpoints respond to other placements; it does not repeat training. It is exploratory and changes no pre-specified result. The pre-specification is titled “key contrasts on new ball placements”; the contrasts were chosen for their size on the original placements, so some shrinkage on another set is expected. Figure 10 shows the three contrasts and where the two ACT runs close the gripper.

{\footnotesize\setlength{\tabcolsep}{4pt}\renewcommand{\arraystretch}{1.15}
\begin{longtable}{>{\raggedright\arraybackslash}p{\dimexpr 0.1775\linewidth-2\tabcolsep\relax}>{\raggedright\arraybackslash}p{\dimexpr 0.1415\linewidth-2\tabcolsep\relax}>{\raggedright\arraybackslash}p{\dimexpr 0.1384\linewidth-2\tabcolsep\relax}>{\raggedright\arraybackslash}p{\dimexpr 0.1384\linewidth-2\tabcolsep\relax}>{\raggedright\arraybackslash}p{\dimexpr 0.1090\linewidth-2\tabcolsep\relax}>{\raggedright\arraybackslash}p{\dimexpr 0.1477\linewidth-2\tabcolsep\relax}>{\raggedright\arraybackslash}p{\dimexpr 0.1477\linewidth-2\tabcolsep\relax}}
\caption{Two low-data findings on the original and the additional placements.}\\
\toprule
\textbf{Contrast} & \textbf{Original 10, all conditions} & \textbf{Original 10, standard only} & \textbf{40 additional, standard only} & \textbf{95\% interval, additional} & \textbf{p, additional (random draws / exact)} & \textbf{Reading by the rule fixed beforehand} \\
\midrule
\endfirsthead
\toprule
\textbf{Contrast} & \textbf{Original 10, all conditions} & \textbf{Original 10, standard only} & \textbf{40 additional, standard only} & \textbf{95\% interval, additional} & \textbf{p, additional (random draws / exact)} & \textbf{Reading by the rule fixed beforehand} \\
\midrule
\endhead
$\pi_{0.5}$, 12 demonstrations, 4$\times$ minus 0.5$\times$ & $-$30.0 points (54 to 30 of 80) & $-$40.0 points (16 to 8 of 20) & $-$17.5 points (38 to 24 of 80) & $-$31.2 to $-$3.8 & 0.022 / 0.022 & The decline holds \\
$\pi_{0.5}$, 25 demonstrations, 4$\times$ minus 0.5$\times$ & $-$30.0 points (75 to 51 of 80) & $-$35.0 points (19 to 12 of 20) & $-$12.5 points (59 to 49 of 80) & $-$23.8 to $-$2.5 & 0.038 / 0.039 & A smaller decline \\
ACT, 25 demonstrations, 100,000 steps, run 1 minus run 2 & +33.8 points (60 against 33 of 80) & +35.0 points (14 against 7 of 20) & +5.0 points (26 against 22 of 80) & $-$8.8 to +18.8 & 0.59 / 0.59 & Specific to the original placements \\
Signed lateral offset at the first gripper close, run 2 minus run 1 & +25.9 mm, larger in 70 of 74 & +26.0 mm, larger in 17 of 18 & +8.7 mm, larger in 51 of 74 &  &  & Not confirmed \\
\bottomrule
\end{longtable}}

With a Holm adjustment over the three success tests, which was not pre-specified, the p-values are about 0.07, 0.08 and 0.59. Paired t intervals over the 40 placements are close to the bootstrap intervals ($-$31.3 to $-$3.7, $-$23.2 to $-$1.8 and $-$8.9 to +18.9).

\begin{figure}[!htb]
\centering
\includegraphics[width=1.00\linewidth]{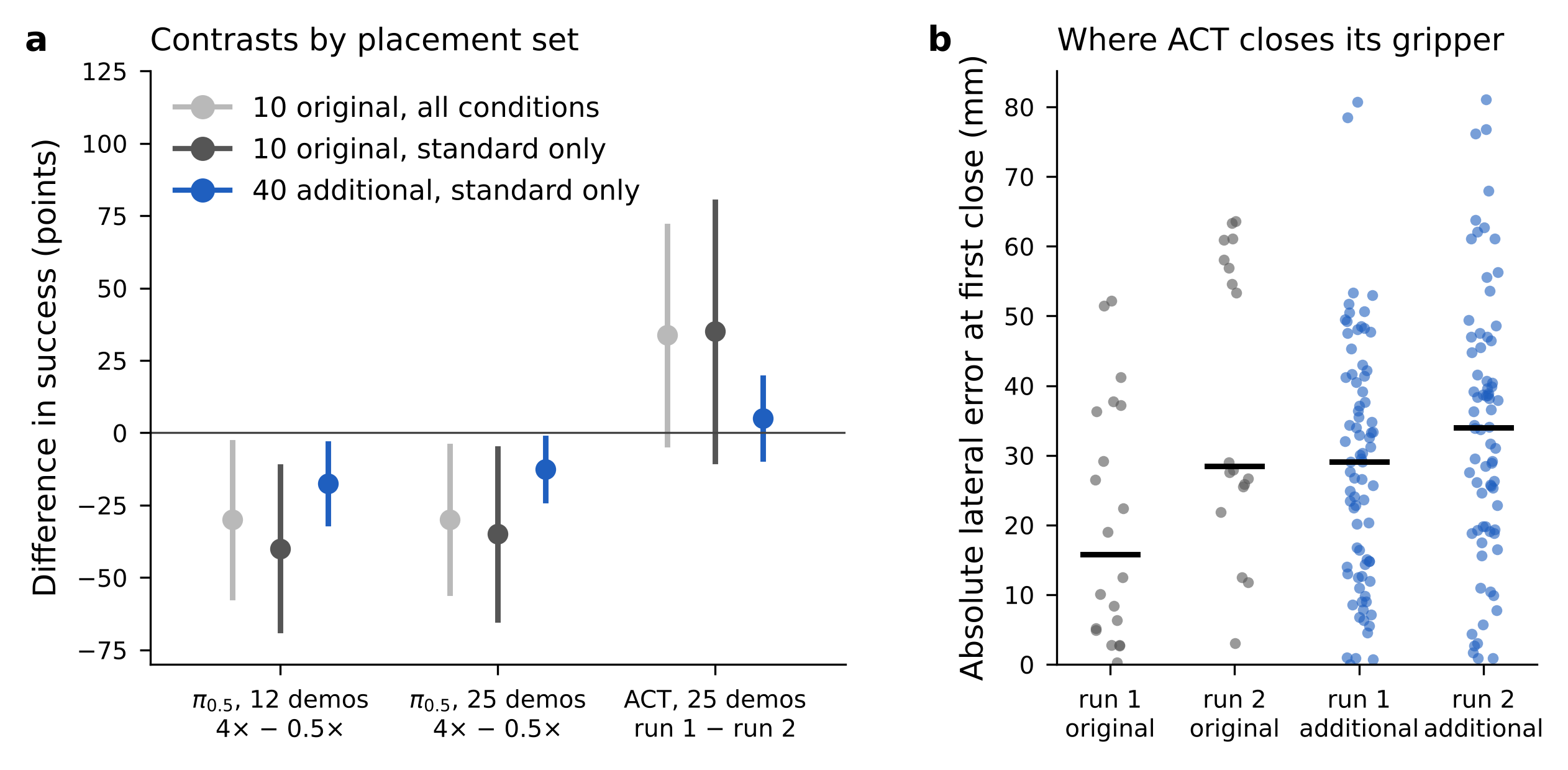}
\par\vspace{4pt}
\begin{minipage}{\linewidth}\small \textbf{Figure 10.} Two low-data findings re-tested on additional placements. (a) Difference in twin success, averaged over placements, with 95\% paired t intervals over placements (ten original, 40 additional). The pre-specified bootstrap intervals for the additional placements, given in the table, are nearly the same. The original placements N00 to N09 are shown for all seven conditions (eight rollouts per placement and model) and for standard conditions only (two rollouts), which is the like-for-like comparison with the additional placements N10 to N49 (two standard rollouts each). (b) Absolute lateral error at the first detected gripper close, one dot per rollout under standard conditions (20 and 18 rollouts on the original placements, 78 and 74 on the additional ones), for ACT runs 1 and 2 at 25 demonstrations and 100,000 steps; bars are medians.\end{minipage}
\end{figure}

\begin{itemize}
\item \textbf{$\pi_{0.5}$ still loses success with longer training at low data, by about half as much.} Under standard conditions the falls on the original placements were 40 and 35 points. Pooling the two levels on the additional placements, which was not pre-specified, gives $-$15.0 points ($-$23.8 to $-$6.2), with 18 placements worse, 3 better and 19 unchanged. The two sets of placements do not agree on where the loss is: at 12 demonstrations it is 45.0 points on the ten deck placements and 8.3 on the thirty generated ones, and at 25 demonstrations 5.0 and 15.0. With 10 and 30 placements we do not interpret that split.
\item \textbf{The }\textbf{large ACT gap did not recur}\textbf{.} On the original ten placements under standard conditions run 1 succeeded in 14 of 20 rollouts and run 2 in 7. On the 40 additional placements the same checkpoints succeeded in 26 and 22 of 80 (run 1 better on 6 placements, run 2 on 3, tied on 31). The estimated advantage narrowed from 35 to 5 points, mainly because run 1 did worse (70\% to 32.5\%, against 35\% to 27.5\% for run 2). The interval on the additional set, $-$8.8 to +18.8 points, remains compatible with a difference of practical size, and we did not estimate the uncertainty of the change between the two gaps. The rule’s wording for this outcome is “specific to the original placements”. We read it as not confirmed on new placements, which is weaker than shown to be absent. Run 3, for which no rule was set, fell from 13 of 20 to 15 of 80.
\item \textbf{Run 1’s accurate aim did not carry over.} Under standard conditions, the median absolute lateral error at the first detected close is 29.1 mm for run 1 and 34.0 mm for run 2 on the additional placements (run 3: 33.0 mm), against 15.8 and 28.5 mm on the original ten (run 3: 8.9 mm). In the 74 matched rollouts on the additional placements the absolute error is larger for run 2 in 45, by a median 4.8 mm, and the signed offset is larger in 51, by a median 8.7 mm. In the 18 matched standard rollouts on the original placements they were larger in 15 and 17, by medians of 20 and 26 mm. The difference of section 7.4 is therefore tied to the original placements.
\item \textbf{The new placements are harder, and some are outside what the policies saw.} Nine of the 40 defeated all seven models (N14, N25, N30, N32, N39, N40, N42, N44 and N45). In N30 the green ball starts outside the view of both cameras, and five of the seven models never moved on it (10 of the 560 rollouts). N30 is kept, as pre-specified; without it the pooled $\pi_{0.5}$ figure is $-$15.4 points. As a description only, since it selects on outcomes, leaving out all nine gives an ACT gap of 6.5 points and $\pi_{0.5}$ falls of 22.6 and 16.1 points. The generated placements use the deck’s grid, whose near corners lie at the edge of the front camera’s view.
\item \textbf{Limits.} The twin was calibrated against the bench on N00 to N09 only, so these results say how the findings hold across placements inside the twin, and nothing further about the bench. The twin’s image check, which compares rendered frames with a reference, was adapted twice during this run, because its reference existed only for the original placements: brightness is now compared outside the ball regions, and the limit on the mean pixel difference was raised from 1.2 to 2.0. After the first change the queue was restarted from the beginning. The queue log records two rejections, both of a new placement’s front-camera reference frame while the first model ($\pi_{0.5}$, 12 demonstrations, 1,500 steps) was running. The first version rejected the N10 reference, whose whole-picture brightness was 5.2\% above the N00 reference. The second rejected the N20 reference, whose mean pixel difference outside the ball regions was 1.22 against the limit of 1.2. Each rejection stopped the queue, and the rollouts concerned were set aside and are not in the results. The log shows no rejection under the final version.
\end{itemize}

\section*{11. Deviations from the pre-specification, and limitations}\phantomsection\addcontentsline{toc}{section}{11. Deviations from the pre-specification, and limitations}

\subsection*{11.1 Deviations}\phantomsection\addcontentsline{toc}{subsection}{11.1 Deviations}

{\small\setlength{\tabcolsep}{5pt}\renewcommand{\arraystretch}{1.15}
\begin{longtable}{>{\raggedright\arraybackslash}p{\dimexpr 0.3333\linewidth-2\tabcolsep\relax}>{\raggedright\arraybackslash}p{\dimexpr 0.3333\linewidth-2\tabcolsep\relax}>{\raggedright\arraybackslash}p{\dimexpr 0.3333\linewidth-2\tabcolsep\relax}}
\caption{Deviations from the pre-specification.}\\
\toprule
\textbf{Pre-specified} & \textbf{What was done} & \textbf{When decided, and on what} \\
\midrule
\endfirsthead
\toprule
\textbf{Pre-specified} & \textbf{What was done} & \textbf{When decided, and on what} \\
\midrule
\endhead
Success measured on the bench: 113 blocks of 10 rollouts, blinded operator & Success measured in the digital twin: 80 rollouts per model, 7 conditions. No bench evaluation beyond the smoke test & November, after the smoke test and the twin's acceptance test; before any grid result of this study \\
Four policies & Diffusion Policy excluded from all success results. It was trained and evaluated as pre-specified; its results are available on request & Twin judged not validated for Diffusion Policy on 27 Nov, before its models for this study were run in the twin; exclusion confirmed 10 Dec \\
Outcomes: success, started, success once started; first-grasp accuracy, chunk jump, time to start & Success, gripped, lifted, attempts, time to success. "Started" is uninformative in the twin & Follows from the move to the twin \\
Analysis: fitted surface per policy with a run-level random effect; minimum training per level with a bootstrap interval; success at constant passes & Fitted 15 Dec on the twin rollouts (section 8.4): hierarchical model as pre-specified, GEE as the secondary fit, knee with a 2,000-draw bootstrap, constant-passes lines and the paired 2$\times$ against 4$\times$ contrast & Pre-specified; adapted to the twin as in the rows below \\
ACT grid of 25 checkpoints & Plus an extension of run 1 to 5$\times$ to 8$\times$ (20 models), exploratory & 1 Dec, after run 1's twin results suggested success was still rising \\
Two replicate seeds per policy at S050 1$\times$ & ACT: two further full grids instead (runs 2 and 3), plus the pre-specified S050 replicate. SmolVLA and $\pi_{0.5}$: trained as pre-specified, late (10 to 11 Dec), on Hugging Face hardware. Diffusion Policy: dropped & Run 2 pre-specified 4 Dec after run 1 was seen; run 3 and the S025 re-evaluation added 8 Dec after run 2 was seen, against the pre-specification's own rule \\
Cosine checks: SmolVLA at 6,000 and 3,000 steps, $\pi_{0.5}$ at 6,000; ACT cool-down probe & All run. SmolVLA 3,000 and the ACT probe were trained late (11 Dec) on Hugging Face A100 and A10G because Vega was unavailable. Twin and offline results for both are in section 9 & Pre-specified, and run late \\
Offline measure of what the cool-down adds (hold-out error of the main-run checkpoint against the branch end) & Plus a twin comparison at S050 for SmolVLA and $\pi_{0.5}$: seven main-run checkpoints per policy with no cool-down against the cool-down grid models (Addendum 2), exploratory. Run 11 Dec; results in section 9.4 & 11 Dec, after the grid results were seen and before any no-cool-down model was evaluated \\
$\pi_{0.5}$ cosine check agrees within 2\% & Disagrees (2.9\% on the tested weights); surface labelled as under the branched schedule, per the pre-specified consequence & Pre-specified rule \\
One evaluation set-up & ACT run 1's grid and 520 rollouts of the 20 extension models (six models and half of a seventh, S025 at 175,000 steps) were evaluated on an earlier LeRobot commit (8352ca62) and GPU driver than all later models; equivalence checked on actions (within 0.02\textdegree{} per joint) and by re-evaluating six models (run 1 reproduced within 1 point) & 9 Dec \\
Twin rollouts as run & 2,730 rollouts of 5 Dec were discarded and re-run: a GPU driver update had produced black camera images. An image check now guards every rollout & 7 to 9 Dec \\
Prior on the run-level spread: twice the first study's estimate, computed and recorded before the first counted block & Computed on 15 Dec from the first study's per-seed bench blocks, after this study’s data had been seen: run SD 0.67 (ACT), 1.15 (SmolVLA) and 0.78 ($\pi_{0.5}$), so half-normal scales of 1.34, 2.30 and 1.57 & 15 Dec. No record was found that it had been computed in November \\
Placement effects in every surface model & Placement effects, plus effects for the twin's seven conditions & 15 Dec, following the move to the twin \\
Knee interval: bootstrap over 10-rollout bench blocks within each run, refitting the surface & The block is one model's 80 twin rollouts, resampled within its training run; each refit is a Firth-penalised maximum-likelihood surface, not the hierarchical model & 15 Dec, for run time; the knee itself is read from the hierarchical model \\
Power simulation before the first counted block, to set rollouts per block & Not done. Rollouts per model were set by the twin design (80) & No record of it was found; reported as not done \\
ACT gate: proceed to the other policies only if ACT's demonstrations effect excludes zero & Reported (0.72, 0.45 to 0.95), not used as a gate: no staged bench followed & Follows from the move to the twin \\
Paired 2$\times$ against 4$\times$ contrast over the 80 rollouts of two models & Reported as pre-specified, and also with the ten placements as the unit (exact sign-flip test), in section 8.4 & 26 Dec, after an external review noted that rollouts sharing a placement are not independent \\
Ten placements (N00 to N09) for every model & Plus a re-test of seven models on 40 new placements (Addendum 4), exploratory: 560 rollouts, results in section 10.3 & 25 Dec, after all grid results, the pre-specified analysis and an external review were seen, and before any new-placement rollout was queued \\
Knee interval from bootstrap refits & The interval in section 8.4 is now from the posterior draws of the hierarchical model, the same model that gives the knee. The bootstrap is kept as a sensitivity analysis & 26 Dec, after an external review noted that the knee and its interval came from different models \\
\bottomrule
\end{longtable}}

\subsection*{11.2 Limitations}\phantomsection\addcontentsline{toc}{subsection}{11.2 Limitations}

\begin{itemize}
\item \textbf{Simulation, not the bench.} Every success rate here is from a twin calibrated against bench results for other models of the same task. The calibration found the twin within a root-mean-square error of 11 to 15 points of the bench curve of success against data for these three policies (single levels differ by up to 30). Rollout sampling alone would produce errors of that size (section 6), so the test cannot certify the twin; it does not establish absolute levels, and the smoke test suggests they may be optimistic. $\pi_{0.5}$'s near-ceiling success in particular (99\% at 200 demonstrations) exceeds anything in the calibration set and should be read as "clearly the strongest in the twin", not as a bench prediction. The twin’s scorer also counted 23 grid rollouts with a red ball in the basket as successes (section 5).
\item \textbf{The twin's }\textbf{calibr}\textbf{ation did not cover training length.} The first study's checkpoints share one training length per policy, so the twin's ability to reproduce the effect of training length, including $\pi_{0.5}$'s over-training, is untested against the bench. The offline scores, which do not depend on the twin, agree with it for $\pi_{0.5}$.
\item \textbf{No start failures.} The twin did not reproduce the failures to start that were the dominant bench failure for SmolVLA in the first study.
\item \textbf{One run per cell for SmolVLA and $\pi_{0.5}$,} in a study that shows one run is not enough for ACT.
\item \textbf{One task, one arm, one set of demonstrations,} by one demonstrator. The data levels are nested subsets of a single pool, so a level's result also reflects which demonstrations it happens to contain.
\item \textbf{Repeated placements.} The 80 rollouts use ten placements with small perturbations; they are not 80 independent samples of the task, and the rollout-only Wilson intervals understate uncertainty accordingly: with an intraclass correlation of about 0.5 within a placement, 80 rollouts carry the information of about 18 independent ones. With the placement as the unit, few single contrasts in this paper reach the 5\% level, and the largest difference between two ACT runs did not hold on 40 new placements (section 10.3). The surfaces describe these ten placements.
\item \textbf{Each policy's training length is relative to its own centre.} Comparing policies "at 1$\times$" compares them at different step counts and passes over the data.
\end{itemize}

\section*{12. Conclusion}\phantomsection\addcontentsline{toc}{section}{12. Conclusion}

On this task, in this twin, the number of demonstrations matters far more than training length on average, although single data levels change between 1$\times$ and 4$\times$ by as much as +17.5 points (ACT at 25 demonstrations), +16.2 (SmolVLA at 50) and $-$27.5 ($\pi_{0.5}$ at 25). ACT and SmolVLA trained with their reference configurations are within noise of their best from the centre upward and lose about 10 points at half of it; training ACT up to eight times longer brought no consistent improvement in the one run tested. $\pi_{0.5}$ is the strongest policy at every data level and the only one that is clearly harmed by more training: with 50 demonstrations or fewer, its shortest training was its best, and our grid did not reach short enough to find where it starts to fall off. On 40 new placements the loss from longer training at 12 and 25 demonstrations was 17.5 and 12.5 points, against 30 on the original ten.

For practice, the twin results suggest three things. Spend effort on demonstrations before training steps: going from 25 to 100 demonstrations gained ACT 34.9 points on the pooled plateau, while training from 1$\times$ to 4$\times$ gained 3.4 points averaged over the five levels and 17.5 points at 25 demonstrations alone. For $\pi_{0.5}$ on this task, include checkpoints well below the centre among the candidates when data is scarce, since in the twin the shortest lengths tested were the best (SmolVLA, the other pretrained model, did not show this), and check hold-out action error, which moved with $\pi_{0.5}$'s loss of success. And do not read fine structure from one training run: three ACT runs of the same recipe differed by up to 30 points at one data level, full-chunk hold-out error did not separate runs 1 and 2, and the rollout-only intervals gave no hint of it. Do not read it from ten placements either: for the selected ACT comparison, where the gap came from four placements, the estimated advantage under standard conditions narrowed from 35 points on the original ten to 5 points on 40 additional ones. A study that reports one run per configuration, or a handful of placements, should say so next to every comparison it draws.

\textbf{Follow-up work.}

\begin{enumerate}
\item Test $\pi_{0.5}$ below our shortest training lengths: its minimum training is censored at every level, so the grid never found where success starts to fall. The low-data decline rests on one training trajectory per level under the branched schedule, and the bench has yet to test it.
\item Train replicate runs for SmolVLA and $\pi_{0.5}$, at least at the levels where their surfaces show structure. Evaluate every model on several times more than ten placements, drawn inside the view of the cameras.
\item Bench-test a small pre-specified sample of this study’s models, including $\pi_{0.5}$'s short- and long-training cells at 12 and 25 demonstrations, to check the twin on the training-length axis.
\item Repeat the study on a self-resetting bench, where volume no longer has to be bought with simulation.
\end{enumerate}

\section*{Acknowledgements}\phantomsection\addcontentsline{toc}{section}{Acknowledgements}

Training of ACT runs 2 and 3, the ACT extension and the SmolVLA grid, and all offline scoring, used the EuroHPC Vega system (IZUM, Slovenia) under the EuroHPC AI Factory Playground allocation EHPC-AIF-2026PG01-2239. The author designed and ran the experiments, verified all results and takes full responsibility for the content. Claude (Anthropic) was used to assist with code and text drafting.

\section*{Data and code availability}\phantomsection\addcontentsline{toc}{section}{Data and code availability}

The pre-specification entry, its amendment and the addenda are released unchanged on the Hugging Face Hub at \texttt{huggingface.co/datasets/fysical/so101-\allowbreak{}}\texttt{training-\allowbreak{}length} (Apache 2.0). The per-rollout twin results, the offline scores and the training curves are available from the author on request. The twin's build is described in section 6; its build records and calibration rollouts are not released. The demonstrations are on the Hub as \texttt{fysical/greenball\_\allowbreak{}pool\_\allowbreak{}225\_\allowbreak{}v1} and \texttt{fysical/greenball\_\allowbreak{}pool\_\allowbreak{}225\_\allowbreak{}v1\_\allowbreak{}trimmed} (Apache 2.0).

The trained models are public at \texttt{huggingface.co/fysical}. Every tested SmolVLA, $\pi_{0.5}$ and Diffusion Policy model has its own repository, named by policy, data level and steps (for example \texttt{fysical/study2-\allowbreak{}pi05-\allowbreak{}s025-\allowbreak{}2000}), with \texttt{cosine} or the seed in the names of the cosine checks and replicates. ACT’s tested models are checkpoints inside its training-run repositories: \texttt{fysical/study2-\allowbreak{}ckpt-\allowbreak{}act-\allowbreak{}s012} to \texttt{-\allowbreak{}s200} for run 1, \texttt{fysical/study2-\allowbreak{}ckpt-\allowbreak{}act-\allowbreak{}seed20261102-\allowbreak{}s012} to \texttt{-\allowbreak{}s200} for run 2 and \texttt{fysical/study2-\allowbreak{}ckpt-\allowbreak{}act-\allowbreak{}seed20261103-\allowbreak{}run3-\allowbreak{}s012} to \texttt{-\allowbreak{}s200} for run 3. The ACT cool-down probe is \texttt{fysical/study2-\allowbreak{}act-\allowbreak{}s050-\allowbreak{}120000}, and the SmolVLA S050 training run, with the constant-rate checkpoints of section 9.4, is \texttt{fysical/study2-\allowbreak{}ckpt-\allowbreak{}smolvla-\allowbreak{}s050}. The other training-run repositories of SmolVLA, $\pi_{0.5}$ and Diffusion Policy hold every intermediate checkpoint with its training state, several terabytes in all, and are not public. They include the seven $\pi_{0.5}$ constant-rate checkpoints of section 9.4, which are available on request.

\section*{References}\phantomsection\addcontentsline{toc}{section}{References}

\begin{enumerate}[label={[\arabic*]},leftmargin=2.4em]
\item S. Cowling. From 12 to 200 Demonstrations: How ACT, Diffusion Policy, SmolVLA and $\pi_{0.5}$ Scale on a Low-Cost Arm. arXiv:2610.37170, 2026.
\item T. Z. Zhao, V. Kumar, S. Levine and C. Finn. Learning Fine-Grained Bimanual Manipulation with Low-Cost Hardware. Robotics: Science and Systems (RSS), 2023. arXiv:2304.13705.
\item M. Shukor, D. Aubakirova, F. Capuano, et al. SmolVLA: A Vision-Language-Action Model for Affordable and Efficient Robotics. arXiv:2506.01844, 2025.
\item K. Black, N. Brown, J. Darpinian, et al. (Physical Intelligence). $\pi_{0.5}$: a Vision-Language-Action Model with Open-World Generalization. Conference on Robot Learning (CoRL), 2025. Proceedings of Machine Learning Research 305, 17–40. arXiv:2504.16054. Code: github.com/Physical-Intelligence/openpi.
\item C. Chi, S. Feng, Y. Du, Z. Xu, E. Cousineau, B. Burchfiel and S. Song. Diffusion Policy: Visuomotor Policy Learning via Action Diffusion. Robotics: Science and Systems (RSS), 2023. arXiv:2303.04137.
\item R. Cadene, S. Alibert, A. Soare, Q. Gallouedec, A. Zouitine and T. Wolf. LeRobot: State-of-the-art Machine Learning for Real-World Robotics in PyTorch. github.com/huggingface/lerobot, 2024. Paper: R. Cadene et al. LeRobot: An Open-Source Library for End-to-End Robot Learning. ICLR, 2026. arXiv:2602.22818.
\item F. Lin, Y. Hu, P. Sheng, C. Wen, J. You and Y. Gao. Data Scaling Laws in Imitation Learning for Robotic Manipulation. ICLR, 2025. arXiv:2410.18647.
\item T. Z. Zhao. ACT: Action Chunking with Transformers, code repository with tuning tips. github.com/tonyzhaozh/act, 2023.
\item A. Hägele, E. Bakouch, A. Kosson, L. Ben Allal, L. Von Werra and M. Jaggi. Scaling Laws and Compute-Optimal Training Beyond Fixed Training Durations. NeurIPS, 2024. arXiv:2405.18392.
\item X. Li, K. Hsu, J. Gu, et al. Evaluating Real-World Robot Manipulation Policies in Simulation. Conference on Robot Learning (CoRL), 2024. Proceedings of Machine Learning Research 270, 3705–3728, 2025. arXiv:2405.05941.
\item A. Jain, M. Zhang, K. Arora, W. Chen, M. Torne, M. Z. Irshad, S. Zakharov, Y. Wang, S. Levine, C. Finn, W.-C. Ma, D. Shah, A. Gupta and K. Pertsch. PolaRiS: Scalable Real-to-Sim Evaluations for Generalist Robot Policies. arXiv:2512.16881, 2025.
\item J. Abou-Chakra, L. Sun, K. Rana, B. May, K. Schmeckpeper, N. Suenderhauf, M. V. Minniti and L. Herlant. Real-is-Sim: Bridging the Sim-to-Real Gap with a Dynamic Digital Twin. arXiv:2504.03597, 2025.
\item P. Henderson, R. Islam, P. Bachman, J. Pineau, D. Precup and D. Meger. Deep Reinforcement Learning that Matters. AAAI, 2018. arXiv:1709.06560.
\item R. Agarwal, M. Schwarzer, P. S. Castro, A. Courville and M. G. Bellemare. Deep Reinforcement Learning at the Edge of the Statistical Precipice. NeurIPS, 2021. arXiv:2108.13264.
\item C. Colas, O. Sigaud and P.-Y. Oudeyer. How Many Random Seeds? Statistical Power Analysis in Deep Reinforcement Learning Experiments. arXiv:1806.08295, 2018.
\item X. Bouthillier, P. Delaunay, M. Bronzi, et al. Accounting for Variance in Machine Learning Benchmarks. Conference on Machine Learning and Systems (MLSys), 2021. arXiv:2103.03098.
\item A. Mandlekar, D. Xu, J. Wong, S. Nasiriany, C. Wang, R. Kulkarni, L. Fei-Fei, S. Savarese, Y. Zhu and R. Martín-Martín. What Matters in Learning from Offline Human Demonstrations for Robot Manipulation. Conference on Robot Learning (CoRL), 2021. arXiv:2108.03298.
\item H. Kress-Gazit, K. Hashimoto, N. Kuppuswamy, P. Shah, P. Horgan, G. Richardson, S. Feng and B. Burchfiel. Robot Learning as an Empirical Science: Best Practices for Policy Evaluation. arXiv:2409.09491, 2024.
\item J. A. Vincent, H. Nishimura, M. Itkina, P. Shah, M. Schwager and T. Kollar. How Generalizable Is My Behavior Cloning Policy? A Statistical Approach to Trustworthy Performance Evaluation. arXiv:2405.05439, 2024.
\item D. Snyder, A. J. Hancock, A. Badithela, E. Dixon, P. Miller, R. A. Ambrus, A. Majumdar, M. Itkina and H. Nishimura. Is Your Imitation Learning Policy Better than Mine? Policy Comparison with Near-Optimal Stopping. Robotics: Science and Systems (RSS), 2025. arXiv:2503.10966.
\item S. Cowling. Does Validation Loss Predict Real-Robot Success? Evidence from Four Imitation-Learning Policies on a Low-Cost Arm. arXiv:2611.00283, 2026.
\item S. Cowling. Camera equalisation of an 11.5$\times$ drop in environmental illuminance: four imitation-learning policies on an SO-101 arm. arXiv:2611.13810, 2026.
\end{enumerate}

\section*{Appendices}\phantomsection\addcontentsline{toc}{section}{Appendices}

Tables A to C follow at the end of this document as Tables A1 to A3. They cover the 172 evaluations of ACT, SmolVLA and $\pi_{0.5}$ evaluated in the twin (103, 36 and 33; six ACT re-evaluations reuse weights, so 166 distinct checkpoints), 80 rollouts each. Diffusion Policy’s 26 models are not tabulated.

\textbf{Summary of the models in Tables A to C.} Pooled success is over all rollouts of the set, 80 per model, so for a set that spans data levels and training lengths it describes the set, not any one model. Hold-out error is the mean absolute action error over the policy’s own horizon.

{\footnotesize\setlength{\tabcolsep}{4pt}\renewcommand{\arraystretch}{1.15}
\begin{longtable}{>{\raggedright\arraybackslash}p{\dimexpr 0.0923\linewidth-2\tabcolsep\relax}>{\raggedright\arraybackslash}p{\dimexpr 0.1714\linewidth-2\tabcolsep\relax}>{\raggedright\arraybackslash}p{\dimexpr 0.0791\linewidth-2\tabcolsep\relax}>{\raggedright\arraybackslash}p{\dimexpr 0.0761\linewidth-2\tabcolsep\relax}>{\raggedright\arraybackslash}p{\dimexpr 0.1280\linewidth-2\tabcolsep\relax}>{\raggedright\arraybackslash}p{\dimexpr 0.1714\linewidth-2\tabcolsep\relax}>{\raggedright\arraybackslash}p{\dimexpr 0.1589\linewidth-2\tabcolsep\relax}>{\raggedright\arraybackslash}p{\dimexpr 0.1227\linewidth-2\tabcolsep\relax}}
\caption{Summary of the models in Tables A1 to A3.}\\
\toprule
\textbf{Policy} & \textbf{Set} & \textbf{Models} & \textbf{Demos} & \textbf{Steps} & \textbf{Pooled success} & \textbf{Success across models, \%} & \textbf{Hold-out error, \textdegree{}} \\
\midrule
\endfirsthead
\toprule
\textbf{Policy} & \textbf{Set} & \textbf{Models} & \textbf{Demos} & \textbf{Steps} & \textbf{Pooled success} & \textbf{Success across models, \%} & \textbf{Hold-out error, \textdegree{}} \\
\midrule
\endhead
ACT & Grid (run 1) & 25 & 12 to 200 & 5,000 to 160,000 & 53.8\% (1,075/2,000) & 3.8 to 93.8 & 7.08 to 11.11 \\
ACT & Extension, 5$\times$ to 8$\times$ & 20 & 12 to 200 & 100,000 to 320,000 & 65.4\% (1,046/1,600) & 13.8 to 92.5 & 7.01 to 10.37 \\
ACT & Run 2 & 25 & 12 to 200 & 5,000 to 160,000 & 46.4\% (927/2,000) & 0.0 to 91.2 & 7.08 to 11.43 \\
ACT & Run 3 & 25 & 12 to 200 & 5,000 to 160,000 & 53.4\% (1,068/2,000) & 2.5 to 92.5 & 6.99 to 11.46 \\
ACT & Replicate & 1 & 50 & 30,000 & 78.8\% (63/80) & 78.8 & 8.60 \\
ACT & S025 re-evaluation & 6 & 25 & 25,000 to 100,000 & 50.8\% (244/480) & 33.8 to 78.8 & 9.02 to 9.48 \\
ACT & Cool-down probe & 1 & 50 & 120,000 & 72.5\% (58/80) & 72.5 & 8.32 \\
SmolVLA & Grid & 25 & 12 to 200 & 1,250 to 48,000 & 48.6\% (973/2,000) & 7.5 to 81.2 & 4.88 to 6.81 \\
SmolVLA & Replicate & 2 & 50 & 6,000 & 57.5\% (92/160) & 48.8 to 66.2 & 5.53 to 5.55 \\
SmolVLA & Cosine check & 2 & 50 & 3,000 to 6,000 & 39.4\% (63/160) & 30.0 to 48.8 & 5.56 to 5.59 \\
SmolVLA & Constant-rate checkpoint & 7 & 50 & 1,200 to 19,200 & 35.7\% (200/560) & 5.0 to 62.5 & 5.64 to 6.79 \\
$\pi_{0.5}$ & Grid & 23 & 12 to 200 & 1,500 to 48,000 & 84.9\% (1,563/1,840) & 37.5 to 100.0 & 4.46 to 6.01 \\
$\pi_{0.5}$ & Replicate & 2 & 50 & 6,000 & 91.9\% (147/160) & 88.8 to 95.0 & 4.90 to 4.93 \\
$\pi_{0.5}$ & Cosine check & 1 & 50 & 6,000 & 97.5\% (78/80) & 97.5 & 4.77 \\
$\pi_{0.5}$ & Constant-rate checkpoint & 7 & 50 & 1,200 to 19,200 & 85.9\% (481/560) & 75.0 to 96.2 & 5.04 to 5.28 \\
All &  & 172 &  &  & 13,760 rollouts &  &  \\
\bottomrule
\end{longtable}}

\subsection*{A. Per-model results}\phantomsection\addcontentsline{toc}{subsection}{A. Per-model results}

One row per model: the set it belongs to (grid, extension, run 2, run 3, replicate, S025 re-evaluation, cosine check, cool-down probe, or constant-rate checkpoint), training seed, demonstrations, training steps and multiple of the centre; successes of 80 with a 95\% Wilson interval; the number of rollouts in which the ball was gripped, was lifted, the arm started, and a red ball ended in the basket; the mean number of gripper closes per rollout; and the mean time to success. Whether the arm started was not recorded in the first ACT grid evaluation (25 models). Two grid rollouts are logged as lifted without being gripped, so a lifted count can exceed a gripped count by that much.

\subsection*{B. Per-condition results}\phantomsection\addcontentsline{toc}{subsection}{B. Per-condition results}

The same rows, with successes under each of the seven conditions: the ten standard placements run twice (20 rollouts), the four 10 mm ball shifts (10 rollouts each) and the two lamp positions (10 rollouts each).

\subsection*{C. Offline scores}\phantomsection\addcontentsline{toc}{subsection}{C. Offline scores}

The same rows, with mean absolute action error in degrees on the 25 hold-out demonstrations and on the 12-demonstration training probe, over the policy’s own action horizon and over the first 8 and 24 steps, and the hold-out value of the policy’s training loss. Errors are averaged over frames, on the weights tested in the twin.

\subsection*{D. Pre-specification record}\phantomsection\addcontentsline{toc}{subsection}{D. Pre-specification record}

The full texts are released unchanged (see Data availability).

{\small\setlength{\tabcolsep}{5pt}\renewcommand{\arraystretch}{1.15}
\begin{longtable}{>{\raggedright\arraybackslash}p{\dimexpr 0.4243\linewidth-2\tabcolsep\relax}>{\raggedright\arraybackslash}p{\dimexpr 0.1513\linewidth-2\tabcolsep\relax}>{\raggedright\arraybackslash}p{\dimexpr 0.4243\linewidth-2\tabcolsep\relax}}
\caption{Pre-specification record.}\\
\toprule
\textbf{Document} & \textbf{Written} & \textbf{Status} \\
\midrule
\endfirsthead
\toprule
\textbf{Document} & \textbf{Written} & \textbf{Status} \\
\midrule
\endhead
Pre-specification entry: design decisions and the analysis plan & 4 Nov 2026 & Pre-specified before training \\
Amendment 1: run-level variance, replicate seeds, bootstrap knee, power rule, extra checks & 5 Nov 2026 & Pre-specified before the grid was trained \\
ACT second-seed replication, pre-specification & 4 Dec 2026 & Exploratory; written before any replicate was trained \\
Addendum 1: S025 re-evaluation and third ACT run & 8 Dec 2026 & Exploratory; written after run 2’s result, before further runs \\
Addendum 2: cool-down check & 11 Dec 2026 & Exploratory; written before any constant-rate checkpoint was evaluated \\
Addendum 3: re-evaluation of the SmolVLA 9,600-step checkpoint & 15 Dec 2026 & Exploratory; written after the original result, before the re-run \\
Addendum 4: the two largest effects on 40 new placements & 25 Dec 2026 & Exploratory; written after all grid results and an external review, before any new-placement rollout \\
\bottomrule
\end{longtable}}

\subsection*{E. Compute}\phantomsection\addcontentsline{toc}{subsection}{E. Compute}

Twin evaluation ran on one workstation with an RTX 5090: 15,840 rollouts (Diffusion Policy’s 2,080 included) covering 83.6 hours of simulated time. The SmolVLA re-check of section 9.4 (80 rollouts) and the new-placement check of section 10.3 (560 rollouts) are in addition (16,480 rollouts in all); they are not in Tables A to C. Wall time summed over rollouts is 341 hours; several conditions ran at once, so elapsed time was shorter. ACT run 1 was trained on Hugging Face Jobs (A10G) and $\pi_{0.5}$ on Hugging Face Jobs (one H200). ACT runs 2 and 3, the ACT S050 replicate, the ACT extension and the SmolVLA grid were trained on Vega (A100), where the offline scoring also ran. The extension therefore continued, on A100 hardware, a run trained on an A10G. The S050 replicates of SmolVLA and $\pi_{0.5}$, the SmolVLA 3,000-step cosine check and the ACT cool-down probe were trained on Hugging Face Jobs (section 11.1).

\clearpage
\subsection*{F. Evaluations changed by the red-ball rule}\phantomsection\addcontentsline{toc}{subsection}{F. Evaluations changed by the red-ball rule}

The 18 evaluations of ACT, SmolVLA and $\pi_{0.5}$ in which at least one rollout scored as a success also had a red ball in the basket (31 rollouts; 23 of them in 12 grid models). Each evaluation has 80 rollouts. No new-placement evaluation is affected. Over the 18 evaluations the scored successes total 843, of which 31 had a red ball in the basket, leaving 812.

{\footnotesize\setlength{\tabcolsep}{4pt}\renewcommand{\arraystretch}{1.15}
\begin{longtable}{>{\raggedright\arraybackslash}p{\dimexpr 0.0865\linewidth-2\tabcolsep\relax}>{\raggedright\arraybackslash}p{\dimexpr 0.1730\linewidth-2\tabcolsep\relax}>{\raggedright\arraybackslash}p{\dimexpr 0.1730\linewidth-2\tabcolsep\relax}>{\raggedright\arraybackslash}p{\dimexpr 0.0865\linewidth-2\tabcolsep\relax}>{\raggedright\arraybackslash}p{\dimexpr 0.1250\linewidth-2\tabcolsep\relax}>{\raggedright\arraybackslash}p{\dimexpr 0.1626\linewidth-2\tabcolsep\relax}>{\raggedright\arraybackslash}p{\dimexpr 0.1933\linewidth-2\tabcolsep\relax}}
\caption{Evaluations changed by the red-ball rule.}\\
\toprule
\textbf{Policy} & \textbf{Evaluation} & \textbf{Demonstrations} & \textbf{Steps} & \textbf{Successes as scored} & \textbf{Of which red ball in basket} & \textbf{Successes with red ball as failure} \\
\midrule
\endfirsthead
\toprule
\textbf{Policy} & \textbf{Evaluation} & \textbf{Demonstrations} & \textbf{Steps} & \textbf{Successes as scored} & \textbf{Of which red ball in basket} & \textbf{Successes with red ball as failure} \\
\midrule
\endhead
ACT & Grid, run 1 & 12 & 40,000 & 25 & 1 & 24 \\
ACT & Grid, run 1 & 25 & 50,000 & 53 & 1 & 52 \\
ACT & Grid, run 1 & 100 & 70,000 & 63 & 2 & 61 \\
ACT & Grid, run 1 & 100 & 140,000 & 61 & 1 & 60 \\
ACT & Grid, run 2 & 25 & 50,000 & 26 & 1 & 25 \\
ACT & Grid, run 2 & 100 & 140,000 & 65 & 1 & 64 \\
ACT & Grid, run 3 & 12 & 40,000 & 12 & 3 & 9 \\
ACT & Grid, run 3 & 12 & 80,000 & 16 & 4 & 12 \\
ACT & Grid, run 3 & 25 & 12,500 & 28 & 1 & 27 \\
ACT & Grid, run 3 & 25 & 25,000 & 37 & 4 & 33 \\
ACT & Grid, run 3 & 50 & 30,000 & 58 & 2 & 56 \\
ACT & Extension of run 1 & 25 & 150,000 & 49 & 2 & 47 \\
ACT & Extension of run 1 & 100 & 245,000 & 63 & 1 & 62 \\
ACT & Extension of run 1 & 100 & 280,000 & 63 & 2 & 61 \\
ACT & S025 re-evaluation, run 2 & 25 & 50,000 & 36 & 1 & 35 \\
SmolVLA & Constant-rate checkpoint & 50 & 4,800 & 42 & 1 & 41 \\
$\pi_{0.5}$ & Grid & 25 & 4,000 & 73 & 2 & 71 \\
$\pi_{0.5}$ & Constant-rate checkpoint & 50 & 6,000 & 73 & 1 & 72 \\
\bottomrule
\end{longtable}}

\begin{landscape}
\setcounter{table}{0}\renewcommand{\thetable}{A\arabic{table}}\renewcommand{\theHtable}{A\arabic{table}}\footnotesize\setlength{\tabcolsep}{4pt}
\begin{longtable}{llrrrrrrrrrrrrrr}
\caption{Per-model results in the twin: 172 evaluations of 166 distinct checkpoints, 80 rollouts each. Intervals are 95\% Wilson intervals. Gripped, lifted, started and red in basket are counts of 80 rollouts.}\label{tab:appA}\\
\toprule
Set & Seed & Demos & Steps & x centre & Successes & Success \% & 95\% low & 95\% high & Gripped & Lifted & Started & Red in basket & Attempts & Time to success s \\
\midrule
\endfirsthead
\multicolumn{15}{l}{\emph{Table \ref{tab:appA} continued}}\\
\toprule
Set & Seed & Demos & Steps & x centre & Successes & Success \% & 95\% low & 95\% high & Gripped & Lifted & Started & Red in basket & Attempts & Time to success s \\
\midrule
\endhead
\bottomrule
\endfoot
\multicolumn{15}{l}{\textbf{ACT}}\\
Grid & 20261101 & 12 & 5\,000 & 0.25 & 5 & 6.2 & 2.7 & 13.8 & 31 & 31 & n/r & 1 & 4.7 & 24.1 \\
Grid & 20261101 & 12 & 10\,000 & 0.5 & 7 & 8.8 & 4.3 & 17.0 & 29 & 28 & n/r & 0 & 5.5 & 15.0 \\
Grid & 20261101 & 12 & 20\,000 & 1 & 21 & 26.2 & 17.9 & 36.8 & 34 & 32 & n/r & 1 & 5.8 & 16.9 \\
Grid & 20261101 & 12 & 40\,000 & 2 & 25 & 31.2 & 22.2 & 42.1 & 31 & 31 & n/r & 1 & 5.9 & 13.9 \\
Grid & 20261101 & 12 & 80\,000 & 4 & 25 & 31.2 & 22.2 & 42.1 & 28 & 26 & n/r & 0 & 6.5 & 15.1 \\
Grid & 20261101 & 25 & 6\,250 & 0.25 & 3 & 3.8 & 1.3 & 10.5 & 44 & 38 & n/r & 0 & 4.3 & 16.4 \\
Grid & 20261101 & 25 & 12\,500 & 0.5 & 30 & 37.5 & 27.7 & 48.5 & 48 & 38 & n/r & 0 & 4.9 & 18.4 \\
Grid & 20261101 & 25 & 25\,000 & 1 & 37 & 46.2 & 35.7 & 57.1 & 46 & 38 & n/r & 0 & 4.5 & 15.3 \\
Grid & 20261101 & 25 & 50\,000 & 2 & 53 & 66.2 & 55.4 & 75.7 & 56 & 54 & n/r & 1 & 3.7 & 13.4 \\
Grid & 20261101 & 25 & 100\,000 & 4 & 60 & 75.0 & 64.5 & 83.2 & 63 & 61 & n/r & 0 & 3.5 & 14.3 \\
Grid & 20261101 & 50 & 7\,500 & 0.25 & 42 & 52.5 & 41.7 & 63.1 & 47 & 47 & n/r & 0 & 2.6 & 15.7 \\
Grid & 20261101 & 50 & 15\,000 & 0.5 & 50 & 62.5 & 51.5 & 72.3 & 53 & 50 & n/r & 0 & 3.6 & 15.9 \\
Grid & 20261101 & 50 & 30\,000 & 1 & 56 & 70.0 & 59.2 & 78.9 & 57 & 57 & n/r & 0 & 2.8 & 11.9 \\
Grid & 20261101 & 50 & 60\,000 & 2 & 53 & 66.2 & 55.4 & 75.7 & 53 & 53 & n/r & 0 & 3.7 & 14.3 \\
Grid & 20261101 & 50 & 120\,000 & 4 & 52 & 65.0 & 54.1 & 74.5 & 52 & 52 & n/r & 0 & 3.7 & 13.8 \\
Grid & 20261101 & 100 & 8\,750 & 0.25 & 27 & 33.8 & 24.3 & 44.6 & 38 & 38 & n/r & 0 & 3.7 & 16.2 \\
Grid & 20261101 & 100 & 17\,500 & 0.5 & 55 & 68.8 & 57.9 & 77.8 & 58 & 58 & n/r & 0 & 3.6 & 14.2 \\
Grid & 20261101 & 100 & 35\,000 & 1 & 63 & 78.8 & 68.6 & 86.3 & 64 & 63 & n/r & 0 & 2.8 & 11.9 \\
Grid & 20261101 & 100 & 70\,000 & 2 & 63 & 78.8 & 68.6 & 86.3 & 65 & 64 & n/r & 2 & 2.7 & 11.6 \\
Grid & 20261101 & 100 & 140\,000 & 4 & 61 & 76.2 & 65.9 & 84.2 & 62 & 62 & n/r & 1 & 2.9 & 11.2 \\
Grid & 20261101 & 200 & 10\,000 & 0.25 & 28 & 35.0 & 25.5 & 45.9 & 64 & 64 & n/r & 0 & 1.9 & 12.5 \\
Grid & 20261101 & 200 & 20\,000 & 0.5 & 54 & 67.5 & 56.6 & 76.8 & 60 & 60 & n/r & 0 & 2.3 & 9.2 \\
Grid & 20261101 & 200 & 40\,000 & 1 & 59 & 73.8 & 63.2 & 82.1 & 62 & 62 & n/r & 0 & 2.3 & 9.4 \\
Grid & 20261101 & 200 & 80\,000 & 2 & 71 & 88.8 & 80.0 & 94.0 & 72 & 71 & n/r & 0 & 1.9 & 8.7 \\
Grid & 20261101 & 200 & 160\,000 & 4 & 75 & 93.8 & 86.2 & 97.3 & 76 & 76 & n/r & 0 & 1.6 & 10.3 \\
\addlinespace
Extension, 5$\times$ to 8$\times$ & 20261101 & 12 & 100\,000 & 5 & 19 & 23.8 & 15.8 & 34.1 & 24 & 21 & 80 & 0 & 7.0 & 17.6 \\
Extension, 5$\times$ to 8$\times$ & 20261101 & 12 & 120\,000 & 6 & 11 & 13.8 & 7.9 & 23.0 & 19 & 19 & 80 & 1 & 7.2 & 14.8 \\
Extension, 5$\times$ to 8$\times$ & 20261101 & 12 & 140\,000 & 7 & 17 & 21.2 & 13.7 & 31.4 & 18 & 18 & 80 & 0 & 7.0 & 12.8 \\
Extension, 5$\times$ to 8$\times$ & 20261101 & 12 & 160\,000 & 8 & 24 & 30.0 & 21.1 & 40.8 & 28 & 26 & 80 & 0 & 6.5 & 14.5 \\
Extension, 5$\times$ to 8$\times$ & 20261101 & 25 & 125\,000 & 5 & 61 & 76.2 & 65.9 & 84.2 & 63 & 62 & 80 & 0 & 3.1 & 13.8 \\
Extension, 5$\times$ to 8$\times$ & 20261101 & 25 & 150\,000 & 6 & 49 & 61.2 & 50.3 & 71.2 & 50 & 50 & 80 & 2 & 4.0 & 14.3 \\
Extension, 5$\times$ to 8$\times$ & 20261101 & 25 & 175\,000 & 7 & 57 & 71.2 & 60.5 & 80.0 & 57 & 57 & 80 & 0 & 3.3 & 13.2 \\
Extension, 5$\times$ to 8$\times$ & 20261101 & 25 & 200\,000 & 8 & 55 & 68.8 & 57.9 & 77.8 & 55 & 55 & 80 & 0 & 3.4 & 13.3 \\
Extension, 5$\times$ to 8$\times$ & 20261101 & 50 & 150\,000 & 5 & 57 & 71.2 & 60.5 & 80.0 & 59 & 57 & 80 & 0 & 3.9 & 16.4 \\
Extension, 5$\times$ to 8$\times$ & 20261101 & 50 & 180\,000 & 6 & 56 & 70.0 & 59.2 & 78.9 & 57 & 57 & 80 & 0 & 3.5 & 14.9 \\
Extension, 5$\times$ to 8$\times$ & 20261101 & 50 & 210\,000 & 7 & 49 & 61.2 & 50.3 & 71.2 & 49 & 49 & 80 & 0 & 3.8 & 14.5 \\
Extension, 5$\times$ to 8$\times$ & 20261101 & 50 & 240\,000 & 8 & 53 & 66.2 & 55.4 & 75.7 & 54 & 54 & 80 & 0 & 3.5 & 13.6 \\
Extension, 5$\times$ to 8$\times$ & 20261101 & 100 & 175\,000 & 5 & 70 & 87.5 & 78.5 & 93.1 & 70 & 70 & 80 & 0 & 2.5 & 12.0 \\
Extension, 5$\times$ to 8$\times$ & 20261101 & 100 & 210\,000 & 6 & 67 & 83.8 & 74.2 & 90.3 & 69 & 69 & 80 & 0 & 2.8 & 12.7 \\
Extension, 5$\times$ to 8$\times$ & 20261101 & 100 & 245\,000 & 7 & 63 & 78.8 & 68.6 & 86.3 & 64 & 64 & 80 & 1 & 2.9 & 12.1 \\
Extension, 5$\times$ to 8$\times$ & 20261101 & 100 & 280\,000 & 8 & 63 & 78.8 & 68.6 & 86.3 & 64 & 64 & 80 & 2 & 2.6 & 11.2 \\
Extension, 5$\times$ to 8$\times$ & 20261101 & 200 & 200\,000 & 5 & 72 & 90.0 & 81.5 & 94.8 & 73 & 73 & 80 & 0 & 2.0 & 10.8 \\
Extension, 5$\times$ to 8$\times$ & 20261101 & 200 & 240\,000 & 6 & 63 & 78.8 & 68.6 & 86.3 & 65 & 65 & 80 & 0 & 2.6 & 9.8 \\
Extension, 5$\times$ to 8$\times$ & 20261101 & 200 & 280\,000 & 7 & 66 & 82.5 & 72.7 & 89.3 & 71 & 71 & 80 & 0 & 2.2 & 10.0 \\
Extension, 5$\times$ to 8$\times$ & 20261101 & 200 & 320\,000 & 8 & 74 & 92.5 & 84.6 & 96.5 & 75 & 75 & 80 & 0 & 1.9 & 10.9 \\
\addlinespace
Run 2 & 20261102 & 12 & 5\,000 & 0.25 & 0 & 0.0 & 0.0 & 4.6 & 22 & 19 & 80 & 0 & 5.4 &  \\
Run 2 & 20261102 & 12 & 10\,000 & 0.5 & 5 & 6.2 & 2.7 & 13.8 & 23 & 20 & 80 & 0 & 5.7 & 17.2 \\
Run 2 & 20261102 & 12 & 20\,000 & 1 & 26 & 32.5 & 23.2 & 43.4 & 33 & 30 & 80 & 0 & 5.3 & 14.5 \\
Run 2 & 20261102 & 12 & 40\,000 & 2 & 26 & 32.5 & 23.2 & 43.4 & 29 & 29 & 80 & 0 & 5.0 & 12.8 \\
Run 2 & 20261102 & 12 & 80\,000 & 4 & 16 & 20.0 & 12.7 & 30.0 & 19 & 18 & 80 & 0 & 5.6 & 11.5 \\
Run 2 & 20261102 & 25 & 6\,250 & 0.25 & 0 & 0.0 & 0.0 & 4.6 & 50 & 49 & 80 & 0 & 3.2 &  \\
Run 2 & 20261102 & 25 & 12\,500 & 0.5 & 19 & 23.8 & 15.8 & 34.1 & 51 & 51 & 80 & 0 & 4.0 & 14.2 \\
Run 2 & 20261102 & 25 & 25\,000 & 1 & 20 & 25.0 & 16.8 & 35.5 & 24 & 24 & 80 & 0 & 5.9 & 13.9 \\
Run 2 & 20261102 & 25 & 50\,000 & 2 & 26 & 32.5 & 23.2 & 43.4 & 28 & 28 & 80 & 1 & 5.4 & 14.1 \\
Run 2 & 20261102 & 25 & 100\,000 & 4 & 33 & 41.2 & 31.1 & 52.2 & 34 & 33 & 80 & 0 & 5.4 & 13.6 \\
Run 2 & 20261102 & 50 & 7\,500 & 0.25 & 3 & 3.8 & 1.3 & 10.5 & 37 & 37 & 80 & 0 & 4.3 & 23.1 \\
Run 2 & 20261102 & 50 & 15\,000 & 0.5 & 47 & 58.8 & 47.8 & 68.9 & 57 & 57 & 80 & 0 & 3.6 & 16.5 \\
Run 2 & 20261102 & 50 & 30\,000 & 1 & 51 & 63.8 & 52.8 & 73.4 & 52 & 52 & 80 & 0 & 3.7 & 13.7 \\
Run 2 & 20261102 & 50 & 60\,000 & 2 & 61 & 76.2 & 65.9 & 84.2 & 61 & 61 & 80 & 0 & 3.4 & 12.8 \\
Run 2 & 20261102 & 50 & 120\,000 & 4 & 50 & 62.5 & 51.5 & 72.3 & 50 & 50 & 80 & 0 & 4.0 & 13.4 \\
Run 2 & 20261102 & 100 & 8\,750 & 0.25 & 45 & 56.2 & 45.3 & 66.6 & 59 & 57 & 80 & 0 & 3.7 & 13.0 \\
Run 2 & 20261102 & 100 & 17\,500 & 0.5 & 38 & 47.5 & 36.9 & 58.3 & 47 & 45 & 80 & 0 & 4.0 & 15.7 \\
Run 2 & 20261102 & 100 & 35\,000 & 1 & 68 & 85.0 & 75.6 & 91.2 & 69 & 68 & 80 & 0 & 2.4 & 11.6 \\
Run 2 & 20261102 & 100 & 70\,000 & 2 & 64 & 80.0 & 70.0 & 87.3 & 64 & 64 & 80 & 0 & 2.9 & 11.0 \\
Run 2 & 20261102 & 100 & 140\,000 & 4 & 65 & 81.2 & 71.3 & 88.3 & 65 & 65 & 80 & 1 & 2.7 & 11.4 \\
Run 2 & 20261102 & 200 & 10\,000 & 0.25 & 4 & 5.0 & 2.0 & 12.2 & 68 & 65 & 80 & 0 & 3.0 & 13.4 \\
Run 2 & 20261102 & 200 & 20\,000 & 0.5 & 66 & 82.5 & 72.7 & 89.3 & 71 & 71 & 80 & 0 & 3.2 & 14.8 \\
Run 2 & 20261102 & 200 & 40\,000 & 1 & 60 & 75.0 & 64.5 & 83.2 & 71 & 70 & 80 & 0 & 1.8 & 10.1 \\
Run 2 & 20261102 & 200 & 80\,000 & 2 & 73 & 91.2 & 83.0 & 95.7 & 73 & 73 & 80 & 0 & 1.6 & 9.7 \\
Run 2 & 20261102 & 200 & 160\,000 & 4 & 61 & 76.2 & 65.9 & 84.2 & 61 & 61 & 80 & 0 & 2.4 & 9.3 \\
\addlinespace
Run 3 & 20261103 & 12 & 5\,000 & 0.25 & 2 & 2.5 & 0.7 & 8.7 & 10 & 9 & 80 & 0 & 4.3 & 17.7 \\
Run 3 & 20261103 & 12 & 10\,000 & 0.5 & 6 & 7.5 & 3.5 & 15.4 & 14 & 14 & 80 & 0 & 5.5 & 10.8 \\
Run 3 & 20261103 & 12 & 20\,000 & 1 & 9 & 11.2 & 6.0 & 20.0 & 16 & 15 & 80 & 0 & 6.2 & 12.8 \\
Run 3 & 20261103 & 12 & 40\,000 & 2 & 12 & 15.0 & 8.8 & 24.4 & 18 & 18 & 80 & 3 & 5.8 & 11.6 \\
Run 3 & 20261103 & 12 & 80\,000 & 4 & 16 & 20.0 & 12.7 & 30.0 & 19 & 19 & 80 & 6 & 6.3 & 9.8 \\
Run 3 & 20261103 & 25 & 6\,250 & 0.25 & 6 & 7.5 & 3.5 & 15.4 & 13 & 13 & 80 & 0 & 4.8 & 18.5 \\
Run 3 & 20261103 & 25 & 12\,500 & 0.5 & 28 & 35.0 & 25.5 & 45.9 & 31 & 30 & 80 & 1 & 4.9 & 13.4 \\
Run 3 & 20261103 & 25 & 25\,000 & 1 & 37 & 46.2 & 35.7 & 57.1 & 39 & 38 & 80 & 4 & 5.4 & 11.4 \\
Run 3 & 20261103 & 25 & 50\,000 & 2 & 43 & 53.8 & 42.9 & 64.3 & 44 & 44 & 80 & 1 & 5.6 & 15.2 \\
Run 3 & 20261103 & 25 & 100\,000 & 4 & 43 & 53.8 & 42.9 & 64.3 & 45 & 45 & 80 & 1 & 5.2 & 14.3 \\
Run 3 & 20261103 & 50 & 7\,500 & 0.25 & 60 & 75.0 & 64.5 & 83.2 & 64 & 64 & 80 & 0 & 3.0 & 15.1 \\
Run 3 & 20261103 & 50 & 15\,000 & 0.5 & 49 & 61.2 & 50.3 & 71.2 & 51 & 51 & 80 & 0 & 4.2 & 14.0 \\
Run 3 & 20261103 & 50 & 30\,000 & 1 & 58 & 72.5 & 61.9 & 81.1 & 58 & 59 & 80 & 2 & 3.4 & 13.3 \\
Run 3 & 20261103 & 50 & 60\,000 & 2 & 49 & 61.2 & 50.3 & 71.2 & 49 & 49 & 80 & 0 & 4.1 & 12.1 \\
Run 3 & 20261103 & 50 & 120\,000 & 4 & 50 & 62.5 & 51.5 & 72.3 & 51 & 51 & 80 & 0 & 4.2 & 13.6 \\
Run 3 & 20261103 & 100 & 8\,750 & 0.25 & 46 & 57.5 & 46.6 & 67.7 & 55 & 51 & 80 & 0 & 4.1 & 16.0 \\
Run 3 & 20261103 & 100 & 17\,500 & 0.5 & 69 & 86.2 & 77.0 & 92.1 & 69 & 69 & 80 & 0 & 2.5 & 13.2 \\
Run 3 & 20261103 & 100 & 35\,000 & 1 & 74 & 92.5 & 84.6 & 96.5 & 76 & 75 & 80 & 0 & 2.4 & 12.5 \\
Run 3 & 20261103 & 100 & 70\,000 & 2 & 71 & 88.8 & 80.0 & 94.0 & 71 & 71 & 80 & 0 & 1.9 & 9.0 \\
Run 3 & 20261103 & 100 & 140\,000 & 4 & 74 & 92.5 & 84.6 & 96.5 & 74 & 74 & 80 & 0 & 2.1 & 10.9 \\
Run 3 & 20261103 & 200 & 10\,000 & 0.25 & 2 & 2.5 & 0.7 & 8.7 & 42 & 42 & 80 & 0 & 2.7 & 13.8 \\
Run 3 & 20261103 & 200 & 20\,000 & 0.5 & 67 & 83.8 & 74.2 & 90.3 & 68 & 68 & 80 & 0 & 2.4 & 12.3 \\
Run 3 & 20261103 & 200 & 40\,000 & 1 & 72 & 90.0 & 81.5 & 94.8 & 73 & 73 & 80 & 0 & 1.6 & 9.2 \\
Run 3 & 20261103 & 200 & 80\,000 & 2 & 54 & 67.5 & 56.6 & 76.8 & 54 & 54 & 80 & 0 & 2.3 & 9.9 \\
Run 3 & 20261103 & 200 & 160\,000 & 4 & 71 & 88.8 & 80.0 & 94.0 & 71 & 71 & 80 & 0 & 1.6 & 9.3 \\
\addlinespace
Replicate & 20261103 & 50 & 30\,000 & 1 & 63 & 78.8 & 68.6 & 86.3 & 63 & 63 & 80 & 0 & 2.8 & 12.3 \\
\addlinespace
S025 re-evaluation, run 1 & 20261101 & 25 & 25\,000 & 1 & 35 & 43.8 & 33.4 & 54.7 & 42 & 37 & 80 & 0 & 5.0 & 17.4 \\
S025 re-evaluation, run 1 & 20261101 & 25 & 50\,000 & 2 & 50 & 62.5 & 51.5 & 72.3 & 52 & 51 & 80 & 1 & 3.9 & 15.0 \\
S025 re-evaluation, run 1 & 20261101 & 25 & 100\,000 & 4 & 63 & 78.8 & 68.6 & 86.3 & 63 & 63 & 80 & 0 & 3.5 & 15.3 \\
\addlinespace
S025 re-evaluation, run 2 & 20261102 & 25 & 25\,000 & 1 & 27 & 33.8 & 24.3 & 44.6 & 30 & 28 & 80 & 0 & 5.5 & 15.1 \\
S025 re-evaluation, run 2 & 20261102 & 25 & 50\,000 & 2 & 36 & 45.0 & 34.6 & 55.9 & 36 & 36 & 80 & 1 & 4.9 & 14.1 \\
S025 re-evaluation, run 2 & 20261102 & 25 & 100\,000 & 4 & 33 & 41.2 & 31.1 & 52.2 & 33 & 33 & 80 & 0 & 5.4 & 13.3 \\
\addlinespace
Cool-down probe & 20261101 & 50 & 120\,000 & 4 & 58 & 72.5 & 61.9 & 81.1 & 58 & 58 & 80 & 0 & 3.6 & 14.9 \\
\midrule
\multicolumn{15}{l}{\textbf{$\pi\_{0.5}$}}\\
Grid & 20261101 & 12 & 1\,500 & 0.5 & 54 & 67.5 & 56.6 & 76.8 & 54 & 54 & 80 & 5 & 4.9 & 11.6 \\
Grid & 20261101 & 12 & 3\,000 & 1 & 41 & 51.2 & 40.5 & 61.9 & 41 & 41 & 80 & 6 & 7.0 & 10.2 \\
Grid & 20261101 & 12 & 6\,000 & 2 & 34 & 42.5 & 32.3 & 53.4 & 34 & 34 & 80 & 2 & 8.8 & 9.3 \\
Grid & 20261101 & 12 & 12\,000 & 4 & 30 & 37.5 & 27.7 & 48.5 & 30 & 30 & 80 & 2 & 9.4 & 9.4 \\
Grid & 20261101 & 25 & 2\,000 & 0.5 & 75 & 93.8 & 86.2 & 97.3 & 75 & 75 & 80 & 0 & 2.2 & 10.0 \\
Grid & 20261101 & 25 & 4\,000 & 1 & 73 & 91.2 & 83.0 & 95.7 & 73 & 73 & 80 & 2 & 3.2 & 11.0 \\
Grid & 20261101 & 25 & 8\,000 & 2 & 69 & 86.2 & 77.0 & 92.1 & 71 & 70 & 80 & 1 & 3.7 & 10.6 \\
Grid & 20261101 & 25 & 16\,000 & 4 & 51 & 63.8 & 52.8 & 73.4 & 52 & 52 & 80 & 0 & 7.5 & 12.1 \\
Grid & 20261101 & 50 & 1\,500 & 0.25 & 79 & 98.8 & 93.3 & 99.8 & 79 & 79 & 80 & 0 & 1.3 & 9.5 \\
Grid & 20261101 & 50 & 3\,000 & 0.5 & 75 & 93.8 & 86.2 & 97.3 & 75 & 75 & 80 & 0 & 1.9 & 9.2 \\
Grid & 20261101 & 50 & 6\,000 & 1 & 75 & 93.8 & 86.2 & 97.3 & 76 & 76 & 80 & 0 & 2.2 & 9.7 \\
Grid & 20261101 & 50 & 12\,000 & 2 & 72 & 90.0 & 81.5 & 94.8 & 72 & 72 & 80 & 0 & 2.5 & 9.5 \\
Grid & 20261101 & 50 & 24\,000 & 4 & 63 & 78.8 & 68.6 & 86.3 & 63 & 63 & 80 & 0 & 4.0 & 8.9 \\
Grid & 20261101 & 100 & 2\,000 & 0.25 & 79 & 98.8 & 93.3 & 99.8 & 79 & 79 & 80 & 0 & 1.4 & 9.8 \\
Grid & 20261101 & 100 & 4\,000 & 0.5 & 75 & 93.8 & 86.2 & 97.3 & 76 & 75 & 80 & 0 & 2.3 & 9.9 \\
Grid & 20261101 & 100 & 8\,000 & 1 & 73 & 91.2 & 83.0 & 95.7 & 73 & 73 & 80 & 0 & 2.6 & 9.9 \\
Grid & 20261101 & 100 & 16\,000 & 2 & 76 & 95.0 & 87.8 & 98.0 & 77 & 76 & 80 & 0 & 2.1 & 9.9 \\
Grid & 20261101 & 100 & 32\,000 & 4 & 73 & 91.2 & 83.0 & 95.7 & 75 & 75 & 80 & 0 & 3.0 & 10.5 \\
Grid & 20261101 & 200 & 3\,000 & 0.25 & 79 & 98.8 & 93.3 & 99.8 & 79 & 79 & 80 & 0 & 1.3 & 9.9 \\
Grid & 20261101 & 200 & 6\,000 & 0.5 & 79 & 98.8 & 93.3 & 99.8 & 79 & 79 & 80 & 0 & 1.3 & 9.3 \\
Grid & 20261101 & 200 & 12\,000 & 1 & 79 & 98.8 & 93.3 & 99.8 & 80 & 80 & 80 & 0 & 1.5 & 9.7 \\
Grid & 20261101 & 200 & 24\,000 & 2 & 80 & 100.0 & 95.4 & 100.0 & 80 & 80 & 80 & 0 & 1.5 & 9.8 \\
Grid & 20261101 & 200 & 48\,000 & 4 & 79 & 98.8 & 93.3 & 99.8 & 79 & 79 & 80 & 0 & 2.2 & 11.0 \\
\addlinespace
Replicate & 20261102 & 50 & 6\,000 & 1 & 76 & 95.0 & 87.8 & 98.0 & 76 & 76 & 80 & 0 & 2.0 & 9.6 \\
\addlinespace
Replicate & 20261103 & 50 & 6\,000 & 1 & 71 & 88.8 & 80.0 & 94.0 & 72 & 71 & 80 & 0 & 3.0 & 9.4 \\
\addlinespace
Cosine check & 20261101 & 50 & 6\,000 & 1 & 78 & 97.5 & 91.3 & 99.3 & 79 & 79 & 80 & 0 & 1.5 & 9.2 \\
\addlinespace
Constant-rate checkpoint & 20261101 & 50 & 1\,200 & 0.2 & 77 & 96.2 & 89.5 & 98.7 & 77 & 77 & 80 & 0 & 1.8 & 10.3 \\
Constant-rate checkpoint & 20261101 & 50 & 2\,400 & 0.4 & 73 & 91.2 & 83.0 & 95.7 & 74 & 74 & 80 & 0 & 2.1 & 9.7 \\
Constant-rate checkpoint & 20261101 & 50 & 4\,800 & 0.8 & 69 & 86.2 & 77.0 & 92.1 & 69 & 69 & 80 & 0 & 3.0 & 9.7 \\
Constant-rate checkpoint & 20261101 & 50 & 6\,000 & 1 & 73 & 91.2 & 83.0 & 95.7 & 73 & 73 & 80 & 1 & 2.6 & 10.0 \\
Constant-rate checkpoint & 20261101 & 50 & 9\,600 & 1.6 & 63 & 78.8 & 68.6 & 86.3 & 64 & 63 & 80 & 1 & 4.1 & 9.6 \\
Constant-rate checkpoint & 20261101 & 50 & 12\,000 & 2 & 60 & 75.0 & 64.5 & 83.2 & 60 & 60 & 80 & 1 & 4.3 & 8.9 \\
Constant-rate checkpoint & 20261101 & 50 & 19\,200 & 3.2 & 66 & 82.5 & 72.7 & 89.3 & 66 & 66 & 80 & 0 & 3.4 & 9.4 \\
\midrule
\multicolumn{15}{l}{\textbf{SmolVLA}}\\
Grid & 20261101 & 12 & 1\,250 & 0.25 & 10 & 12.5 & 6.9 & 21.5 & 18 & 18 & 80 & 0 & 7.3 & 11.6 \\
Grid & 20261101 & 12 & 2\,500 & 0.5 & 11 & 13.8 & 7.9 & 23.0 & 17 & 17 & 80 & 0 & 10.2 & 9.6 \\
Grid & 20261101 & 12 & 5\,000 & 1 & 15 & 18.8 & 11.7 & 28.7 & 15 & 15 & 80 & 0 & 9.7 & 9.9 \\
Grid & 20261101 & 12 & 10\,000 & 2 & 10 & 12.5 & 6.9 & 21.5 & 10 & 10 & 80 & 0 & 10.3 & 8.9 \\
Grid & 20261101 & 12 & 20\,000 & 4 & 11 & 13.8 & 7.9 & 23.0 & 11 & 11 & 80 & 0 & 10.0 & 9.1 \\
Grid & 20261101 & 25 & 1\,250 & 0.25 & 19 & 23.8 & 15.8 & 34.1 & 39 & 38 & 80 & 0 & 6.2 & 13.6 \\
Grid & 20261101 & 25 & 2\,500 & 0.5 & 40 & 50.0 & 39.3 & 60.7 & 52 & 52 & 80 & 0 & 4.6 & 12.0 \\
Grid & 20261101 & 25 & 5\,000 & 1 & 41 & 51.2 & 40.5 & 61.9 & 43 & 43 & 80 & 0 & 6.3 & 9.7 \\
Grid & 20261101 & 25 & 10\,000 & 2 & 47 & 58.8 & 47.8 & 68.9 & 50 & 49 & 80 & 0 & 6.1 & 11.0 \\
Grid & 20261101 & 25 & 20\,000 & 4 & 46 & 57.5 & 46.6 & 67.7 & 46 & 46 & 80 & 0 & 6.2 & 10.8 \\
Grid & 20261101 & 50 & 1\,500 & 0.25 & 6 & 7.5 & 3.5 & 15.4 & 18 & 18 & 80 & 0 & 9.3 & 14.9 \\
Grid & 20261101 & 50 & 3\,000 & 0.5 & 24 & 30.0 & 21.1 & 40.8 & 33 & 33 & 80 & 0 & 8.0 & 11.4 \\
Grid & 20261101 & 50 & 6\,000 & 1 & 42 & 52.5 & 41.7 & 63.1 & 49 & 49 & 80 & 0 & 6.4 & 10.7 \\
Grid & 20261101 & 50 & 12\,000 & 2 & 48 & 60.0 & 49.0 & 70.0 & 54 & 52 & 80 & 0 & 6.3 & 11.4 \\
Grid & 20261101 & 50 & 24\,000 & 4 & 55 & 68.8 & 57.9 & 77.8 & 56 & 55 & 80 & 0 & 5.5 & 11.7 \\
Grid & 20261101 & 100 & 2\,000 & 0.25 & 24 & 30.0 & 21.1 & 40.8 & 54 & 54 & 80 & 0 & 5.3 & 14.0 \\
Grid & 20261101 & 100 & 4\,000 & 0.5 & 54 & 67.5 & 56.6 & 76.8 & 60 & 60 & 80 & 0 & 4.8 & 11.7 \\
Grid & 20261101 & 100 & 8\,000 & 1 & 58 & 72.5 & 61.9 & 81.1 & 64 & 64 & 80 & 0 & 4.1 & 11.3 \\
Grid & 20261101 & 100 & 16\,000 & 2 & 60 & 75.0 & 64.5 & 83.2 & 62 & 62 & 80 & 0 & 4.6 & 10.4 \\
Grid & 20261101 & 100 & 32\,000 & 4 & 59 & 73.8 & 63.2 & 82.1 & 60 & 59 & 80 & 0 & 5.0 & 10.3 \\
Grid & 20261101 & 200 & 3\,000 & 0.25 & 52 & 65.0 & 54.1 & 74.5 & 66 & 66 & 80 & 0 & 4.7 & 14.5 \\
Grid & 20261101 & 200 & 6\,000 & 0.5 & 52 & 65.0 & 54.1 & 74.5 & 62 & 61 & 80 & 0 & 6.2 & 14.7 \\
Grid & 20261101 & 200 & 12\,000 & 1 & 65 & 81.2 & 71.3 & 88.3 & 69 & 68 & 80 & 0 & 4.3 & 12.4 \\
Grid & 20261101 & 200 & 24\,000 & 2 & 63 & 78.8 & 68.6 & 86.3 & 68 & 65 & 80 & 0 & 4.4 & 11.8 \\
Grid & 20261101 & 200 & 48\,000 & 4 & 61 & 76.2 & 65.9 & 84.2 & 67 & 64 & 80 & 0 & 4.2 & 10.5 \\
\addlinespace
Replicate & 20261102 & 50 & 6\,000 & 1 & 39 & 48.8 & 38.1 & 59.5 & 42 & 42 & 80 & 0 & 6.9 & 11.1 \\
\addlinespace
Replicate & 20261103 & 50 & 6\,000 & 1 & 53 & 66.2 & 55.4 & 75.7 & 56 & 55 & 80 & 0 & 5.8 & 12.7 \\
\addlinespace
Cosine check & 20261101 & 50 & 3\,000 & 0.5 & 24 & 30.0 & 21.1 & 40.8 & 33 & 33 & 80 & 0 & 8.8 & 11.3 \\
Cosine check & 20261101 & 50 & 6\,000 & 1 & 39 & 48.8 & 38.1 & 59.5 & 41 & 41 & 80 & 0 & 7.6 & 10.5 \\
\addlinespace
Constant-rate checkpoint & 20261101 & 50 & 1\,200 & 0.2 & 5 & 6.2 & 2.7 & 13.8 & 9 & 9 & 80 & 0 & 9.7 & 14.8 \\
Constant-rate checkpoint & 20261101 & 50 & 2\,400 & 0.4 & 4 & 5.0 & 2.0 & 12.2 & 6 & 6 & 80 & 0 & 9.8 & 14.5 \\
Constant-rate checkpoint & 20261101 & 50 & 4\,800 & 0.8 & 42 & 52.5 & 41.7 & 63.1 & 46 & 45 & 80 & 1 & 6.5 & 11.7 \\
Constant-rate checkpoint & 20261101 & 50 & 6\,000 & 1 & 44 & 55.0 & 44.1 & 65.4 & 53 & 53 & 80 & 0 & 6.2 & 10.1 \\
Constant-rate checkpoint & 20261101 & 50 & 9\,600 & 1.6 & 16 & 20.0 & 12.7 & 30.0 & 18 & 18 & 80 & 0 & 10.4 & 14.0 \\
Constant-rate checkpoint & 20261101 & 50 & 12\,000 & 2 & 39 & 48.8 & 38.1 & 59.5 & 42 & 42 & 80 & 0 & 6.8 & 12.2 \\
Constant-rate checkpoint & 20261101 & 50 & 19\,200 & 3.2 & 50 & 62.5 & 51.5 & 72.3 & 52 & 52 & 80 & 0 & 6.0 & 14.3 \\
\bottomrule
\end{longtable}
\noindent{\footnotesize Seed is the training seed. Started was not recorded (n/r) for the first ACT grid evaluation. Attempts is the mean number of gripper closes per rollout; time to success is the mean over successful rollouts.}
\clearpage
\begin{longtable}{llrrrrrrrrrrr}
\caption{Successes per evaluation condition. Standard is the ten placements run twice (20 rollouts); each ball shift (10 mm) and each lamp position (30 degrees) has 10 rollouts.}\label{tab:appB}\\
\toprule
Set & Seed & Demos & Steps & Standard /20 & Forward /10 & Back /10 & Left /10 & Right /10 & Lamp left /10 & Lamp right /10 & All /80 \\
\midrule
\endfirsthead
\multicolumn{12}{l}{\emph{Table \ref{tab:appB} continued}}\\
\toprule
Set & Seed & Demos & Steps & Standard /20 & Forward /10 & Back /10 & Left /10 & Right /10 & Lamp left /10 & Lamp right /10 & All /80 \\
\midrule
\endhead
\bottomrule
\endfoot
\multicolumn{12}{l}{\textbf{ACT}}\\
Grid & 20261101 & 12 & 5\,000 & 0 & 0 & 2 & 0 & 2 & 1 & 0 & 5 \\
Grid & 20261101 & 12 & 10\,000 & 2 & 2 & 1 & 0 & 0 & 1 & 1 & 7 \\
Grid & 20261101 & 12 & 20\,000 & 7 & 2 & 3 & 2 & 4 & 2 & 1 & 21 \\
Grid & 20261101 & 12 & 40\,000 & 7 & 3 & 3 & 2 & 3 & 4 & 3 & 25 \\
Grid & 20261101 & 12 & 80\,000 & 7 & 1 & 2 & 4 & 3 & 4 & 4 & 25 \\
Grid & 20261101 & 25 & 6\,250 & 0 & 0 & 2 & 0 & 0 & 1 & 0 & 3 \\
Grid & 20261101 & 25 & 12\,500 & 6 & 3 & 7 & 4 & 3 & 4 & 3 & 30 \\
Grid & 20261101 & 25 & 25\,000 & 10 & 5 & 5 & 3 & 5 & 5 & 4 & 37 \\
Grid & 20261101 & 25 & 50\,000 & 11 & 7 & 7 & 8 & 5 & 7 & 8 & 53 \\
Grid & 20261101 & 25 & 100\,000 & 14 & 8 & 9 & 7 & 6 & 8 & 8 & 60 \\
Grid & 20261101 & 50 & 7\,500 & 11 & 4 & 5 & 6 & 6 & 6 & 4 & 42 \\
Grid & 20261101 & 50 & 15\,000 & 11 & 7 & 5 & 7 & 6 & 6 & 8 & 50 \\
Grid & 20261101 & 50 & 30\,000 & 13 & 8 & 8 & 7 & 6 & 7 & 7 & 56 \\
Grid & 20261101 & 50 & 60\,000 & 13 & 8 & 8 & 8 & 6 & 4 & 6 & 53 \\
Grid & 20261101 & 50 & 120\,000 & 13 & 6 & 7 & 8 & 4 & 7 & 7 & 52 \\
Grid & 20261101 & 100 & 8\,750 & 6 & 4 & 3 & 2 & 4 & 4 & 4 & 27 \\
Grid & 20261101 & 100 & 17\,500 & 15 & 5 & 8 & 6 & 7 & 5 & 9 & 55 \\
Grid & 20261101 & 100 & 35\,000 & 17 & 7 & 6 & 9 & 8 & 7 & 9 & 63 \\
Grid & 20261101 & 100 & 70\,000 & 16 & 8 & 8 & 9 & 8 & 8 & 6 & 63 \\
Grid & 20261101 & 100 & 140\,000 & 15 & 9 & 6 & 9 & 8 & 7 & 7 & 61 \\
Grid & 20261101 & 200 & 10\,000 & 8 & 5 & 4 & 2 & 1 & 4 & 4 & 28 \\
Grid & 20261101 & 200 & 20\,000 & 11 & 5 & 7 & 7 & 9 & 8 & 7 & 54 \\
Grid & 20261101 & 200 & 40\,000 & 14 & 7 & 7 & 7 & 8 & 8 & 8 & 59 \\
Grid & 20261101 & 200 & 80\,000 & 17 & 9 & 9 & 9 & 9 & 9 & 9 & 71 \\
Grid & 20261101 & 200 & 160\,000 & 19 & 9 & 10 & 9 & 9 & 9 & 10 & 75 \\
\addlinespace
Extension, 5$\times$ to 8$\times$ & 20261101 & 12 & 100\,000 & 6 & 3 & 2 & 2 & 3 & 2 & 1 & 19 \\
Extension, 5$\times$ to 8$\times$ & 20261101 & 12 & 120\,000 & 0 & 1 & 3 & 1 & 2 & 3 & 1 & 11 \\
Extension, 5$\times$ to 8$\times$ & 20261101 & 12 & 140\,000 & 4 & 2 & 2 & 3 & 2 & 2 & 2 & 17 \\
Extension, 5$\times$ to 8$\times$ & 20261101 & 12 & 160\,000 & 6 & 3 & 3 & 4 & 2 & 2 & 4 & 24 \\
Extension, 5$\times$ to 8$\times$ & 20261101 & 25 & 125\,000 & 15 & 7 & 8 & 9 & 4 & 9 & 9 & 61 \\
Extension, 5$\times$ to 8$\times$ & 20261101 & 25 & 150\,000 & 11 & 6 & 7 & 7 & 4 & 6 & 8 & 49 \\
Extension, 5$\times$ to 8$\times$ & 20261101 & 25 & 175\,000 & 13 & 6 & 8 & 8 & 6 & 8 & 8 & 57 \\
Extension, 5$\times$ to 8$\times$ & 20261101 & 25 & 200\,000 & 14 & 8 & 7 & 6 & 6 & 7 & 7 & 55 \\
Extension, 5$\times$ to 8$\times$ & 20261101 & 50 & 150\,000 & 14 & 8 & 7 & 8 & 6 & 8 & 6 & 57 \\
Extension, 5$\times$ to 8$\times$ & 20261101 & 50 & 180\,000 & 13 & 7 & 7 & 8 & 6 & 7 & 8 & 56 \\
Extension, 5$\times$ to 8$\times$ & 20261101 & 50 & 210\,000 & 12 & 6 & 7 & 8 & 5 & 6 & 5 & 49 \\
Extension, 5$\times$ to 8$\times$ & 20261101 & 50 & 240\,000 & 14 & 7 & 6 & 7 & 5 & 6 & 8 & 53 \\
Extension, 5$\times$ to 8$\times$ & 20261101 & 100 & 175\,000 & 17 & 9 & 9 & 9 & 8 & 9 & 9 & 70 \\
Extension, 5$\times$ to 8$\times$ & 20261101 & 100 & 210\,000 & 17 & 9 & 8 & 8 & 9 & 9 & 7 & 67 \\
Extension, 5$\times$ to 8$\times$ & 20261101 & 100 & 245\,000 & 17 & 7 & 7 & 8 & 8 & 8 & 8 & 63 \\
Extension, 5$\times$ to 8$\times$ & 20261101 & 100 & 280\,000 & 17 & 8 & 7 & 8 & 7 & 8 & 8 & 63 \\
Extension, 5$\times$ to 8$\times$ & 20261101 & 200 & 200\,000 & 18 & 9 & 10 & 9 & 8 & 9 & 9 & 72 \\
Extension, 5$\times$ to 8$\times$ & 20261101 & 200 & 240\,000 & 17 & 9 & 8 & 6 & 8 & 8 & 7 & 63 \\
Extension, 5$\times$ to 8$\times$ & 20261101 & 200 & 280\,000 & 16 & 9 & 9 & 8 & 8 & 8 & 8 & 66 \\
Extension, 5$\times$ to 8$\times$ & 20261101 & 200 & 320\,000 & 19 & 8 & 10 & 9 & 10 & 9 & 9 & 74 \\
\addlinespace
Run 2 & 20261102 & 12 & 5\,000 & 0 & 0 & 0 & 0 & 0 & 0 & 0 & 0 \\
Run 2 & 20261102 & 12 & 10\,000 & 1 & 0 & 1 & 1 & 1 & 0 & 1 & 5 \\
Run 2 & 20261102 & 12 & 20\,000 & 9 & 0 & 3 & 4 & 2 & 3 & 5 & 26 \\
Run 2 & 20261102 & 12 & 40\,000 & 7 & 5 & 2 & 3 & 1 & 4 & 4 & 26 \\
Run 2 & 20261102 & 12 & 80\,000 & 3 & 2 & 2 & 3 & 2 & 2 & 2 & 16 \\
Run 2 & 20261102 & 25 & 6\,250 & 0 & 0 & 0 & 0 & 0 & 0 & 0 & 0 \\
Run 2 & 20261102 & 25 & 12\,500 & 6 & 2 & 1 & 2 & 2 & 3 & 3 & 19 \\
Run 2 & 20261102 & 25 & 25\,000 & 4 & 2 & 2 & 2 & 5 & 2 & 3 & 20 \\
Run 2 & 20261102 & 25 & 50\,000 & 6 & 2 & 6 & 2 & 5 & 2 & 3 & 26 \\
Run 2 & 20261102 & 25 & 100\,000 & 7 & 3 & 5 & 3 & 7 & 4 & 4 & 33 \\
Run 2 & 20261102 & 50 & 7\,500 & 1 & 0 & 0 & 0 & 1 & 1 & 0 & 3 \\
Run 2 & 20261102 & 50 & 15\,000 & 9 & 5 & 7 & 6 & 6 & 7 & 7 & 47 \\
Run 2 & 20261102 & 50 & 30\,000 & 13 & 6 & 7 & 6 & 7 & 7 & 5 & 51 \\
Run 2 & 20261102 & 50 & 60\,000 & 16 & 7 & 7 & 8 & 8 & 8 & 7 & 61 \\
Run 2 & 20261102 & 50 & 120\,000 & 12 & 6 & 6 & 8 & 6 & 6 & 6 & 50 \\
Run 2 & 20261102 & 100 & 8\,750 & 12 & 4 & 8 & 5 & 6 & 4 & 6 & 45 \\
Run 2 & 20261102 & 100 & 17\,500 & 10 & 5 & 5 & 5 & 4 & 5 & 4 & 38 \\
Run 2 & 20261102 & 100 & 35\,000 & 17 & 9 & 8 & 9 & 8 & 9 & 8 & 68 \\
Run 2 & 20261102 & 100 & 70\,000 & 17 & 8 & 8 & 9 & 6 & 8 & 8 & 64 \\
Run 2 & 20261102 & 100 & 140\,000 & 18 & 7 & 8 & 9 & 8 & 7 & 8 & 65 \\
Run 2 & 20261102 & 200 & 10\,000 & 1 & 0 & 1 & 0 & 0 & 1 & 1 & 4 \\
Run 2 & 20261102 & 200 & 20\,000 & 17 & 8 & 9 & 9 & 6 & 8 & 9 & 66 \\
Run 2 & 20261102 & 200 & 40\,000 & 15 & 8 & 9 & 7 & 5 & 9 & 7 & 60 \\
Run 2 & 20261102 & 200 & 80\,000 & 18 & 9 & 9 & 10 & 8 & 9 & 10 & 73 \\
Run 2 & 20261102 & 200 & 160\,000 & 16 & 8 & 7 & 7 & 7 & 7 & 9 & 61 \\
\addlinespace
Run 3 & 20261103 & 12 & 5\,000 & 0 & 0 & 0 & 1 & 0 & 1 & 0 & 2 \\
Run 3 & 20261103 & 12 & 10\,000 & 2 & 0 & 2 & 0 & 1 & 1 & 0 & 6 \\
Run 3 & 20261103 & 12 & 20\,000 & 3 & 1 & 2 & 1 & 1 & 1 & 0 & 9 \\
Run 3 & 20261103 & 12 & 40\,000 & 4 & 0 & 2 & 2 & 1 & 2 & 1 & 12 \\
Run 3 & 20261103 & 12 & 80\,000 & 5 & 1 & 2 & 2 & 2 & 2 & 2 & 16 \\
Run 3 & 20261103 & 25 & 6\,250 & 1 & 0 & 2 & 0 & 1 & 1 & 1 & 6 \\
Run 3 & 20261103 & 25 & 12\,500 & 8 & 3 & 4 & 4 & 3 & 3 & 3 & 28 \\
Run 3 & 20261103 & 25 & 25\,000 & 11 & 3 & 6 & 4 & 6 & 3 & 4 & 37 \\
Run 3 & 20261103 & 25 & 50\,000 & 9 & 5 & 8 & 3 & 7 & 7 & 4 & 43 \\
Run 3 & 20261103 & 25 & 100\,000 & 13 & 4 & 6 & 4 & 4 & 5 & 7 & 43 \\
Run 3 & 20261103 & 50 & 7\,500 & 16 & 7 & 8 & 8 & 7 & 7 & 7 & 60 \\
Run 3 & 20261103 & 50 & 15\,000 & 13 & 6 & 5 & 9 & 5 & 6 & 5 & 49 \\
Run 3 & 20261103 & 50 & 30\,000 & 16 & 7 & 6 & 7 & 6 & 8 & 8 & 58 \\
Run 3 & 20261103 & 50 & 60\,000 & 13 & 6 & 5 & 6 & 5 & 7 & 7 & 49 \\
Run 3 & 20261103 & 50 & 120\,000 & 15 & 7 & 5 & 6 & 5 & 5 & 7 & 50 \\
Run 3 & 20261103 & 100 & 8\,750 & 12 & 5 & 6 & 7 & 5 & 6 & 5 & 46 \\
Run 3 & 20261103 & 100 & 17\,500 & 18 & 8 & 9 & 9 & 9 & 9 & 7 & 69 \\
Run 3 & 20261103 & 100 & 35\,000 & 19 & 9 & 10 & 8 & 9 & 10 & 9 & 74 \\
Run 3 & 20261103 & 100 & 70\,000 & 18 & 9 & 9 & 9 & 8 & 9 & 9 & 71 \\
Run 3 & 20261103 & 100 & 140\,000 & 18 & 9 & 10 & 9 & 9 & 9 & 10 & 74 \\
Run 3 & 20261103 & 200 & 10\,000 & 0 & 0 & 2 & 0 & 0 & 0 & 0 & 2 \\
Run 3 & 20261103 & 200 & 20\,000 & 18 & 8 & 9 & 10 & 7 & 8 & 7 & 67 \\
Run 3 & 20261103 & 200 & 40\,000 & 18 & 10 & 9 & 9 & 9 & 9 & 8 & 72 \\
Run 3 & 20261103 & 200 & 80\,000 & 13 & 6 & 6 & 8 & 7 & 7 & 7 & 54 \\
Run 3 & 20261103 & 200 & 160\,000 & 18 & 9 & 9 & 10 & 7 & 9 & 9 & 71 \\
\addlinespace
Replicate & 20261103 & 50 & 30\,000 & 18 & 7 & 6 & 9 & 6 & 9 & 8 & 63 \\
\addlinespace
S025 re-evaluation, run 1 & 20261101 & 25 & 25\,000 & 10 & 6 & 5 & 3 & 2 & 4 & 5 & 35 \\
S025 re-evaluation, run 1 & 20261101 & 25 & 50\,000 & 13 & 4 & 7 & 7 & 6 & 6 & 7 & 50 \\
S025 re-evaluation, run 1 & 20261101 & 25 & 100\,000 & 13 & 7 & 9 & 7 & 9 & 9 & 9 & 63 \\
\addlinespace
S025 re-evaluation, run 2 & 20261102 & 25 & 25\,000 & 5 & 2 & 3 & 2 & 6 & 5 & 4 & 27 \\
S025 re-evaluation, run 2 & 20261102 & 25 & 50\,000 & 8 & 2 & 6 & 4 & 6 & 4 & 6 & 36 \\
S025 re-evaluation, run 2 & 20261102 & 25 & 100\,000 & 8 & 3 & 5 & 3 & 6 & 4 & 4 & 33 \\
\addlinespace
Cool-down probe & 20261101 & 50 & 120\,000 & 14 & 8 & 7 & 7 & 8 & 7 & 7 & 58 \\
\midrule
\multicolumn{12}{l}{\textbf{$\pi\_{0.5}$}}\\
Grid & 20261101 & 12 & 1\,500 & 16 & 7 & 6 & 7 & 6 & 6 & 6 & 54 \\
Grid & 20261101 & 12 & 3\,000 & 10 & 5 & 5 & 5 & 5 & 5 & 6 & 41 \\
Grid & 20261101 & 12 & 6\,000 & 9 & 3 & 5 & 4 & 5 & 4 & 4 & 34 \\
Grid & 20261101 & 12 & 12\,000 & 8 & 4 & 2 & 4 & 3 & 4 & 5 & 30 \\
Grid & 20261101 & 25 & 2\,000 & 19 & 8 & 10 & 9 & 10 & 9 & 10 & 75 \\
Grid & 20261101 & 25 & 4\,000 & 18 & 9 & 9 & 9 & 9 & 10 & 9 & 73 \\
Grid & 20261101 & 25 & 8\,000 & 15 & 9 & 9 & 9 & 8 & 9 & 10 & 69 \\
Grid & 20261101 & 25 & 16\,000 & 12 & 7 & 7 & 8 & 7 & 5 & 5 & 51 \\
Grid & 20261101 & 50 & 1\,500 & 20 & 9 & 10 & 10 & 10 & 10 & 10 & 79 \\
Grid & 20261101 & 50 & 3\,000 & 18 & 9 & 10 & 10 & 10 & 9 & 9 & 75 \\
Grid & 20261101 & 50 & 6\,000 & 20 & 9 & 10 & 8 & 9 & 9 & 10 & 75 \\
Grid & 20261101 & 50 & 12\,000 & 18 & 10 & 8 & 8 & 9 & 9 & 10 & 72 \\
Grid & 20261101 & 50 & 24\,000 & 16 & 7 & 8 & 8 & 8 & 8 & 8 & 63 \\
Grid & 20261101 & 100 & 2\,000 & 20 & 10 & 10 & 9 & 10 & 10 & 10 & 79 \\
Grid & 20261101 & 100 & 4\,000 & 18 & 10 & 9 & 9 & 10 & 9 & 10 & 75 \\
Grid & 20261101 & 100 & 8\,000 & 18 & 9 & 10 & 10 & 10 & 7 & 9 & 73 \\
Grid & 20261101 & 100 & 16\,000 & 19 & 9 & 10 & 10 & 10 & 8 & 10 & 76 \\
Grid & 20261101 & 100 & 32\,000 & 17 & 10 & 9 & 9 & 9 & 9 & 10 & 73 \\
Grid & 20261101 & 200 & 3\,000 & 20 & 9 & 10 & 10 & 10 & 10 & 10 & 79 \\
Grid & 20261101 & 200 & 6\,000 & 20 & 9 & 10 & 10 & 10 & 10 & 10 & 79 \\
Grid & 20261101 & 200 & 12\,000 & 20 & 9 & 10 & 10 & 10 & 10 & 10 & 79 \\
Grid & 20261101 & 200 & 24\,000 & 20 & 10 & 10 & 10 & 10 & 10 & 10 & 80 \\
Grid & 20261101 & 200 & 48\,000 & 20 & 10 & 10 & 10 & 9 & 10 & 10 & 79 \\
\addlinespace
Replicate & 20261102 & 50 & 6\,000 & 20 & 10 & 9 & 9 & 10 & 9 & 9 & 76 \\
\addlinespace
Replicate & 20261103 & 50 & 6\,000 & 18 & 9 & 8 & 9 & 9 & 9 & 9 & 71 \\
\addlinespace
Cosine check & 20261101 & 50 & 6\,000 & 20 & 9 & 10 & 9 & 10 & 10 & 10 & 78 \\
\addlinespace
Constant-rate checkpoint & 20261101 & 50 & 1\,200 & 19 & 10 & 9 & 9 & 10 & 10 & 10 & 77 \\
Constant-rate checkpoint & 20261101 & 50 & 2\,400 & 19 & 9 & 9 & 9 & 10 & 8 & 9 & 73 \\
Constant-rate checkpoint & 20261101 & 50 & 4\,800 & 17 & 9 & 8 & 9 & 8 & 8 & 10 & 69 \\
Constant-rate checkpoint & 20261101 & 50 & 6\,000 & 19 & 9 & 10 & 9 & 8 & 9 & 9 & 73 \\
Constant-rate checkpoint & 20261101 & 50 & 9\,600 & 14 & 8 & 9 & 7 & 9 & 8 & 8 & 63 \\
Constant-rate checkpoint & 20261101 & 50 & 12\,000 & 17 & 6 & 8 & 7 & 8 & 7 & 7 & 60 \\
Constant-rate checkpoint & 20261101 & 50 & 19\,200 & 17 & 8 & 10 & 7 & 9 & 7 & 8 & 66 \\
\midrule
\multicolumn{12}{l}{\textbf{SmolVLA}}\\
Grid & 20261101 & 12 & 1\,250 & 2 & 1 & 1 & 2 & 3 & 1 & 0 & 10 \\
Grid & 20261101 & 12 & 2\,500 & 1 & 1 & 2 & 2 & 2 & 2 & 1 & 11 \\
Grid & 20261101 & 12 & 5\,000 & 4 & 1 & 2 & 2 & 2 & 2 & 2 & 15 \\
Grid & 20261101 & 12 & 10\,000 & 2 & 1 & 2 & 1 & 2 & 1 & 1 & 10 \\
Grid & 20261101 & 12 & 20\,000 & 2 & 1 & 3 & 1 & 2 & 1 & 1 & 11 \\
Grid & 20261101 & 25 & 1\,250 & 5 & 0 & 3 & 3 & 2 & 4 & 2 & 19 \\
Grid & 20261101 & 25 & 2\,500 & 10 & 4 & 5 & 7 & 4 & 4 & 6 & 40 \\
Grid & 20261101 & 25 & 5\,000 & 10 & 4 & 6 & 6 & 4 & 5 & 6 & 41 \\
Grid & 20261101 & 25 & 10\,000 & 13 & 5 & 7 & 6 & 4 & 6 & 6 & 47 \\
Grid & 20261101 & 25 & 20\,000 & 13 & 5 & 6 & 5 & 5 & 5 & 7 & 46 \\
Grid & 20261101 & 50 & 1\,500 & 0 & 0 & 1 & 0 & 2 & 2 & 1 & 6 \\
Grid & 20261101 & 50 & 3\,000 & 5 & 3 & 4 & 2 & 2 & 4 & 4 & 24 \\
Grid & 20261101 & 50 & 6\,000 & 10 & 5 & 5 & 6 & 6 & 5 & 5 & 42 \\
Grid & 20261101 & 50 & 12\,000 & 12 & 6 & 4 & 7 & 8 & 6 & 5 & 48 \\
Grid & 20261101 & 50 & 24\,000 & 14 & 7 & 6 & 7 & 7 & 7 & 7 & 55 \\
Grid & 20261101 & 100 & 2\,000 & 6 & 1 & 1 & 4 & 3 & 7 & 2 & 24 \\
Grid & 20261101 & 100 & 4\,000 & 17 & 6 & 6 & 4 & 7 & 8 & 6 & 54 \\
Grid & 20261101 & 100 & 8\,000 & 16 & 7 & 5 & 5 & 8 & 9 & 8 & 58 \\
Grid & 20261101 & 100 & 16\,000 & 15 & 7 & 8 & 7 & 7 & 8 & 8 & 60 \\
Grid & 20261101 & 100 & 32\,000 & 14 & 8 & 8 & 7 & 6 & 8 & 8 & 59 \\
Grid & 20261101 & 200 & 3\,000 & 12 & 7 & 7 & 6 & 6 & 7 & 7 & 52 \\
Grid & 20261101 & 200 & 6\,000 & 12 & 9 & 6 & 7 & 5 & 7 & 6 & 52 \\
Grid & 20261101 & 200 & 12\,000 & 17 & 9 & 8 & 9 & 6 & 9 & 7 & 65 \\
Grid & 20261101 & 200 & 24\,000 & 17 & 9 & 4 & 8 & 8 & 9 & 8 & 63 \\
Grid & 20261101 & 200 & 48\,000 & 15 & 8 & 8 & 6 & 7 & 8 & 9 & 61 \\
\addlinespace
Replicate & 20261102 & 50 & 6\,000 & 9 & 5 & 5 & 5 & 5 & 5 & 5 & 39 \\
\addlinespace
Replicate & 20261103 & 50 & 6\,000 & 14 & 7 & 8 & 5 & 7 & 6 & 6 & 53 \\
\addlinespace
Cosine check & 20261101 & 50 & 3\,000 & 6 & 3 & 1 & 4 & 3 & 3 & 4 & 24 \\
Cosine check & 20261101 & 50 & 6\,000 & 9 & 5 & 6 & 5 & 5 & 5 & 4 & 39 \\
\addlinespace
Constant-rate checkpoint & 20261101 & 50 & 1\,200 & 3 & 0 & 1 & 0 & 0 & 0 & 1 & 5 \\
Constant-rate checkpoint & 20261101 & 50 & 2\,400 & 0 & 0 & 2 & 1 & 0 & 1 & 0 & 4 \\
Constant-rate checkpoint & 20261101 & 50 & 4\,800 & 10 & 3 & 6 & 6 & 7 & 5 & 5 & 42 \\
Constant-rate checkpoint & 20261101 & 50 & 6\,000 & 10 & 6 & 6 & 5 & 6 & 5 & 6 & 44 \\
Constant-rate checkpoint & 20261101 & 50 & 9\,600 & 4 & 3 & 0 & 3 & 2 & 2 & 2 & 16 \\
Constant-rate checkpoint & 20261101 & 50 & 12\,000 & 9 & 5 & 4 & 5 & 7 & 5 & 4 & 39 \\
Constant-rate checkpoint & 20261101 & 50 & 19\,200 & 12 & 8 & 7 & 7 & 4 & 6 & 6 & 50 \\
\bottomrule
\end{longtable}
\noindent{\footnotesize Rows as in Table \ref{tab:appA}.}
\clearpage
\begin{longtable}{llrrrlrrrrrrr}
\caption{Offline scores: mean absolute action error in degrees on the 25 hold-out demonstrations and on the 12-demonstration training probe, over each policy's own action horizon and over the first 8 and 24 steps; and the hold-out value of each policy's training loss.}\label{tab:appC}\\
\toprule
Set & Seed & Demos & Steps & Weights & Hold-out own & Hold-out 8 & Hold-out 24 & Probe own & Probe 8 & Probe 24 & Hold-out loss \\
\midrule
\endfirsthead
\multicolumn{12}{l}{\emph{Table \ref{tab:appC} continued}}\\
\toprule
Set & Seed & Demos & Steps & Weights & Hold-out own & Hold-out 8 & Hold-out 24 & Probe own & Probe 8 & Probe 24 & Hold-out loss \\
\midrule
\endhead
\bottomrule
\endfoot
\multicolumn{12}{l}{\textbf{ACT}}\\
Grid & 20261101 & 12 & 5\,000 & raw & 11.110 & 7.502 & 8.712 & 3.181 & 3.202 & 3.187 & 0.4317 \\
Grid & 20261101 & 12 & 10\,000 & raw & 10.891 & 7.277 & 8.537 & 2.489 & 2.421 & 2.439 & 0.4201 \\
Grid & 20261101 & 12 & 20\,000 & raw & 10.615 & 7.134 & 8.315 & 2.021 & 1.987 & 2.000 & 0.4070 \\
Grid & 20261101 & 12 & 40\,000 & raw & 10.463 & 7.074 & 8.171 & 1.364 & 1.394 & 1.397 & 0.4016 \\
Grid & 20261101 & 12 & 80\,000 & raw & 10.358 & 7.293 & 8.198 & 0.790 & 0.815 & 0.807 & 0.3976 \\
Grid & 20261101 & 25 & 6\,250 & raw & 10.196 & 6.976 & 8.041 & 3.352 & 3.533 & 3.561 & 0.3879 \\
Grid & 20261101 & 25 & 12\,500 & raw & 9.859 & 6.009 & 7.278 & 2.643 & 2.447 & 2.555 & 0.3810 \\
Grid & 20261101 & 25 & 25\,000 & raw & 9.435 & 5.668 & 6.851 & 1.941 & 1.900 & 1.904 & 0.3670 \\
Grid & 20261101 & 25 & 50\,000 & raw & 9.155 & 5.568 & 6.712 & 1.421 & 1.282 & 1.314 & 0.3572 \\
Grid & 20261101 & 25 & 100\,000 & raw & 9.100 & 5.580 & 6.631 & 0.889 & 0.870 & 0.879 & 0.3557 \\
Grid & 20261101 & 50 & 7\,500 & raw & 9.056 & 5.259 & 6.113 & 3.378 & 3.187 & 3.185 & 0.3449 \\
Grid & 20261101 & 50 & 15\,000 & raw & 8.507 & 4.691 & 5.647 & 2.637 & 2.563 & 2.568 & 0.3276 \\
Grid & 20261101 & 50 & 30\,000 & raw & 8.579 & 4.400 & 5.510 & 2.174 & 1.993 & 2.016 & 0.3271 \\
Grid & 20261101 & 50 & 60\,000 & raw & 8.204 & 4.276 & 5.383 & 1.427 & 1.500 & 1.523 & 0.3165 \\
Grid & 20261101 & 50 & 120\,000 & raw & 8.296 & 4.245 & 5.418 & 0.956 & 0.898 & 0.930 & 0.3187 \\
Grid & 20261101 & 100 & 8\,750 & raw & 8.012 & 4.330 & 5.329 & 3.927 & 3.401 & 3.655 & 0.3064 \\
Grid & 20261101 & 100 & 17\,500 & raw & 7.993 & 3.765 & 4.899 & 2.980 & 2.502 & 2.735 & 0.3018 \\
Grid & 20261101 & 100 & 35\,000 & raw & 7.734 & 3.750 & 4.840 & 2.263 & 2.081 & 2.166 & 0.2969 \\
Grid & 20261101 & 100 & 70\,000 & raw & 7.633 & 3.632 & 4.770 & 1.476 & 1.374 & 1.413 & 0.2919 \\
Grid & 20261101 & 100 & 140\,000 & raw & 7.712 & 3.863 & 4.940 & 1.059 & 0.933 & 0.960 & 0.2952 \\
Grid & 20261101 & 200 & 10\,000 & raw & 7.341 & 3.676 & 4.534 & 4.064 & 3.195 & 3.573 & 0.2777 \\
Grid & 20261101 & 200 & 20\,000 & raw & 7.465 & 3.504 & 4.451 & 3.200 & 2.761 & 2.951 & 0.2820 \\
Grid & 20261101 & 200 & 40\,000 & raw & 7.109 & 3.311 & 4.277 & 2.372 & 2.102 & 2.242 & 0.2703 \\
Grid & 20261101 & 200 & 80\,000 & raw & 7.121 & 3.129 & 4.246 & 1.760 & 1.430 & 1.529 & 0.2707 \\
Grid & 20261101 & 200 & 160\,000 & raw & 7.084 & 3.294 & 4.329 & 1.225 & 1.126 & 1.156 & 0.2689 \\
\addlinespace
Extension, 5$\times$ to 8$\times$ & 20261101 & 12 & 100\,000 & raw & 10.323 & 7.381 & 8.223 & 0.677 & 0.665 & 0.684 & 0.3955 \\
Extension, 5$\times$ to 8$\times$ & 20261101 & 12 & 120\,000 & raw & 10.254 & 7.368 & 8.186 & 0.623 & 0.639 & 0.645 & 0.3937 \\
Extension, 5$\times$ to 8$\times$ & 20261101 & 12 & 140\,000 & raw & 10.365 & 7.456 & 8.257 & 0.599 & 0.609 & 0.624 & 0.3970 \\
Extension, 5$\times$ to 8$\times$ & 20261101 & 12 & 160\,000 & raw & 10.276 & 7.488 & 8.252 & 0.511 & 0.515 & 0.524 & 0.3945 \\
Extension, 5$\times$ to 8$\times$ & 20261101 & 25 & 125\,000 & raw & 9.102 & 5.567 & 6.546 & 0.762 & 0.777 & 0.776 & 0.3555 \\
Extension, 5$\times$ to 8$\times$ & 20261101 & 25 & 150\,000 & raw & 9.158 & 5.629 & 6.633 & 0.727 & 0.696 & 0.712 & 0.3569 \\
Extension, 5$\times$ to 8$\times$ & 20261101 & 25 & 175\,000 & raw & 9.113 & 5.651 & 6.621 & 0.667 & 0.669 & 0.671 & 0.3548 \\
Extension, 5$\times$ to 8$\times$ & 20261101 & 25 & 200\,000 & raw & 9.145 & 5.636 & 6.598 & 0.644 & 0.604 & 0.618 & 0.3561 \\
Extension, 5$\times$ to 8$\times$ & 20261101 & 50 & 150\,000 & raw & 8.317 & 4.325 & 5.469 & 0.959 & 0.972 & 0.990 & 0.3186 \\
Extension, 5$\times$ to 8$\times$ & 20261101 & 50 & 180\,000 & raw & 8.289 & 4.345 & 5.501 & 0.788 & 0.794 & 0.811 & 0.3180 \\
Extension, 5$\times$ to 8$\times$ & 20261101 & 50 & 210\,000 & raw & 8.329 & 4.417 & 5.577 & 0.721 & 0.754 & 0.761 & 0.3188 \\
Extension, 5$\times$ to 8$\times$ & 20261101 & 50 & 240\,000 & raw & 8.375 & 4.478 & 5.621 & 0.695 & 0.713 & 0.728 & 0.3205 \\
Extension, 5$\times$ to 8$\times$ & 20261101 & 100 & 175\,000 & raw & 7.780 & 4.038 & 5.114 & 0.957 & 0.934 & 0.950 & 0.2970 \\
Extension, 5$\times$ to 8$\times$ & 20261101 & 100 & 210\,000 & raw & 7.790 & 4.093 & 5.170 & 0.945 & 0.864 & 0.904 & 0.2981 \\
Extension, 5$\times$ to 8$\times$ & 20261101 & 100 & 245\,000 & raw & 7.906 & 4.134 & 5.198 & 0.818 & 0.779 & 0.782 & 0.3015 \\
Extension, 5$\times$ to 8$\times$ & 20261101 & 100 & 280\,000 & raw & 7.860 & 4.185 & 5.201 & 0.740 & 0.690 & 0.706 & 0.3008 \\
Extension, 5$\times$ to 8$\times$ & 20261101 & 200 & 200\,000 & raw & 7.008 & 3.265 & 4.295 & 1.024 & 0.975 & 0.994 & 0.2669 \\
Extension, 5$\times$ to 8$\times$ & 20261101 & 200 & 240\,000 & raw & 7.125 & 3.328 & 4.368 & 1.028 & 0.908 & 0.959 & 0.2704 \\
Extension, 5$\times$ to 8$\times$ & 20261101 & 200 & 280\,000 & raw & 7.057 & 3.338 & 4.370 & 0.967 & 0.892 & 0.933 & 0.2679 \\
Extension, 5$\times$ to 8$\times$ & 20261101 & 200 & 320\,000 & raw & 7.061 & 3.363 & 4.370 & 0.888 & 0.872 & 0.883 & 0.2684 \\
\addlinespace
Run 2 & 20261102 & 12 & 5\,000 & raw & 11.431 & 9.375 & 9.671 & 3.188 & 3.285 & 3.168 & 0.4426 \\
Run 2 & 20261102 & 12 & 10\,000 & raw & 11.201 & 8.877 & 9.240 & 2.578 & 2.540 & 2.493 & 0.4314 \\
Run 2 & 20261102 & 12 & 20\,000 & raw & 10.738 & 8.072 & 8.563 & 1.921 & 1.807 & 1.817 & 0.4157 \\
Run 2 & 20261102 & 12 & 40\,000 & raw & 10.429 & 7.719 & 8.269 & 1.368 & 1.439 & 1.390 & 0.4020 \\
Run 2 & 20261102 & 12 & 80\,000 & raw & 10.362 & 7.406 & 8.067 & 0.851 & 0.843 & 0.861 & 0.3982 \\
Run 2 & 20261102 & 25 & 6\,250 & raw & 10.036 & 8.059 & 8.427 & 3.158 & 3.199 & 3.093 & 0.3861 \\
Run 2 & 20261102 & 25 & 12\,500 & raw & 9.678 & 7.595 & 8.022 & 2.579 & 2.567 & 2.541 & 0.3747 \\
Run 2 & 20261102 & 25 & 25\,000 & raw & 9.482 & 7.260 & 7.781 & 2.087 & 2.134 & 2.116 & 0.3672 \\
Run 2 & 20261102 & 25 & 50\,000 & raw & 9.111 & 6.804 & 7.347 & 1.362 & 1.320 & 1.339 & 0.3543 \\
Run 2 & 20261102 & 25 & 100\,000 & raw & 9.020 & 6.580 & 7.197 & 0.926 & 0.890 & 0.896 & 0.3507 \\
Run 2 & 20261102 & 50 & 7\,500 & raw & 8.772 & 5.093 & 5.939 & 3.251 & 2.978 & 3.020 & 0.3347 \\
Run 2 & 20261102 & 50 & 15\,000 & raw & 8.599 & 4.806 & 5.718 & 2.831 & 2.751 & 2.730 & 0.3300 \\
Run 2 & 20261102 & 50 & 30\,000 & raw & 8.509 & 4.831 & 5.762 & 1.958 & 1.892 & 1.892 & 0.3248 \\
Run 2 & 20261102 & 50 & 60\,000 & raw & 8.325 & 4.692 & 5.629 & 1.433 & 1.295 & 1.307 & 0.3189 \\
Run 2 & 20261102 & 50 & 120\,000 & raw & 8.382 & 4.917 & 5.833 & 0.956 & 0.890 & 0.901 & 0.3211 \\
Run 2 & 20261102 & 100 & 8\,750 & raw & 8.235 & 4.427 & 5.314 & 4.223 & 3.725 & 3.930 & 0.3076 \\
Run 2 & 20261102 & 100 & 17\,500 & raw & 7.640 & 3.738 & 4.721 & 3.054 & 2.647 & 2.792 & 0.2933 \\
Run 2 & 20261102 & 100 & 35\,000 & raw & 7.392 & 3.393 & 4.443 & 2.299 & 2.029 & 2.106 & 0.2838 \\
Run 2 & 20261102 & 100 & 70\,000 & raw & 7.245 & 3.508 & 4.594 & 1.582 & 1.377 & 1.493 & 0.2800 \\
Run 2 & 20261102 & 100 & 140\,000 & raw & 7.356 & 3.560 & 4.600 & 1.029 & 0.967 & 0.986 & 0.2828 \\
Run 2 & 20261102 & 200 & 10\,000 & raw & 7.611 & 3.888 & 4.857 & 4.397 & 3.467 & 3.846 & 0.2813 \\
Run 2 & 20261102 & 200 & 20\,000 & raw & 7.238 & 3.238 & 4.230 & 3.218 & 2.633 & 2.912 & 0.2751 \\
Run 2 & 20261102 & 200 & 40\,000 & raw & 7.212 & 3.344 & 4.368 & 2.491 & 2.141 & 2.309 & 0.2750 \\
Run 2 & 20261102 & 200 & 80\,000 & raw & 7.161 & 3.164 & 4.265 & 1.790 & 1.502 & 1.613 & 0.2730 \\
Run 2 & 20261102 & 200 & 160\,000 & raw & 7.080 & 3.202 & 4.290 & 1.352 & 1.117 & 1.232 & 0.2724 \\
\addlinespace
Run 3 & 20261103 & 12 & 5\,000 & raw & 11.465 & 9.263 & 9.663 & 3.260 & 3.206 & 3.125 & 0.4388 \\
Run 3 & 20261103 & 12 & 10\,000 & raw & 11.207 & 9.090 & 9.504 & 2.529 & 2.536 & 2.512 & 0.4293 \\
Run 3 & 20261103 & 12 & 20\,000 & raw & 10.895 & 8.842 & 9.223 & 2.038 & 2.022 & 2.032 & 0.4175 \\
Run 3 & 20261103 & 12 & 40\,000 & raw & 10.685 & 8.633 & 8.992 & 1.302 & 1.343 & 1.324 & 0.4084 \\
Run 3 & 20261103 & 12 & 80\,000 & raw & 10.667 & 8.531 & 8.922 & 0.798 & 0.798 & 0.778 & 0.4061 \\
Run 3 & 20261103 & 25 & 6\,250 & raw & 10.590 & 8.792 & 9.150 & 3.179 & 3.359 & 3.249 & 0.4012 \\
Run 3 & 20261103 & 25 & 12\,500 & raw & 10.287 & 8.326 & 8.711 & 2.605 & 2.591 & 2.569 & 0.3906 \\
Run 3 & 20261103 & 25 & 25\,000 & raw & 9.793 & 7.735 & 8.181 & 1.932 & 1.951 & 1.928 & 0.3755 \\
Run 3 & 20261103 & 25 & 50\,000 & raw & 9.526 & 7.347 & 7.862 & 1.409 & 1.397 & 1.419 & 0.3659 \\
Run 3 & 20261103 & 25 & 100\,000 & raw & 9.573 & 7.301 & 7.866 & 0.899 & 0.867 & 0.891 & 0.3668 \\
Run 3 & 20261103 & 50 & 7\,500 & raw & 9.056 & 5.930 & 6.610 & 3.700 & 3.298 & 3.351 & 0.3450 \\
Run 3 & 20261103 & 50 & 15\,000 & raw & 8.927 & 5.477 & 6.250 & 2.828 & 2.674 & 2.734 & 0.3388 \\
Run 3 & 20261103 & 50 & 30\,000 & raw & 8.632 & 5.021 & 5.997 & 2.144 & 1.910 & 1.976 & 0.3288 \\
Run 3 & 20261103 & 50 & 60\,000 & raw & 8.643 & 4.988 & 5.972 & 1.482 & 1.361 & 1.413 & 0.3269 \\
Run 3 & 20261103 & 50 & 120\,000 & raw & 8.561 & 4.999 & 5.975 & 1.072 & 0.933 & 0.983 & 0.3235 \\
Run 3 & 20261103 & 100 & 8\,750 & raw & 8.040 & 4.043 & 4.997 & 3.585 & 2.876 & 3.076 & 0.3075 \\
Run 3 & 20261103 & 100 & 17\,500 & raw & 7.947 & 3.880 & 4.922 & 2.869 & 2.445 & 2.642 & 0.3014 \\
Run 3 & 20261103 & 100 & 35\,000 & raw & 7.620 & 3.744 & 4.835 & 2.154 & 1.933 & 2.043 & 0.2926 \\
Run 3 & 20261103 & 100 & 70\,000 & raw & 7.604 & 3.756 & 4.830 & 1.631 & 1.418 & 1.456 & 0.2921 \\
Run 3 & 20261103 & 100 & 140\,000 & raw & 7.399 & 3.774 & 4.826 & 1.082 & 1.028 & 1.050 & 0.2861 \\
Run 3 & 20261103 & 200 & 10\,000 & raw & 7.453 & 3.575 & 4.463 & 4.005 & 3.002 & 3.365 & 0.2795 \\
Run 3 & 20261103 & 200 & 20\,000 & raw & 7.202 & 3.375 & 4.327 & 3.014 & 2.597 & 2.829 & 0.2723 \\
Run 3 & 20261103 & 200 & 40\,000 & raw & 7.137 & 3.369 & 4.379 & 2.573 & 2.220 & 2.356 & 0.2723 \\
Run 3 & 20261103 & 200 & 80\,000 & raw & 6.985 & 3.227 & 4.231 & 1.771 & 1.544 & 1.613 & 0.2682 \\
Run 3 & 20261103 & 200 & 160\,000 & raw & 7.133 & 3.420 & 4.483 & 1.242 & 1.085 & 1.163 & 0.2716 \\
\addlinespace
Replicate & 20261103 & 50 & 30\,000 & raw & 8.603 & 5.027 & 6.001 & 2.189 & 2.003 & 2.064 & 0.3275 \\
\addlinespace
S025 re-evaluation, run 1 & 20261101 & 25 & 25\,000 & raw & 9.435 & 5.668 & 6.851 & 1.941 & 1.900 & 1.904 & 0.3670 \\
S025 re-evaluation, run 1 & 20261101 & 25 & 50\,000 & raw & 9.155 & 5.568 & 6.712 & 1.421 & 1.282 & 1.314 & 0.3572 \\
S025 re-evaluation, run 1 & 20261101 & 25 & 100\,000 & raw & 9.100 & 5.580 & 6.631 & 0.889 & 0.870 & 0.879 & 0.3557 \\
\addlinespace
S025 re-evaluation, run 2 & 20261102 & 25 & 25\,000 & raw & 9.482 & 7.260 & 7.781 & 2.087 & 2.134 & 2.116 & 0.3672 \\
S025 re-evaluation, run 2 & 20261102 & 25 & 50\,000 & raw & 9.111 & 6.804 & 7.347 & 1.362 & 1.320 & 1.339 & 0.3543 \\
S025 re-evaluation, run 2 & 20261102 & 25 & 100\,000 & raw & 9.020 & 6.580 & 7.197 & 0.926 & 0.890 & 0.896 & 0.3507 \\
\addlinespace
Cool-down probe & 20261101 & 50 & 120\,000 & raw & 8.316 & 4.282 & 5.431 & 0.840 & 0.874 & 0.879 & 0.3190 \\
\midrule
\multicolumn{12}{l}{\textbf{$\pi\_{0.5}$}}\\
Grid & 20261101 & 12 & 1\,500 & ema & 5.653 & 2.848 & 4.166 & 1.287 & 1.009 & 1.145 & 0.1192 \\
Grid & 20261101 & 12 & 3\,000 & ema & 5.772 & 2.929 & 4.277 & 0.839 & 0.728 & 0.777 & 0.1732 \\
Grid & 20261101 & 12 & 6\,000 & ema & 5.920 & 3.075 & 4.447 & 0.601 & 0.551 & 0.573 & 0.2296 \\
Grid & 20261101 & 12 & 12\,000 & ema & 6.015 & 3.214 & 4.571 & 0.483 & 0.455 & 0.467 & 0.2929 \\
Grid & 20261101 & 25 & 2\,000 & ema & 5.309 & 2.625 & 3.902 & 1.377 & 1.085 & 1.220 & 0.1034 \\
Grid & 20261101 & 25 & 4\,000 & ema & 5.356 & 2.682 & 3.982 & 0.947 & 0.816 & 0.871 & 0.1457 \\
Grid & 20261101 & 25 & 8\,000 & ema & 5.432 & 2.742 & 4.059 & 0.676 & 0.605 & 0.638 & 0.1975 \\
Grid & 20261101 & 25 & 16\,000 & ema & 5.559 & 2.880 & 4.200 & 0.539 & 0.502 & 0.517 & 0.2602 \\
Grid & 20261101 & 50 & 1\,500 & ema & 4.998 & 2.379 & 3.625 & 2.108 & 1.495 & 1.821 & 0.0681 \\
Grid & 20261101 & 50 & 3\,000 & ema & 4.933 & 2.365 & 3.602 & 1.401 & 1.121 & 1.237 & 0.0936 \\
Grid & 20261101 & 50 & 6\,000 & ema & 4.912 & 2.331 & 3.580 & 0.998 & 0.841 & 0.915 & 0.1252 \\
Grid & 20261101 & 50 & 12\,000 & ema & 4.964 & 2.379 & 3.644 & 0.745 & 0.667 & 0.703 & 0.1659 \\
Grid & 20261101 & 50 & 24\,000 & ema & 5.021 & 2.420 & 3.697 & 0.555 & 0.510 & 0.534 & 0.2161 \\
Grid & 20261101 & 100 & 2\,000 & ema & 4.723 & 2.250 & 3.447 & 2.232 & 1.540 & 1.909 & 0.0607 \\
Grid & 20261101 & 100 & 4\,000 & ema & 4.608 & 2.196 & 3.392 & 1.483 & 1.155 & 1.315 & 0.0846 \\
Grid & 20261101 & 100 & 8\,000 & ema & 4.599 & 2.190 & 3.390 & 1.089 & 0.895 & 0.990 & 0.1120 \\
Grid & 20261101 & 100 & 16\,000 & ema & 4.589 & 2.178 & 3.383 & 0.799 & 0.690 & 0.735 & 0.1498 \\
Grid & 20261101 & 100 & 32\,000 & ema & 4.650 & 2.209 & 3.440 & 0.604 & 0.548 & 0.572 & 0.1952 \\
Grid & 20261101 & 200 & 3\,000 & ema & 4.563 & 2.217 & 3.364 & 2.286 & 1.573 & 1.968 & 0.0577 \\
Grid & 20261101 & 200 & 6\,000 & ema & 4.513 & 2.173 & 3.317 & 1.557 & 1.188 & 1.363 & 0.0810 \\
Grid & 20261101 & 200 & 12\,000 & ema & 4.462 & 2.153 & 3.290 & 1.126 & 0.935 & 1.016 & 0.1064 \\
Grid & 20261101 & 200 & 24\,000 & ema & 4.516 & 2.194 & 3.342 & 0.873 & 0.759 & 0.816 & 0.1409 \\
Grid & 20261101 & 200 & 48\,000 & ema & 4.530 & 2.181 & 3.342 & 0.641 & 0.572 & 0.605 & 0.1818 \\
\addlinespace
Replicate & 20261102 & 50 & 6\,000 & ema & 4.900 & 2.299 & 3.561 & 0.987 & 0.848 & 0.906 & 0.1270 \\
\addlinespace
Replicate & 20261103 & 50 & 6\,000 & ema & 4.929 & 2.347 & 3.596 & 0.990 & 0.851 & 0.911 & 0.1278 \\
\addlinespace
Cosine check & 20261101 & 50 & 6\,000 & ema & 4.771 & 2.197 & 3.448 & 0.808 & 0.683 & 0.732 & 0.1415 \\
\addlinespace
Constant-rate checkpoint & 20261101 & 50 & 1\,200 & ema & 5.277 & 2.596 & 3.863 & 2.863 & 1.902 & 2.412 & 0.0560 \\
Constant-rate checkpoint & 20261101 & 50 & 2\,400 & ema & 5.064 & 2.481 & 3.696 & 2.053 & 1.519 & 1.772 & 0.0676 \\
Constant-rate checkpoint & 20261101 & 50 & 4\,800 & ema & 5.040 & 2.505 & 3.714 & 1.582 & 1.289 & 1.425 & 0.0846 \\
Constant-rate checkpoint & 20261101 & 50 & 6\,000 & ema & 5.050 & 2.512 & 3.740 & 1.442 & 1.181 & 1.306 & 0.0901 \\
Constant-rate checkpoint & 20261101 & 50 & 9\,600 & ema & 5.076 & 2.495 & 3.746 & 1.267 & 1.080 & 1.163 & 0.1052 \\
Constant-rate checkpoint & 20261101 & 50 & 12\,000 & ema & 5.047 & 2.510 & 3.739 & 1.162 & 0.996 & 1.075 & 0.1117 \\
Constant-rate checkpoint & 20261101 & 50 & 19\,200 & ema & 5.128 & 2.579 & 3.815 & 1.035 & 0.940 & 0.990 & 0.1309 \\
\midrule
\multicolumn{12}{l}{\textbf{SmolVLA}}\\
Grid & 20261101 & 12 & 1\,250 & raw & 6.692 & 3.491 & 4.985 & 2.105 & 1.823 & 1.938 & 0.4456 \\
Grid & 20261101 & 12 & 2\,500 & raw & 6.814 & 3.624 & 5.142 & 1.392 & 1.308 & 1.332 & 0.6650 \\
Grid & 20261101 & 12 & 5\,000 & raw & 6.716 & 3.548 & 5.075 & 0.730 & 0.715 & 0.710 & 0.9074 \\
Grid & 20261101 & 12 & 10\,000 & raw & 6.709 & 3.660 & 5.143 & 0.437 & 0.429 & 0.422 & 1.1188 \\
Grid & 20261101 & 12 & 20\,000 & raw & 6.779 & 3.827 & 5.263 & 0.297 & 0.295 & 0.291 & 1.2835 \\
Grid & 20261101 & 25 & 1\,250 & raw & 6.360 & 3.282 & 4.746 & 2.441 & 2.016 & 2.240 & 0.3425 \\
Grid & 20261101 & 25 & 2\,500 & raw & 6.487 & 3.403 & 4.916 & 1.651 & 1.480 & 1.555 & 0.5183 \\
Grid & 20261101 & 25 & 5\,000 & raw & 6.373 & 3.339 & 4.832 & 0.936 & 0.881 & 0.895 & 0.7177 \\
Grid & 20261101 & 25 & 10\,000 & raw & 6.324 & 3.322 & 4.807 & 0.561 & 0.533 & 0.535 & 0.8973 \\
Grid & 20261101 & 25 & 20\,000 & raw & 6.295 & 3.362 & 4.812 & 0.359 & 0.351 & 0.347 & 1.0652 \\
Grid & 20261101 & 50 & 1\,500 & raw & 5.776 & 3.039 & 4.353 & 2.779 & 2.221 & 2.531 & 0.2526 \\
Grid & 20261101 & 50 & 3\,000 & raw & 5.633 & 2.782 & 4.165 & 1.773 & 1.551 & 1.666 & 0.3534 \\
Grid & 20261101 & 50 & 6\,000 & raw & 5.565 & 2.649 & 4.058 & 1.039 & 0.937 & 0.980 & 0.4860 \\
Grid & 20261101 & 50 & 12\,000 & raw & 5.521 & 2.612 & 4.014 & 0.623 & 0.570 & 0.584 & 0.6347 \\
Grid & 20261101 & 50 & 24\,000 & raw & 5.530 & 2.646 & 4.027 & 0.404 & 0.383 & 0.384 & 0.7944 \\
Grid & 20261101 & 100 & 2\,000 & raw & 5.490 & 2.819 & 4.106 & 2.823 & 2.142 & 2.546 & 0.2224 \\
Grid & 20261101 & 100 & 4\,000 & raw & 5.321 & 2.572 & 3.900 & 1.796 & 1.498 & 1.662 & 0.3178 \\
Grid & 20261101 & 100 & 8\,000 & raw & 5.230 & 2.439 & 3.806 & 1.080 & 0.937 & 1.001 & 0.4264 \\
Grid & 20261101 & 100 & 16\,000 & raw & 5.151 & 2.393 & 3.740 & 0.680 & 0.601 & 0.632 & 0.5512 \\
Grid & 20261101 & 100 & 32\,000 & raw & 5.129 & 2.379 & 3.707 & 0.434 & 0.404 & 0.410 & 0.6955 \\
Grid & 20261101 & 200 & 3\,000 & raw & 5.161 & 2.597 & 3.841 & 2.905 & 2.047 & 2.530 & 0.1941 \\
Grid & 20261101 & 200 & 6\,000 & raw & 4.965 & 2.337 & 3.620 & 1.778 & 1.410 & 1.620 & 0.2768 \\
Grid & 20261101 & 200 & 12\,000 & raw & 4.882 & 2.205 & 3.509 & 1.109 & 0.907 & 1.009 & 0.3745 \\
Grid & 20261101 & 200 & 24\,000 & raw & 4.897 & 2.200 & 3.502 & 0.710 & 0.608 & 0.648 & 0.4904 \\
Grid & 20261101 & 200 & 48\,000 & raw & 4.895 & 2.233 & 3.511 & 0.454 & 0.413 & 0.425 & 0.6238 \\
\addlinespace
Replicate & 20261102 & 50 & 6\,000 & raw & 5.548 & 2.615 & 4.042 & 1.025 & 0.928 & 0.971 & 0.4886 \\
\addlinespace
Replicate & 20261103 & 50 & 6\,000 & raw & 5.532 & 2.603 & 4.020 & 1.015 & 0.904 & 0.955 & 0.4890 \\
\addlinespace
Cosine check & 20261101 & 50 & 3\,000 & raw & 5.595 & 2.742 & 4.123 & 2.041 & 1.683 & 1.868 & 0.3454 \\
Cosine check & 20261101 & 50 & 6\,000 & raw & 5.564 & 2.692 & 4.078 & 1.286 & 1.180 & 1.218 & 0.4865 \\
\addlinespace
Constant-rate checkpoint & 20261101 & 50 & 1\,200 & raw & 6.788 & 3.837 & 5.258 & 4.185 & 3.138 & 3.729 & 0.2360 \\
Constant-rate checkpoint & 20261101 & 50 & 2\,400 & raw & 6.180 & 3.307 & 4.690 & 2.945 & 2.386 & 2.667 & 0.2771 \\
Constant-rate checkpoint & 20261101 & 50 & 4\,800 & raw & 5.825 & 2.976 & 4.348 & 1.896 & 1.645 & 1.766 & 0.3375 \\
Constant-rate checkpoint & 20261101 & 50 & 6\,000 & raw & 5.794 & 2.857 & 4.269 & 1.640 & 1.424 & 1.532 & 0.3612 \\
Constant-rate checkpoint & 20261101 & 50 & 9\,600 & raw & 5.636 & 2.778 & 4.143 & 1.431 & 1.255 & 1.330 & 0.4121 \\
Constant-rate checkpoint & 20261101 & 50 & 12\,000 & raw & 5.704 & 2.768 & 4.197 & 1.191 & 1.022 & 1.097 & 0.4404 \\
Constant-rate checkpoint & 20261101 & 50 & 19\,200 & raw & 5.670 & 2.787 & 4.176 & 0.946 & 0.864 & 0.892 & 0.5108 \\
\bottomrule
\end{longtable}
\noindent{\footnotesize Errors are averaged over frames. Hold-out loss is each policy's own training objective and is not comparable between policies. Weights: the weights tested in the twin (EMA for $\pi_{0.5}$).}
\clearpage

\end{landscape}
\end{document}